\pdfoutput=1
\documentclass{article}
\usepackage{arxiv}
\usepackage{times}
\usepackage{natbib}

\usepackage{amsmath,amsfonts,bm}

\def\eqref#1{equation~\ref{#1}}

\def\1{\bm{1}}

\def\rr{{\textnormal{r}}}

\DeclareMathAlphabet{\mathsfit}{\encodingdefault}{\sfdefault}{m}{sl}
\SetMathAlphabet{\mathsfit}{bold}{\encodingdefault}{\sfdefault}{bx}{n}

\usepackage{hyperref}
\usepackage{url}
\usepackage{graphicx}
\usepackage{booktabs}
\usepackage{multirow}
\usepackage{amsmath,amssymb}
\usepackage{xcolor}
\usepackage{tikz}
\usetikzlibrary{arrows.meta,positioning,fit,backgrounds,calc,shapes.geometric,shapes.misc,decorations.pathreplacing}
\usepackage{algorithm}
\usepackage{algpseudocode}
\usepackage{wrapfig}
\usepackage{subcaption}
\usepackage{xspace}
\usepackage{tabularx}
\usepackage{makecell}
\usepackage{enumitem}
\usepackage{listings}
\usepackage[most]{tcolorbox}
\definecolor{linkblue}{RGB}{30,64,175}
\hypersetup{colorlinks=true, linkcolor=linkblue, citecolor=linkblue, urlcolor=linkblue}
\AtBeginDocument{\hypersetup{pdftitle={\papertitleplain}, pdfauthor={Kuntal Kokate}, pdfsubject={Technical report, December 2026}, pdfkeywords={vision-language models, self-reflection, GRPO, reinforcement learning, perception, BLINK}}}

\definecolor{darkgreen}{RGB}{13,148,136}
\definecolor{darkred}{RGB}{220,38,38}
\definecolor{trained}{RGB}{37,99,235}   %
\definecolor{heldout}{RGB}{120,120,120} %
\newcommand{\pos}[1]{\textcolor{darkgreen}{#1}}
\newcommand{\bad}[1]{\textcolor{darkred}{#1}}

\newcommand{\papertitle}{Double Take: Verifiable Perception Data and\\Multi-Turn GRPO for Visual Self-Reflection}
\newcommand{\papertitleplain}{Double Take: Verifiable Perception Data and Multi-Turn GRPO for Visual Self-Reflection}
\newcommand{\corpus}{VeriPercept-9k\xspace}   %
\newcommand{\sftmix}{SFT-Mix\xspace}
\newcommand{\base}{Base\xspace}               %
\newcommand{\rlans}{RL-Answer\xspace}         %
\newcommand{\rlref}{RL-Reflect\xspace}        %
\newcommand{\rlrefc}{RL-Reflect-C\xspace}     %
\newcommand{\aone}{A_1}
\newcommand{\atwo}{A_2}
\newcommand{\fone}{F_1}
\newcommand{\WR}{\textsc{wr}\xspace}           %
\newcommand{\RW}{\textsc{rw}\xspace}           %

\renewcommand{\shorttitle}{Double Take}
\title{\papertitle}
\author{Kuntal Kokate\\
University of California, San Diego\\
}
\date{}

\newif\ifarxivfilelist
\ifarxivfilelist
\includegraphics{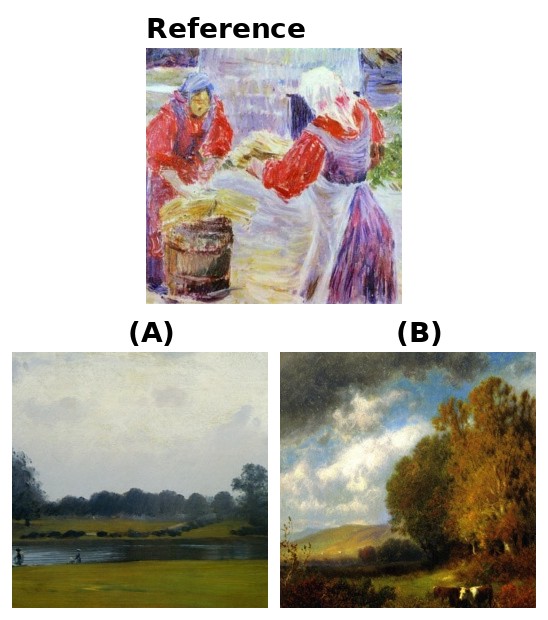}
\includegraphics{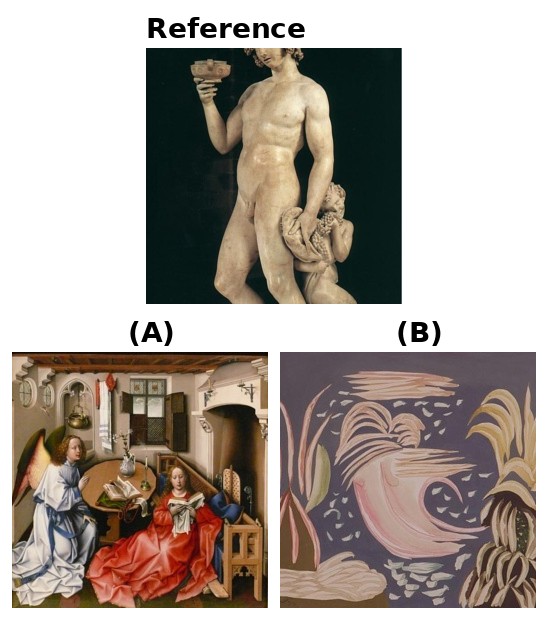}
\includegraphics{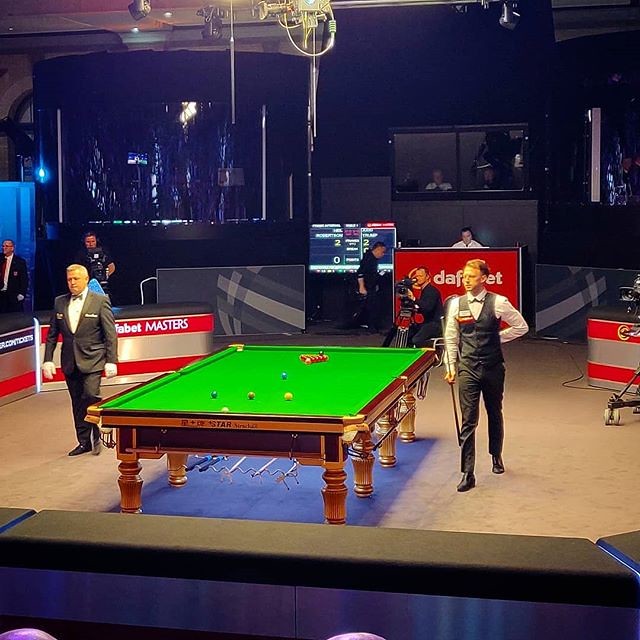}
\includegraphics{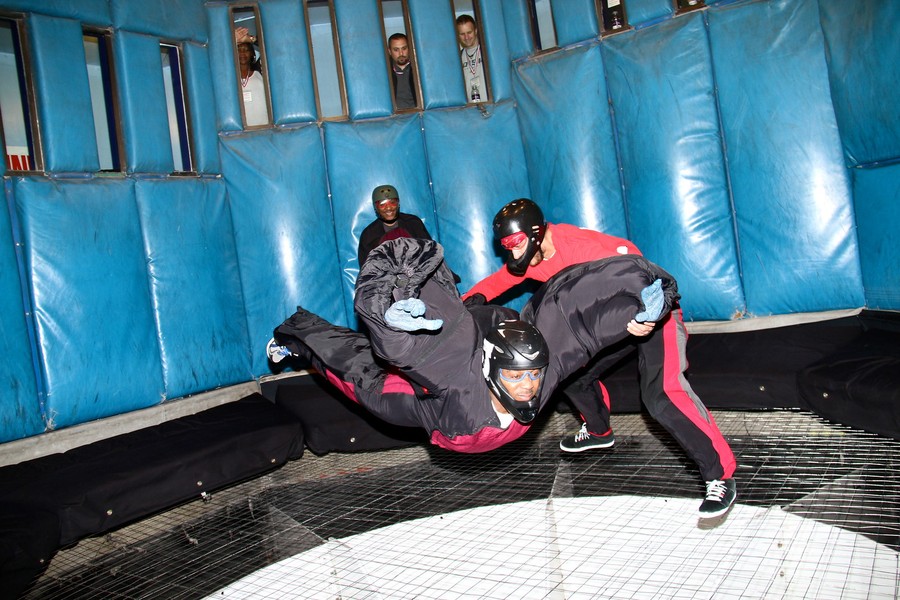}
\includegraphics{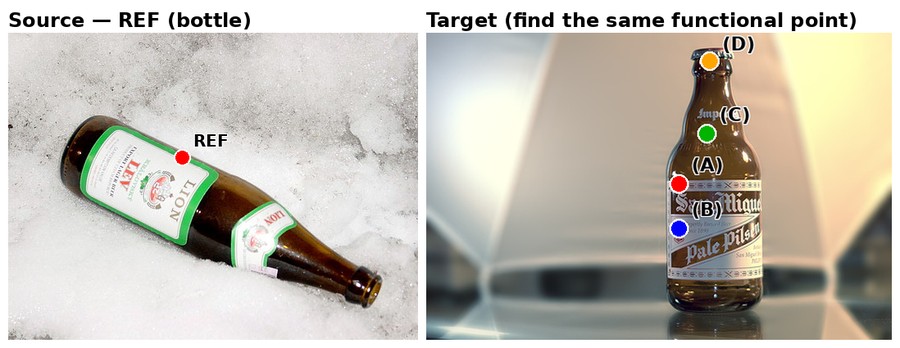}
\includegraphics{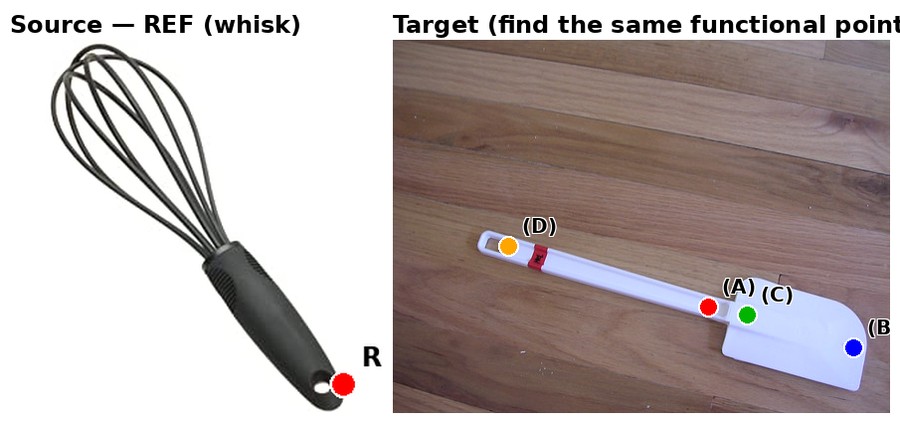}
\includegraphics{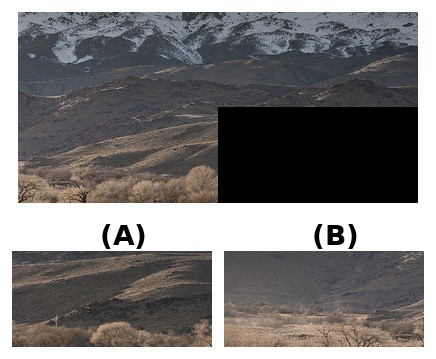}
\includegraphics{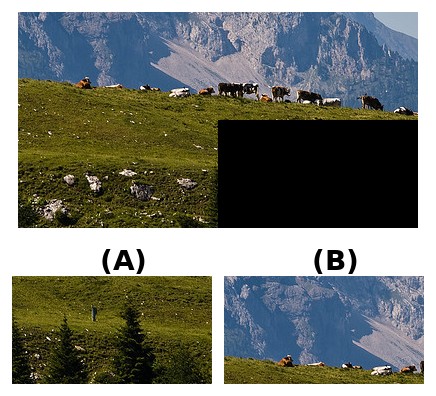}
\includegraphics{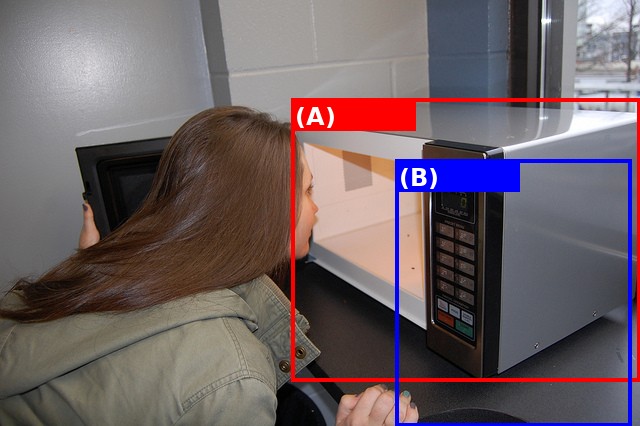}
\includegraphics{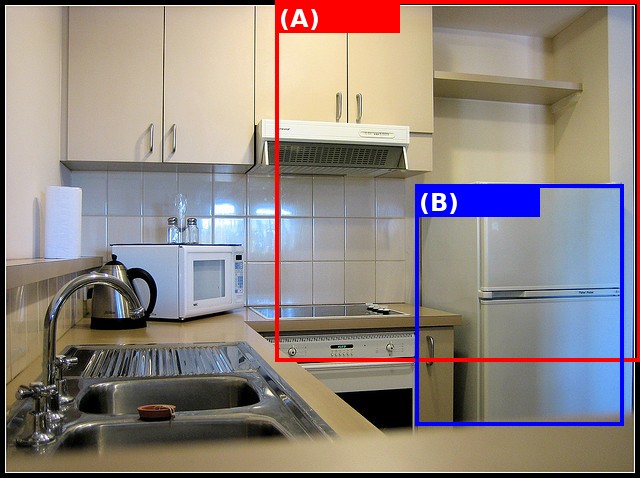}

\GalSet{counting}{1}{question}{How many people are in the image? Provide a single integer answer.}
\GalSet{counting}{1}{stub}{How many people are in\ldots{}}
\GalSet{counting}{1}{options}{none (integer answer)}
\GalSet{counting}{1}{answer}{8}
\GalSet{counting}{1}{nopt}{integer}
\GalSet{counting}{1}{line}{28}
\GalSet{counting}{2}{question}{How many people are in the image? Provide a single integer answer.}
\GalSet{counting}{2}{stub}{How many people are in\ldots{}}
\GalSet{counting}{2}{options}{none (integer answer)}
\GalSet{counting}{2}{answer}{5}
\GalSet{counting}{2}{nopt}{integer}
\GalSet{counting}{2}{line}{33}
\GalSet{counting}{2}{qdiff}{same question as (1)}
\GalSet{jigsaw}{1}{question}{The top image has its bottom-right quadrant blacked out. Which of the two patches below is the correct missing patch? (A) (B)}
\GalSet{jigsaw}{1}{stub}{The top image has its\ldots{}}
\GalSet{jigsaw}{1}{options}{(A); (B)}
\GalSet{jigsaw}{1}{answer}{(A)}
\GalSet{jigsaw}{1}{nopt}{2-way}
\GalSet{jigsaw}{1}{line}{6}
\GalSet{jigsaw}{2}{question}{The top image has its bottom-right quadrant blacked out. Which of the two patches below is the correct missing patch? (A) (B)}
\GalSet{jigsaw}{2}{stub}{The top image has its\ldots{}}
\GalSet{jigsaw}{2}{options}{(A); (B)}
\GalSet{jigsaw}{2}{answer}{(A)}
\GalSet{jigsaw}{2}{nopt}{2-way}
\GalSet{jigsaw}{2}{line}{15}
\GalSet{jigsaw}{2}{qdiff}{same question as (1)}
\GalSet{object_localization}{1}{question}{Which bounding box most accurately localizes the object in the image? (A) (B)}
\GalSet{object_localization}{1}{stub}{Which bounding box\ldots{}}
\GalSet{object_localization}{1}{options}{(A); (B)}
\GalSet{object_localization}{1}{answer}{(A)}
\GalSet{object_localization}{1}{nopt}{2-way}
\GalSet{object_localization}{1}{line}{8}
\GalSet{object_localization}{2}{question}{Which bounding box most accurately localizes the object in the image? (A) (B)}
\GalSet{object_localization}{2}{stub}{Which bounding box\ldots{}}
\GalSet{object_localization}{2}{options}{(A); (B)}
\GalSet{object_localization}{2}{answer}{(B)}
\GalSet{object_localization}{2}{nopt}{2-way}
\GalSet{object_localization}{2}{line}{18}
\GalSet{object_localization}{2}{qdiff}{same question as (1)}
\GalSet{visual_correspondence}{1}{question}{A reference query point is marked in the source image (left). Which point in the target image (right) corresponds to the same location? (A) (B) (C) (D)}
\GalSet{visual_correspondence}{1}{stub}{A reference query\ldots{}}
\GalSet{visual_correspondence}{1}{options}{(A); (B); (C); (D)}
\GalSet{visual_correspondence}{1}{answer}{(A)}
\GalSet{visual_correspondence}{1}{nopt}{4-way}
\GalSet{visual_correspondence}{1}{line}{9}
\GalSet{visual_correspondence}{2}{question}{A reference query point is marked in the source image (left). Which point in the target image (right) corresponds to the same location? (A) (B) (C) (D)}
\GalSet{visual_correspondence}{2}{stub}{A reference query\ldots{}}
\GalSet{visual_correspondence}{2}{options}{(A); (B); (C); (D)}
\GalSet{visual_correspondence}{2}{answer}{(C)}
\GalSet{visual_correspondence}{2}{nopt}{4-way}
\GalSet{visual_correspondence}{2}{line}{17}
\GalSet{visual_correspondence}{2}{qdiff}{same question as (1)}
\GalSet{semantic_correspondence}{1}{question}{A semantic keypoint is marked with REF on the dog in the source image (left). Which point in the target image (right) corresponds to the same semantic location? (A) (B) (C) (D)}
\GalSet{semantic_correspondence}{1}{stub}{A semantic keypoint is\ldots{}}
\GalSet{semantic_correspondence}{1}{options}{(A); (B); (C); (D)}
\GalSet{semantic_correspondence}{1}{answer}{(C)}
\GalSet{semantic_correspondence}{1}{nopt}{4-way}
\GalSet{semantic_correspondence}{1}{line}{7}
\GalSet{semantic_correspondence}{2}{question}{A semantic keypoint is marked with REF on the motorbike in the source image (left). Which point in the target image (right) corresponds to the same semantic location? (A) (B) (C) (D)}
\GalSet{semantic_correspondence}{2}{stub}{A semantic keypoint is\ldots{}}
\GalSet{semantic_correspondence}{2}{options}{(A); (B); (C); (D)}
\GalSet{semantic_correspondence}{2}{answer}{(A)}
\GalSet{semantic_correspondence}{2}{nopt}{4-way}
\GalSet{semantic_correspondence}{2}{line}{20}
\GalSet{semantic_correspondence}{2}{qdiff}{as (1) except: ``motorbike''}
\GalSet{functional_correspondence}{1}{question}{A functional keypoint relevant to action `Mash/Pound' is marked with REF on the bottle in the source image (left). Which point in the target image (right) on the bottle corresponds to the same functional role? (A) (B) (C) (D)}
\GalSet{functional_correspondence}{1}{stub}{A functional keypoint\ldots{}}
\GalSet{functional_correspondence}{1}{options}{(A); (B); (C); (D)}
\GalSet{functional_correspondence}{1}{answer}{(B)}
\GalSet{functional_correspondence}{1}{nopt}{4-way}
\GalSet{functional_correspondence}{1}{line}{2}
\GalSet{functional_correspondence}{2}{question}{A functional keypoint relevant to action `Mix' is marked with REF on the whisk in the source image (left). Which point in the target image (right) on the spatula corresponds to the same functional role? (A) (B) (C) (D)}
\GalSet{functional_correspondence}{2}{stub}{A functional keypoint\ldots{}}
\GalSet{functional_correspondence}{2}{options}{(A); (B); (C); (D)}
\GalSet{functional_correspondence}{2}{answer}{(D)}
\GalSet{functional_correspondence}{2}{nopt}{4-way}
\GalSet{functional_correspondence}{2}{line}{25}
\GalSet{functional_correspondence}{2}{qdiff}{as (1) except: ``Mix ... whisk ... spatula''}
\GalSet{relative_reflectance}{1}{question}{Two points are marked in the image: Point A (red) and Point B (blue). Which statement about their relative surface reflectance is correct? (A) A is darker than B (B) B is darker than A (C) Same reflectance}
\GalSet{relative_reflectance}{1}{stub}{Two points are marked\ldots{}}
\GalSet{relative_reflectance}{1}{options}{(A) A is darker than B; (B) B is darker than A; (C) About the same}
\GalSet{relative_reflectance}{1}{answer}{(A)}
\GalSet{relative_reflectance}{1}{nopt}{3-way}
\GalSet{relative_reflectance}{1}{line}{10}
\GalSet{relative_reflectance}{2}{question}{Two points are marked in the image: Point A (red) and Point B (blue). Which statement about their relative surface reflectance is correct? (A) A is darker than B (B) B is darker than A (C) Same reflectance}
\GalSet{relative_reflectance}{2}{stub}{Two points are marked\ldots{}}
\GalSet{relative_reflectance}{2}{options}{(A) A is darker than B; (B) B is darker than A; (C) About the same}
\GalSet{relative_reflectance}{2}{answer}{(C)}
\GalSet{relative_reflectance}{2}{nopt}{3-way}
\GalSet{relative_reflectance}{2}{line}{23}
\GalSet{relative_reflectance}{2}{qdiff}{same question as (1)}
\GalSet{art_style}{1}{question}{Which painting shares the same art style as the reference painting (top)? (A) (B)}
\GalSet{art_style}{1}{stub}{Which painting shares\ldots{}}
\GalSet{art_style}{1}{options}{(A); (B)}
\GalSet{art_style}{1}{answer}{(A)}
\GalSet{art_style}{1}{nopt}{2-way}
\GalSet{art_style}{1}{line}{5}
\GalSet{art_style}{2}{question}{Which painting shares the same art style as the reference painting (top)? (A) (B)}
\GalSet{art_style}{2}{stub}{Which painting shares\ldots{}}
\GalSet{art_style}{2}{options}{(A); (B)}
\GalSet{art_style}{2}{answer}{(A)}
\GalSet{art_style}{2}{nopt}{2-way}
\GalSet{art_style}{2}{line}{45}
\GalSet{art_style}{2}{qdiff}{same question as (1)}
\GalSet{visual_similarity}{1}{question}{Which image is more visually similar to the reference image (top)? (A) (B)}
\GalSet{visual_similarity}{1}{stub}{Which image is more\ldots{}}
\GalSet{visual_similarity}{1}{options}{(A); (B)}
\GalSet{visual_similarity}{1}{answer}{(B)}
\GalSet{visual_similarity}{1}{nopt}{2-way}
\GalSet{visual_similarity}{1}{line}{1}
\GalSet{visual_similarity}{2}{question}{Which image is more visually similar to the reference image (top)? (A) (B)}
\GalSet{visual_similarity}{2}{stub}{Which image is more\ldots{}}
\GalSet{visual_similarity}{2}{options}{(A); (B)}
\GalSet{visual_similarity}{2}{answer}{(A)}
\GalSet{visual_similarity}{2}{nopt}{2-way}
\GalSet{visual_similarity}{2}{line}{3}
\GalSet{visual_similarity}{2}{qdiff}{same question as (1)}

\includegraphics{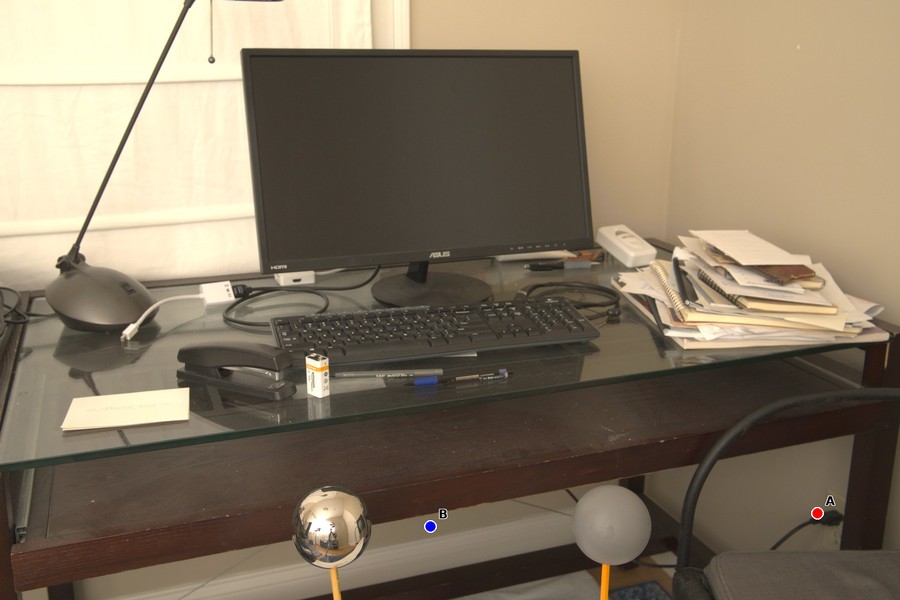}
\includegraphics{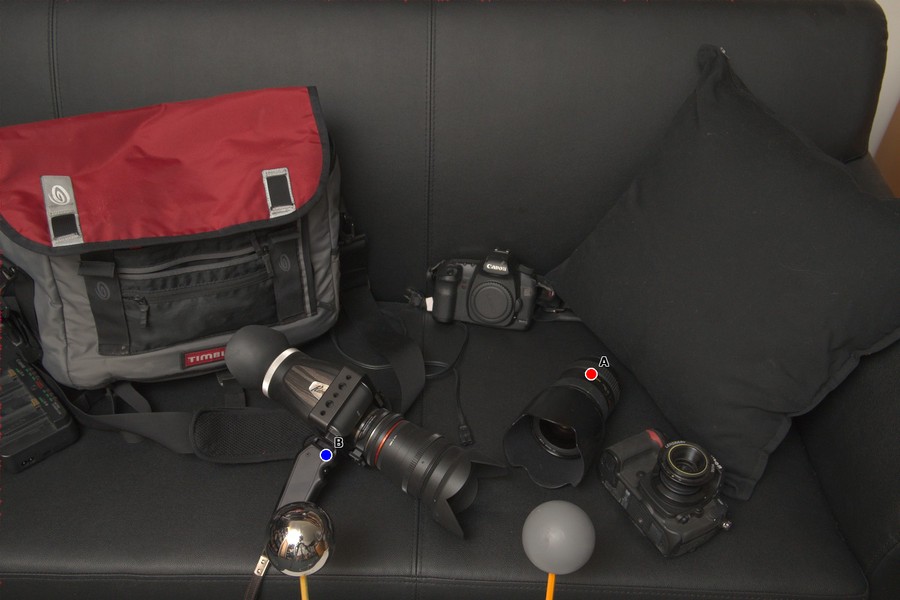}
\includegraphics{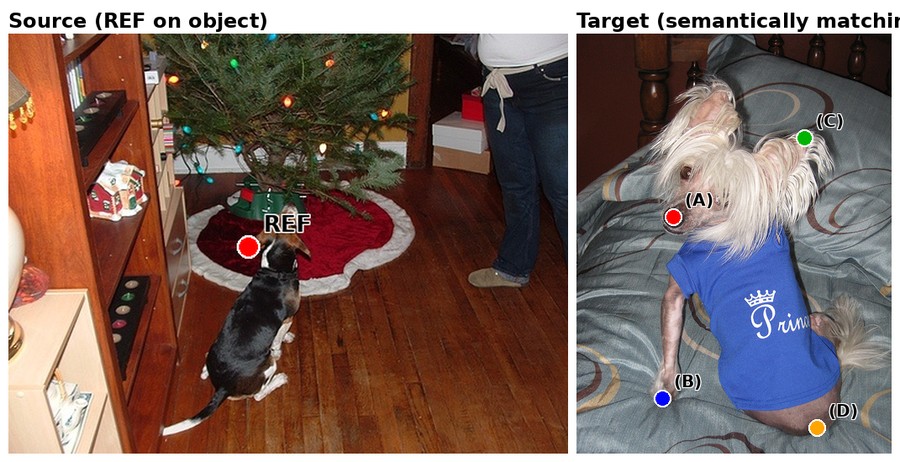}
\includegraphics{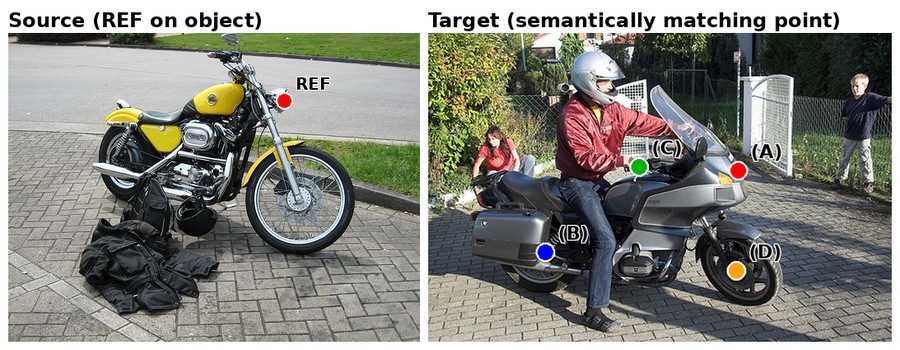}
\includegraphics{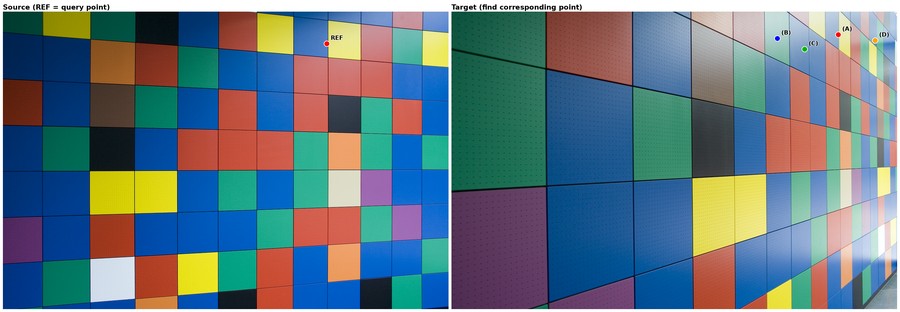}
\includegraphics{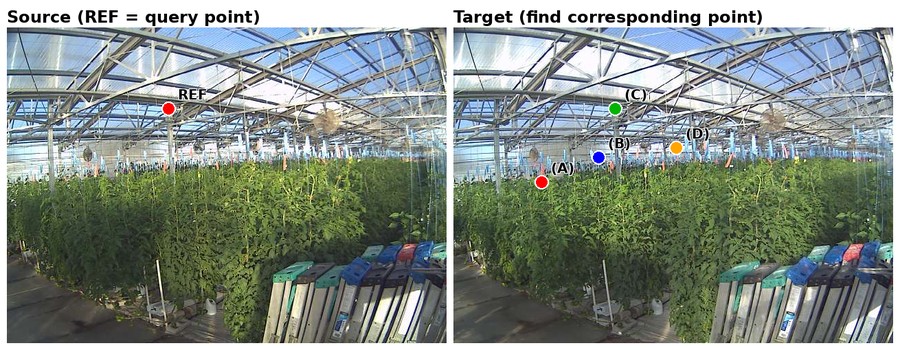}
\includegraphics{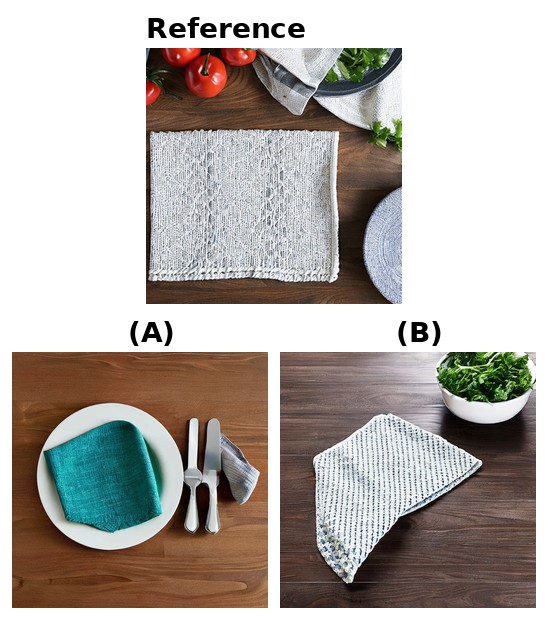}
\includegraphics{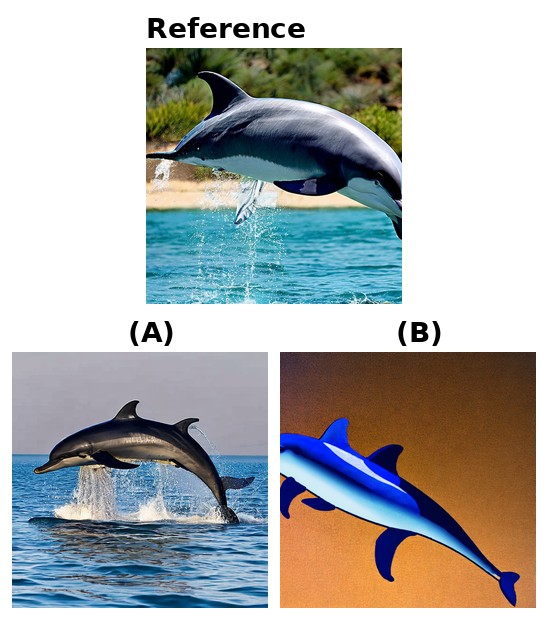}
\includegraphics{transcripts_objloc_101_rw.jpg}
\includegraphics{transcripts_objloc_16_wr.jpg}
\fi
\begin{document}

\maketitle

\begin{abstract}
Training a vision--language model to critique and revise its answers needs verifiable perception problems and a reinforcement-learning recipe for the whole loop. We build both for Qwen2.5-VL-7B-Instruct. \corpus contains 9,000 single-image problems with checkable labels over nine tasks, built from eight public datasets following the LIVR recipe and profiled for base-model difficulty. \sftmix recasts FIRE feedback dialogues into answer-refinement, critic and single-turn views, rebalanced with LVLM-NLF and VQA data; the fine-tuned model stays within 1.3 points of the base model on seven of eight general benchmarks. Single-turn GRPO on \corpus raises BLINK macro accuracy over 13 subtasks from 60.3\% to 64.0\% (+3.7 points, 95\% CI [1.6, 5.8]). The gain comes from the nine trained task types (+5.2; held-out types +0.4), and it holds on items where the base model's output parses (+2.8 overall, $p{=}0.014$; +3.8 on trained types, $p{=}0.008$). Our multi-turn GRPO trains answer, critique and revision turns of one policy with separate rewards. On BLINK it does not help: most apparent fixes only add the required answer tag to a first answer that already stated the right option, and final accuracy stays below single-turn GRPO and the base model. Our reward pays a repair bonus for such re-tagging, a possible but untested cause.
\end{abstract}


\suppressfloats[t]%
\section{Introduction}
\label{sec:intro}

A model that critiques and revises its own answers could repair its mistakes. Prompted self-correction often leaves accuracy unchanged or lowers it \citep{huang2024cannot,kamoi2024when,stechly2025selfverification}, and vision--language models (VLMs) struggle to correct themselves without training \citep{he2025vlmscannot,liao2025feedback}. Reinforcement learning (RL) over the whole loop has improved self-correction on math and code \citep{kumar2025score,qu2024rise,ma2025s2r,xiong2025selfrewarding,jiang2025pag}. Doing this for visual perception needs automatically checkable problems and an RL recipe that trains the answer, critique and revision turns of one policy.

\begin{figure}[t]
\centering
\definecolor{ovNeutral}{HTML}{F3F4F6}
\definecolor{ovBlue}{HTML}{2563EB}
\definecolor{ovGrey}{HTML}{787878}
\definecolor{ovOrange}{HTML}{EA580C}
\definecolor{ovPurple}{HTML}{7C3AED}
\begin{tikzpicture}[
  font=\scriptsize,
  >={Stealth[length=3.4pt,width=2.8pt]},
  box/.style={draw=black!30, fill=ovNeutral, rounded corners=1.5pt, line width=0.4pt,
              align=center, inner xsep=1.5pt, inner ysep=1.5pt},
  art/.style={box, draw=black!85, fill=white, line width=0.9pt},
  mdl/.style={draw=black!45, fill=white, rounded corners=1.5pt, line width=0.5pt, inner sep=0pt},
  flow/.style={->, line width=0.6pt, draw=black!60},
  panel/.style={draw=black!22, rounded corners=3pt, line width=0.45pt},
  hdr/.style={font=\footnotesize\bfseries, inner sep=0pt},
  num/.style={circle, fill=black!75, text=white, font=\scriptsize\bfseries, minimum size=9.5pt, inner sep=0pt},
  lane/.style={font=\scriptsize\itshape, text=black!55, rotate=90, inner sep=0pt},
  turn/.style={circle, minimum size=12pt, inner sep=0pt, text=white, font=\normalsize},
  txt/.style={align=center, inner sep=0pt},
  ginit/.style={txt, text=black!55},
]
\def\yT{-0.30}   %
\def\yB{-3.00}   %
\def\yF{-3.78}   %
\def\cA{0.965} \def\cB{2.723} \def\cC{4.791} \def\cD{6.885}   %
\def\wA{1.33cm} \def\wB{1.64cm} \def\wC{1.95cm} \def\wD{1.68cm}
\def\hR{1.00cm}  %
\def\xT{8.19}  \def\wT{2.80cm}   %
\def\xE{11.45} \def\wE{2.30cm}   %
\node[box, anchor=north, minimum width=\wA, minimum height=\hR] (src) at (\cA,\yT)
  {\vphantom{X}\\\textbf{8 public}\\\textbf{sources}};
\node[box, anchor=north, minimum width=\wB, minimum height=\hR] (bld) at (\cB,\yT)
  {\textbf{9 task builders}\\markers and\\distractor rules};
\node[box, anchor=north, minimum width=\wC, minimum height=\hR] (flt) at (\cC,\yT)
  {\textbf{BLINK}\\\textbf{near-dup filter}\\on 4 of 9 tasks};
\node[art, anchor=north, minimum width=\wD, minimum height=\hR] (corp) at (\cD,\yT)
  {\textbf{\corpus}\\9{,}000 problems\\$9\times1{,}000$};
\node[box, anchor=south, minimum width=\wC, minimum height=\hR] (prof) at (\cC,\yB)
  {\textbf{difficulty}\\\textbf{profiling}\\\base, $K{=}8$};
\node[art, anchor=south, minimum width=\wD, minimum height=\hR, line width=0.6pt] (cur) at (\cD,\yB)
  {\textbf{curriculum}\\\textbf{subset}\\6{,}404 problems};
\node[box, anchor=south west, fill=white, dashed, minimum width=3.243cm, minimum height=\hR] (gt) at (src.west |- 0,\yB)
  {\textbf{verifiable ground truth}\\human labels, homographies,\\material maps, construction};
\draw[flow] (src) -- (bld);
\draw[flow] (bld) -- (flt);
\draw[flow] (flt) -- (corp);
\draw[flow, rounded corners=2pt] ({\cD-0.35},{\yT-1.0}) -- ({\cD-0.35},{(\yT+\yB)/2}) -- ({\cC+0.35},{(\yT+\yB)/2}) -- ({\cC+0.35},{\yB+1.0});
\draw[flow] (prof) -- (cur);
\draw[dashed, line width=0.45pt, black!45] (bld.south) -- (bld.south |- gt.north);
\begin{scope}[shift={($(src.north)+(0,-0.22)$)}, black!50, line width=0.45pt]
  \draw[fill=white] (-0.09,0.075) -- (-0.09,-0.075) arc[start angle=180, end angle=360, x radius=0.09, y radius=0.032] -- (0.09,0.075);
  \draw[fill=white] (0,0.075) ellipse[x radius=0.09, y radius=0.032];
  \draw (-0.09,0) arc[start angle=180, end angle=360, x radius=0.09, y radius=0.032];
\end{scope}
\begin{scope}[shift={($(flt.north west)+(0.22,-0.20)$)}]
  \fill[black!50] (-0.11,0.08) -- (0.11,0.08) -- (0.028,-0.012) -- (0.028,-0.10) -- (-0.028,-0.075) -- (-0.028,-0.012) -- cycle;
\end{scope}
\begin{scope}[shift={($(prof.north west)+(0.22,-0.20)$)}]
  \foreach \i/\h in {0/0.07, 1/0.16, 2/0.12, 3/0.05} \fill[black!50] ({-0.11+\i*0.058},-0.08) rectangle ++(0.045,\h);
\end{scope}
\node[box, minimum width=\wA, minimum height=\hR] (fire) at (\cA,\yF) {\textbf{FIRE-100K}\\104{,}941\\dialogues};
\node[box, minimum width=\wB, minimum height=\hR] (cln)  at (\cB,\yF) {\textbf{cleaning}\\drop synthdog,\\strip scores};
\node[box, minimum width=\wC, minimum height=\hR] (vws)  at (\cC,\yF) {\textbf{3 views +}\\\textbf{rebalancing}\\LVLM-NLF, VQA};
\node[art, minimum width=\wD, minimum height=\hR] (mix)  at (\cD,\yF) {\textbf{\sftmix}\\9 files};
\draw[flow] (fire) -- (cln);
\draw[flow] (cln) -- (vws);
\draw[flow] (vws) -- (mix);
\node[lane] at (0.17,{(\yT+\yB)/2}) {perception};
\node[lane] at (0.17,\yF) {feedback};
\node[mdl, anchor=north west, minimum width=\wT, minimum height=1.13cm] (rla) at (\xT,\yT) {};
\node[txt, anchor=north] (rlat) at ([xshift=0.25cm, yshift=-5.5pt]rla.north) {\textbf{\rlans}};
\node[turn, fill=ovBlue, left=3pt of rlat] {$\aone$};
\node[txt, anchor=south] at ([yshift=2.5pt]rla.south) {single-turn GRPO, $K{=}16$\\{\color{black!55}init: \base}};
\node[mdl, anchor=south west, minimum width=\wT, minimum height=1.48cm] (rlr) at (\xT,\yB) {};
\node[txt, anchor=north] (rlrt) at ([yshift=-3pt]rlr.north) {\textbf{\rlref{}\,/\,-C}};
\node[turn, fill=ovOrange] (gf) at ([yshift=-8pt]rlrt.south) {$\fone$};
\node[turn, fill=ovBlue,   left=0.42cm of gf]  (ga1) {$\aone$};
\node[turn, fill=ovPurple, right=0.42cm of gf] (ga2) {$\atwo$};
\draw[->, line width=0.5pt, black!60] (ga1) -- (gf);
\draw[->, line width=0.5pt, black!60] (gf) -- (ga2);
\node[txt, anchor=south] at ([yshift=2.5pt]rlr.south) {GRPO, $K{=}8$\,/\,$16$\\{\color{black!55}init: \base}};
\node[mdl, anchor=west, minimum width=\wT, minimum height=\hR] (sft) at (\xT,\yF) {};
\node[txt] at (sft.center) {\textbf{SFT}\\full-parameter, ViT frozen\\{\color{black!55}init: \base}};
\coordinate (jn) at ($(corp.east)!0.5!(rla.west |- corp.east)$);
\draw[line width=0.6pt, black!60] (corp.east) -- (jn);
\fill[black!60] (jn) circle (1.1pt);
\draw[flow] (jn) -- (rla.west |- jn);
\draw[flow] (jn) |- ([yshift=0.28cm]rlr.west);
\draw[flow] (cur.east) -- (rlr.west |- cur.east);
\draw[flow] (mix) -- (sft);
\node[box, anchor=north west, minimum width=\wE, minimum height=2.70cm] (blk) at (\xE,\yT)
  {\textbf{BLINK val}\\[2pt]13 scored subtasks:\\\textcolor{trained}{9 trained task types}\\\textcolor{heldout}{4 held-out task types}\\[3pt]exact-match scoring\\per-turn answer logs\\McNemar vs \base};
\node[box, anchor=west, minimum width=\wE, minimum height=\hR] (gen) at (\xE,\yF)
  {\textbf{8 general}\\\textbf{benchmarks}\\\sftmix vs \base};
\draw[flow] (rla.east) -- (blk.west |- rla.east);
\draw[flow] (rlr.east) -- (blk.west |- rlr.east);
\draw[flow] (sft) -- (gen);
\begin{scope}[on background layer]
  \coordinate (ptop) at (0,{\yT+0.12});   %
  \node[panel, fit={(0.10,\yT) (src) (corp) (cur) (gt) (fire) (mix) (src.north |- ptop)}, inner xsep=3.4pt, inner ysep=3.4pt] (pC) {};
  \node[panel, fit={(rla) (rlr) (sft) (rla.north |- ptop)}, inner xsep=3.4pt, inner ysep=3.4pt] (pT) {};
  \node[panel, fit={(blk) (gen) (blk.north |- ptop)}, inner xsep=3.4pt, inner ysep=3.4pt] (pE) {};
  \draw[black!20, dashed, line width=0.4pt] (pC.west |- {0,\yB-0.14}) -- (pC.east |- {0,\yB-0.14});
\end{scope}
\foreach \p/\n/\t in {pC/1/Curate, pT/2/Train, pE/3/Evaluate} {
  \node[hdr, fill=white, inner xsep=2.5pt, inner ysep=1pt] (h\n) at ([xshift=5.5pt]\p.north) {\t};
  \node[num, draw=white, line width=1.2pt, anchor=east] at ([xshift=0.5pt]h\n.west) {\n};
}
\end{tikzpicture}
\caption{Overview. Left: the two training datasets (Section~\ref{sec:data}). Middle: three recipes, all initialized from \base (Qwen2.5-VL-7B-Instruct). Right: evaluations (Section~\ref{sec:results}).}
\label{fig:overview}
\end{figure}
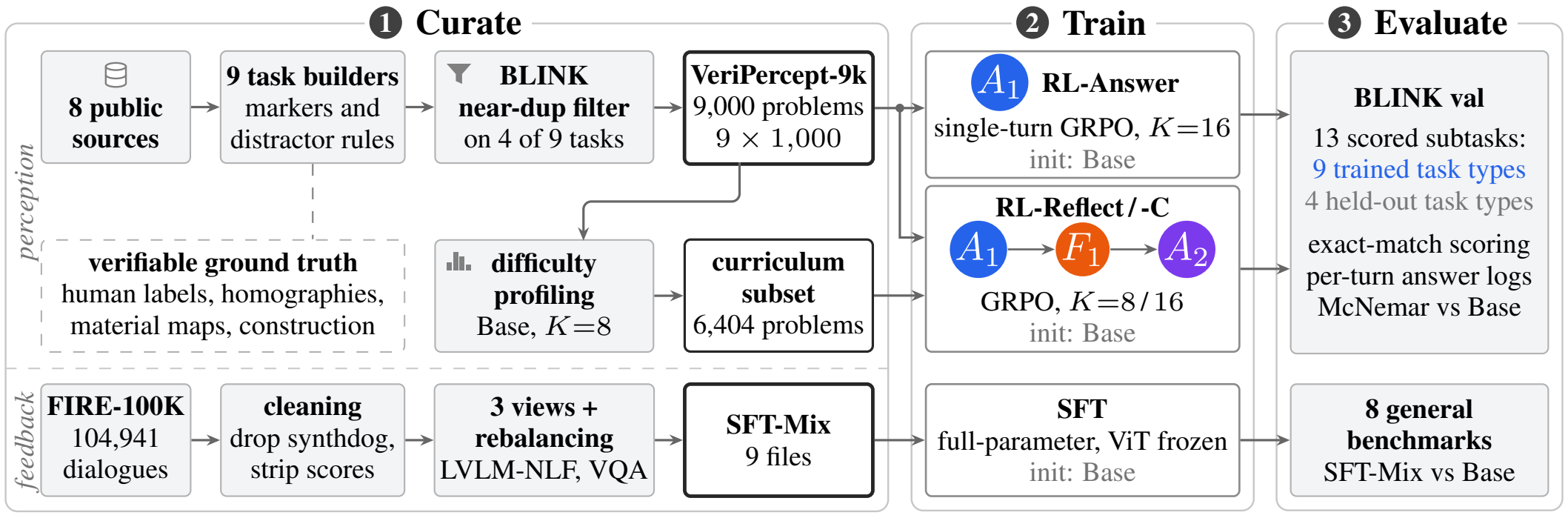

We build both for Qwen2.5-VL-7B-Instruct \citep[\base;][]{bai2025qwen25vl}: \corpus, 9,000 verifiable perception problems, and a multi-turn recipe for group relative policy optimization (GRPO; \citealp{shao2024deepseekmath}). We also build \sftmix, a supervised fine-tuning (SFT) mixture of feedback dialogues; the model fine-tuned on it carries the same name and is evaluated on its own (Fig.~\ref{fig:overview}).

On BLINK \citep{fu2024blink} under exact matching, single-turn GRPO on \corpus (\rlans) raises macro accuracy over 13 subtasks from 60.3\% to 64.0\% (+3.7 points, 95\% CI [1.6, 5.8]). The gain is 5.2 points on the nine BLINK task types that match a \corpus task and 0.4 on the four held-out types. It survives a format-compliance check: on items where \base's output parses, it is 2.8 points ($p{=}0.014$), and 3.8 on trained types ($p{=}0.008$). Semantic Correspondence, where \base has no format failures, gains 13.7 points (nominal $p{=}0.0094$). Multi-turn GRPO (\rlref, \rlrefc) does not improve on this: most apparent revision fixes only add a missing \texttt{<answer>} tag to a first answer that already stated the right option (Section~\ref{sec:results}), and final accuracy (57.7\%, 56.1\%) stays below \rlans (64.0\%) and \base (60.3\%). \sftmix stays within 1.3 points of \base on seven of eight general benchmarks.

Our contributions are:
\begin{itemize}[leftmargin=*,itemsep=1pt,topsep=2pt,parsep=0pt,beginpenalty=10000]
\item \textbf{\corpus} (Section~\ref{sec:data}): 9 tasks $\times$ 1,000 single-image problems built from eight public datasets following the LIVR recipe \citep{li2025livr}, with checkable ground truth, near-duplicate-filtered against BLINK on four tasks, rebuilt after an audit of an earlier build, and profiled for difficulty (a 6,404-problem curriculum subset).
\item \textbf{\sftmix} (Section~\ref{sec:data}): FIRE-100K dialogues \citep{li2024fire} recast into answer-refinement, critic and single-turn views and rebalanced with LVLM-NLF and VQA data (260,442 rows).
\item \textbf{A multi-turn GRPO recipe and system} (Section~\ref{sec:method}): $\aone\to\fone\to\atwo$ chains from one LoRA policy with separate response and feedback reward heads, per-turn baselines and KL weights, and colocated vLLM rollouts.
\item \textbf{A per-task BLINK evaluation} (Section~\ref{sec:results}) with paired tests, a format-compliance check and a format audit of the revision step.
\end{itemize}

\section{Related work}
\label{sec:related}

\paragraph{RL for VLM perception.} GRPO \citep{shao2024deepseekmath} and its refinements \citep{liu2025drgrpo,yu2025dapo} have been applied to VLMs with rule-based rewards for detection, grounding, counting and reasoning \citep{liu2025visualrft,shen2025vlmr1,yu2025perceptionr1,meng2025mmeureka,wang2025vicrit}. BLINK \citep{fu2024blink} collects perception tasks that humans solve at a glance and VLMs often fail. LIVR (latent implicit visual reasoning; \citealp{li2025livr}) builds such data from public datasets; we follow its task construction (Appendix~A), with our own short task prompts and rule-based RL.

\paragraph{Trained self-correction.} SCoRe \citep{kumar2025score} trains two attempts with a KL anchor on the first and a shaped reward on the second; we adapt both. RISE \citep{qu2024rise}, S$^2$R \citep{ma2025s2r}, self-rewarding correction \citep{xiong2025selfrewarding} and PAG \citep{jiang2025pag} train one policy to verify and revise its own output, and CTRL \citep{xie2025ctrl} and Critique-GRPO \citep{zhang2026critiquegrpo} train or use natural-language critiques. These methods work on language tasks; we train the loop on visual perception, with separate rewards for the answer and critique turns.

\paragraph{Feedback data and VLM critics.} FIRE \citep{li2024fire} provides multi-turn student--teacher feedback dialogues and LVLM-NLF \citep{chen2024dress} natural-language feedback; \sftmix reuses both. Volcano \citep{lee2024volcano} revises with self-feedback, critic models score or critique VLM outputs \citep{xiong2025llavacritic,zhang2024criticv,wang2025llavacriticr1}, and RL has elicited reflection \citep{wang2025vlrethinker} and self-reward \citep{li2025visionsr1} in VLMs.

\section{Data}
\label{sec:data}

\ifdefined\GalSet\else
\definecolor{dpChip}{HTML}{F3F4F6}
\definecolor{dpTeal}{HTML}{0D9488}
\definecolor{dpBlue}{HTML}{2563EB}
\definecolor{dpOrange}{HTML}{EA580C}
\definecolor{dpPurple}{HTML}{7C3AED}
\def\GalSet#1#2#3#4{\expandafter\gdef\csname gal@#1@#2@#3\endcsname{#4}}
\def\GalGet#1#2#3{\ifcsname gal@#1@#2@#3\endcsname\csname gal@#1@#2@#3\endcsname
  \else\textcolor{darkred}{\textbf{??}}\fi}%
\InputIfFileExists{gallery_records.tex}{}%
  {\typeout{WARNING gallery: gallery_records.tex not found (run analysis/make_gallery.py)}}
\newcommand\GalImg[3]{\begin{minipage}[c][#3][c]{#2}\centering
  \IfFileExists{#1}%
    {\tikz\node[inner sep=0pt,outer sep=0pt,draw=black!22,line width=0.3pt]
       {\includegraphics[width=\dimexpr#2-0.6pt\relax,height=\dimexpr#3-0.6pt\relax,keepaspectratio]{#1}};}%
    {\tikz\node[draw=darkred,minimum width=#2-0.4pt,minimum height=#3-0.4pt,inner sep=0pt,
       font=\scriptsize,text=darkred]{image missing};}%
  \end{minipage}}
\newcommand\GalSrc[2]{\ifnum#2=1
    \tikz[baseline=(c.base)]\node[fill=dpTeal,text=white,rounded corners=1pt,inner xsep=1.2pt,
      inner ysep=0.6pt,text height=5pt,text depth=1.4pt,font=\scriptsize](c){#1};%
  \else
    \tikz[baseline=(c.base)]\node[fill=dpChip,text=black!80,rounded corners=1pt,inner xsep=1.2pt,
      inner ysep=0.6pt,text height=5pt,text depth=1.4pt,font=\scriptsize](c){#1};%
  \fi}
\newcommand\GalStrike[1]{{\setbox0\hbox{#1}\rlap{\rule[0.55ex]{\wd0}{0.45pt}}\box0}}
\fi
\ifdefined\GalImgO\else
\newcommand\GalImgO[4]{\begin{minipage}[c][#3][c]{#2}\centering
  \tikz{\node[inner sep=0pt,outer sep=0pt,draw=black!22,line width=0.3pt] (gi)
      {\includegraphics[width=\dimexpr#2-0.6pt\relax,height=\dimexpr#3-0.6pt\relax,keepaspectratio]{#1}};
    \begin{scope}[shift={(gi.south west)},x={($(gi.south east)-(gi.south west)$)},
                  y={($(gi.north west)-(gi.south west)$)}]#4\end{scope}}%
  \end{minipage}}
\newcommand\GalMag[8]{%
  \draw[black!80,line width=0.35pt] (#3,#4) rectangle (#5,#6);
  \node[inner sep=0pt,outer sep=0pt,draw=black!80,line width=0.45pt] (gm) at (#7)
    {\includegraphics[viewport=#2,clip,height=#8]{#1}};
  \draw[black!80,line width=0.35pt] ({(#3+#5)/2},#4) -- (gm);}
\fi
\ifdefined\GalTile\else
\newlength\galW
\newcommand\GalTile[5]{\begin{minipage}[t]{\galW}\scriptsize\centering
  \textbf{#2}\,\,\GalSrc{#3}{#4}\par\vspace{1.4pt}%
  \GalImg{gallery_#1_1.jpg}{\galW}{#5}\par\vspace{1.6pt}%
  \GalGet{#1}{1}{nopt}\,\,$\cdot$\,\,GT~\textbf{\GalGet{#1}{1}{answer}}%
  \end{minipage}}
\newcommand\GalTileO[6]{\begin{minipage}[t]{\galW}\scriptsize\centering
  \textbf{#2}\,\,\GalSrc{#3}{#4}\par\vspace{1.4pt}%
  \GalImgO{gallery_#1_1.jpg}{\galW}{#5}{#6}\par\vspace{1.6pt}%
  \GalGet{#1}{1}{nopt}\,\,$\cdot$\,\,GT~\textbf{\GalGet{#1}{1}{answer}}%
  \end{minipage}}
\fi
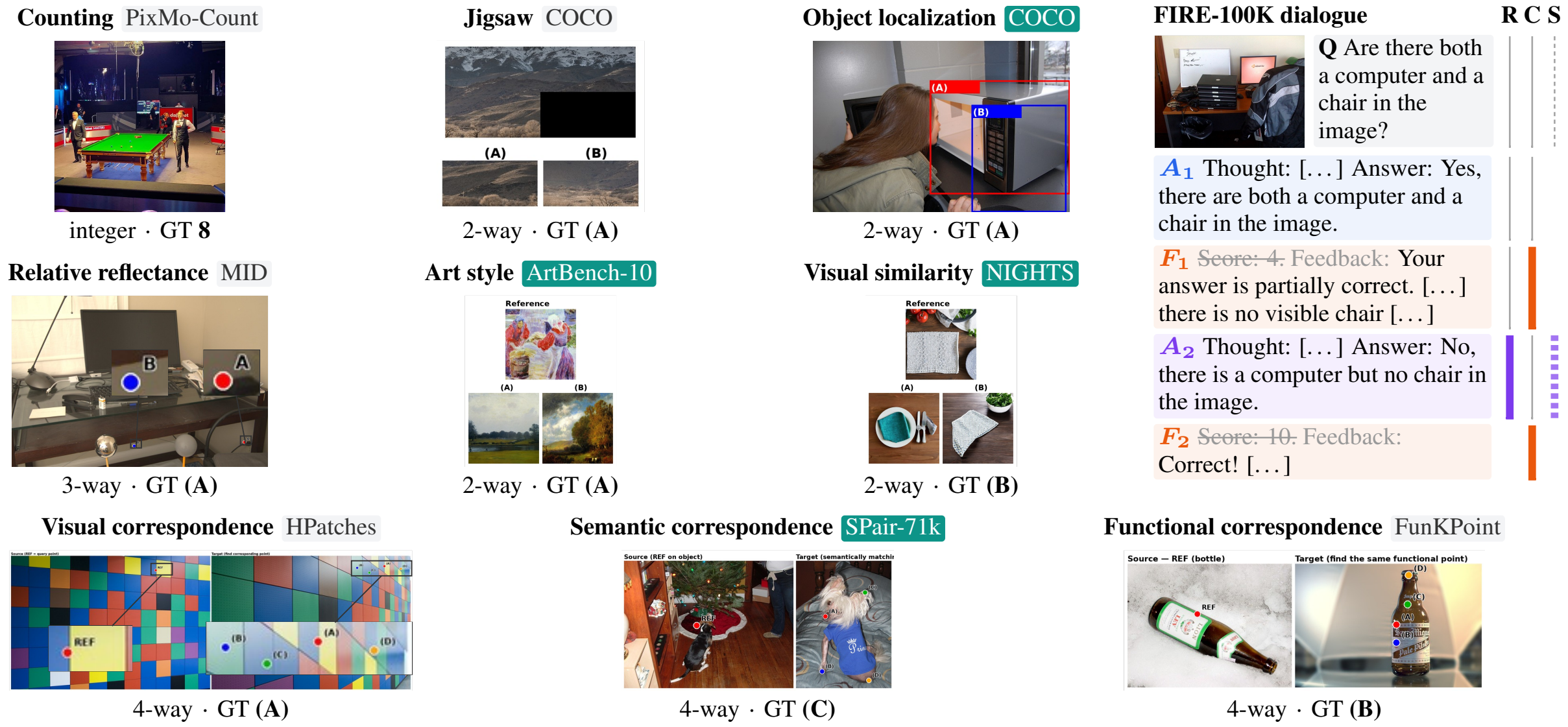
\begin{figure}[t]
\centering
\scriptsize
\begin{minipage}[t]{\dimexpr\textwidth-126pt\relax}\vspace{0pt}\centering
  \setlength\galW{\dimexpr(\linewidth-10pt)/3\relax}%
  \GalTile{counting}{Counting}{PixMo-Count}{0}{50pt}\hfill
  \GalTile{jigsaw}{Jigsaw}{COCO}{0}{50pt}\hfill
  \GalTile{object_localization}{Object localization}{COCO}{1}{50pt}\par\vspace{4pt}
  \GalTileO{relative_reflectance}{Relative reflectance}{MID}{0}{50pt}{%
    \GalMag{gallery_relative_reflectance_1.jpg}{805 77 842 107}{0.894}{0.128}{0.936}{0.178}{0.86,0.55}{13pt}%
    \GalMag{gallery_relative_reflectance_1.jpg}{418 65 455 95}{0.464}{0.108}{0.506}{0.158}{0.50,0.55}{13pt}}\hfill
  \GalTile{art_style}{Art style}{ArtBench-10}{1}{50pt}\hfill
  \GalTile{visual_similarity}{Visual similarity}{NIGHTS}{1}{50pt}
\end{minipage}\hfill
\begin{minipage}[t]{120pt}\vspace{0pt}
  \begin{tikzpicture}[
      x=1pt,y=1pt,
      turn/.style={anchor=north west,inner xsep=1.4pt,inner ysep=1.1pt,text width=95.2pt,
                   align=flush left,font=\scriptsize,rounded corners=1pt},
      lane/.style={line width=2.2pt},
      ctx/.style={line width=0.5pt,black!35},
      lh/.style={font=\scriptsize\bfseries,inner sep=0pt,anchor=base}]
    \node[anchor=base west,inner sep=0pt,font=\scriptsize\bfseries] at (0,-5.6) {FIRE-100K dialogue};
    \foreach \x/\l in {103.5/R,110/C,116.5/S}{\node[lh] at (\x,-5.6) {\l};}
    \node[anchor=north west,inner sep=0pt] (img) at (0,-9)
      {\GalImg{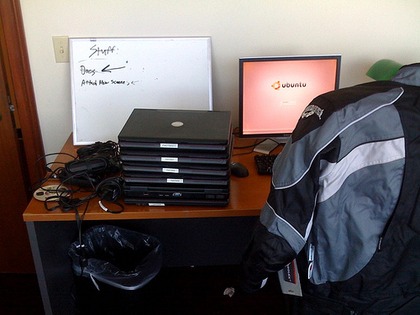}{44pt}{33pt}};
    \node[turn,fill=dpChip,text width=49.4pt] (q) at (46.4,-9)
      {\setlength\baselineskip{7.4pt}\textbf{Q} Are there both a computer and a chair in the image?};
    \node[turn,fill=dpBlue!8] (a1) at ([yshift=-1.6pt]img.south west)
      {\setlength\baselineskip{7.4pt}\textcolor{dpBlue}{\boldmath$\aone$} Thought: [\ldots] Answer: Yes, there are both a computer and a chair in the image.};
    \node[turn,fill=dpOrange!8] (f1) at ([yshift=-1.2pt]a1.south west)
      {\setlength\baselineskip{7.4pt}\textcolor{dpOrange}{\boldmath$\fone$} \textcolor{black!40}{\GalStrike{Score: 4.} Feedback:} Your answer is partially correct. [\ldots] there is no visible chair [\ldots]};
    \node[turn,fill=dpPurple!8] (a2) at ([yshift=-1.2pt]f1.south west)
      {\setlength\baselineskip{7.4pt}\textcolor{dpPurple}{\boldmath$\atwo$} Thought: [\ldots] Answer: No, there is a computer but no chair in the image.};
    \node[turn,fill=dpOrange!8] (f2) at ([yshift=-1.2pt]a2.south west)
      {\setlength\baselineskip{7.4pt}\textcolor{dpOrange}{\boldmath$F_2$} \textcolor{black!40}{\GalStrike{Score: 10.} Feedback:} Correct! [\ldots]};
    \foreach \x/\t in {103.5/q,103.5/a1,103.5/f1,110/q,110/a1,110/a2}
      {\draw[ctx] (\x,0 |- \t.north) ++(0,-0.6) -- (\x,0 |- \t.south) -- ++(0,0.6);}
    \draw[ctx,dash pattern=on 1.2pt off 1pt] (116.5,0 |- q.north) ++(0,-0.6) -- (116.5,0 |- q.south) -- ++(0,0.6);
    \foreach \x/\t/\c in {103.5/a2/dpPurple,110/f1/dpOrange,110/f2/dpOrange}
      {\draw[lane,\c] (\x,0 |- \t.north) ++(0,-0.6) -- (\x,0 |- \t.south) -- ++(0,0.6);}
    \draw[lane,dpPurple!70,dash pattern=on 1.6pt off 1.2pt] (116.5,0 |- a2.north) ++(0,-0.6) -- (116.5,0 |- a2.south) -- ++(0,0.6);
  \end{tikzpicture}
\end{minipage}\par\vspace{4pt}
\setlength\galW{\dimexpr(\textwidth-12pt)/3\relax}%
\GalTileO{visual_correspondence}{Visual correspondence}{HPatches}{0}{41pt}{%
  \GalMag{gallery_visual_correspondence_1.jpg}{316 258 364 284}{0.351}{0.827}{0.404}{0.910}{0.20,0.30}{13pt}%
  \GalMag{gallery_visual_correspondence_1.jpg}{765 256 900 290}{0.850}{0.821}{1.0}{0.929}{0.745,0.30}{15pt}}\hfill
\GalTile{semantic_correspondence}{Semantic correspondence}{SPair-71k}{1}{41pt}\hfill
\GalTile{functional_correspondence}{Functional correspondence}{FunKPoint}{0}{41pt}
\caption{Training data. Tiles: first record of each \corpus task in the frozen training snapshot (not hand-picked), shown as stored with the builders' markers (framed insets magnified about 3--5$\times$); options are coloured points (A red, B blue, C green, D orange) or images (reference on top, (A) left, (B) right); source (teal: near-duplicate-filtered against BLINK), format, ground truth (GT).
Right: abridged FIRE-100K dialogue (App.\ Fig.~\ref{fig:fireviews}); here $F_t$ is the teacher's feedback, not the policy's critique; bars: answer-refinement (R), critic (C) and single-turn (S) views (thick: trained turn; thin grey: context; dashed: format only, as yes/no dialogues are not in the S view).}
\label{fig:gallery}
\end{figure}

\paragraph{Perception corpus.}
\corpus has 9,000 perception problems, 1,000 for each of nine tasks (Table~\ref{tab:corpus}; builders in App.~\ref{app:corpus}).
Task construction follows Appendix~A of LIVR \citep{li2025livr}; we rebuilt every task from eight public datasets.
Labels come from human annotation (PixMo-Count \citep{deitke2024molmo}, SPair-71k \citep{min2019spair}, FunKPoint \citep{lai2021functional}, ArtBench-10 \citep{liao2022artbench}, NIGHTS \citep{fu2023dreamsim}), HPatches homographies \citep{balntas2017hpatches}, MID material maps and luminance \citep{murmann2019mid} or construction on COCO \citep{lin2014coco}.
Each problem is one lossless PNG (markers drawn in, multi-image inputs composited) with a short task template (Fig.~\ref{fig:gallery}).
Counting asks for an integer, and the other tasks offer two to four lettered options in BLINK's format \citep{fu2024blink}.

\begin{table}[t]
\caption{\corpus at a glance (1{,}000 composited training problems per task). Opt.: answer options. Filter: BLINK
near-duplicate filter. Early acc.: \rlans's on-policy training accuracy, steps 0--60 ($T{=}1.0$; App.~\ref{app:results}).
Brick-wall: no \base sample of $K{=}8$ solves it. Kept: curriculum subset (App.\ Table~\ref{tab:app-curriculum}).
$^{a}$Integer; correct if $1-|\hat y-y|/\max(y,3)\ge 0.75$. $^{b}$PixMo-Count test split only.
$^{c}$Composites vs.\ single BLINK images, so the check rarely fires.}
\label{tab:corpus}
\centering
\small
\setlength{\tabcolsep}{3pt}
\begin{tabularx}{\textwidth}{@{}l l >{\raggedright\arraybackslash}X c c r r r@{}}
\toprule
Task & Source & Ground truth from & Opt. & Filter & \makecell[r]{Early\\acc.} & \makecell[r]{Brick-\\wall \%} &
\makecell[r]{Kept} \\
\midrule
Counting & PixMo-Count & human count (2--10) & int.$^{a}$ & no$^{b}$ & 82.3 & 7.4 & 404 \\
Jigsaw & COCO & construction & 2 & no & 56.9 & 15.1 & 870 \\
Object localiz. & COCO & box vs.\ jittered box (IoU 0.2--0.5) & 2 & yes & 63.8 & 9.0 & 778 \\
Visual corr. & HPatches & homography & 4 & no & 24.7 & 45.4 & 614 \\
Semantic corr. & SPair-71k & human keypoints & 4 & yes & 30.8 & 40.9 & 652 \\
Functional corr. & FunKPoint & human functional keypoints & 4 & no & 24.8 & 43.6 & 629 \\
Rel.\ reflectance & MID & material map + luminance & 3 & no & 22.9 & 32.4 & 719 \\
Art style & ArtBench-10 & style label & 2 & yes$^{c}$ & 69.5 & 17.7 & 836 \\
Visual similarity & NIGHTS & human 2AFC vote & 2 & yes (triad) & 73.7 & 8.6 & 902 \\
\midrule
All nine & & & & & & 24.5 & 6{,}404 \\
\bottomrule
\end{tabularx}
\end{table}

\paragraph{Near-duplicate filter and audits.}
Four tasks (object localization, semantic correspondence, art style, visual similarity) are near-duplicate-filtered against the matching BLINK subtask: a problem is dropped when CLIP ViT-L/14 \citep{radford2021clip} cosine similarity ${\geq}\,0.95$, pHash distance ${<}\,8$ and SSIM ${>}\,0.95$ all agree.
For Art Style the check compares composites with single BLINK images, so it rarely fires.
The other five tasks were not checked against BLINK; counting is checked against the PixMo-Count test split instead.
An earlier build used proxy labels for three tasks, and a model-assisted audit found its synthetic visual-correspondence candidates within 3--10\,px of each other.
\corpus replaces the three proxies with HPatches homographies, MID material maps and NIGHTS human votes, and repairs shifted counting labels (App.~\ref{app:corpus}).

\paragraph{Difficulty profiling and curriculum.}
\base answers every problem $K{=}8$ times at temperature $T{=}1.0$, and the number correct sets its bucket: trivial (7--8), easy (4--6), medium (1--3) or brick-wall (0).
The corpus holds 854 trivial, 1,589 easy, 4,356 medium and 2,201 brick-wall problems (App.\ Figs.~\ref{fig:difficulty} and~\ref{fig:funnel}).
The correspondence tasks are the hardest (40.9--45.4\% brick-wall; Table~\ref{tab:corpus}) and counting the easiest (62.7\% trivial).
The curriculum subset keeps all easy and medium problems and a random 15\% of the trivial and of the brick-wall ones (seed 42): 6,404 of 9,000 (App.\ Table~\ref{tab:app-curriculum}).

\paragraph{SFT feedback mixture.}
FIRE-100K \citep{li2024fire} has 104,941 GPT-4V student--teacher dialogues; read from the feedback text, the teacher's first-round score averages 4.35 of 10, and 88.4\% of dialogues end at 10 (App.\ Table~\ref{tab:app-fire-stats}).
We resolve images, remove synthdog-en (misaligned image and text) and strip the teacher's scores; the remaining 100,035 dialogues feed a role-flipped critic view with loss on every feedback turn (Fig.~\ref{fig:gallery}, right; App.\ Fig.~\ref{fig:fireviews}).
Removing Visual Genome box and region dialogues leaves 91,161.
A random 30\% of their short-answer and open-ended dialogues become 22,407 single-turn rows, and the other 68,754 train answer refinement with loss on the final answer.
Only 13,559 of these 91,161 dialogues end in a yes/no answer and 2,910 in a multiple-choice answer, so we add LVLM-NLF \citep{chen2024dress} refinement, single-turn and critic rows, and A-OKVQA \citep{schwenk2022aokvqa}, ScienceQA \citep{lu2022scienceqa} and TallyQA \citep{acharya2019tallyqa} from the Cauldron \citep{laurencon2024idefics2}.
These nine files hold 260,442 rows (App.~\ref{app:sft}).

\section{Training recipe}
\label{sec:method}

\begin{figure}[t]
\centering
\definecolor{mtAone}{HTML}{2563EB}%
\definecolor{mtFone}{HTML}{EA580C}%
\definecolor{mtAtwo}{HTML}{7C3AED}%
\definecolor{mtBox}{HTML}{F3F4F6}%
\definecolor{mtLine}{HTML}{6B7280}%
\definecolor{mtRed}{HTML}{DC2626}%
\begin{tikzpicture}[
  font={\scriptsize\thickmuskip=3mu plus 2mu\relax\medmuskip=2mu plus 1mu\relax},
  >={Stealth[length=3.2pt,width=2.8pt]},
  every node/.style={inner sep=1.5pt},
  nbox/.style={draw=mtLine!80, rounded corners=2pt, fill=mtBox, align=center, line width=0.45pt},
  colbox/.style={rounded corners=2pt, align=center, anchor=north west},
  tab/.style={fill=white, inner sep=0.6pt, anchor=west, text=mtLine},
  head/.style={inner sep=0.6pt, anchor=south west, text=mtLine},
  flow/.style={->, draw=mtLine, line width=0.55pt},
]
\def\yT{0}        %
\def\yC{-0.71}    %
\def\yR{-1.28}    %
\def\yK{-2.36}    %
\def\yBus{-3.24}  %
\def\xA{2.9}\def\wA{3.22}    %
\def\xF{6.29}\def\wF{4.33}   %
\def\xB{10.79}\def\wB{2.97}  %
\def\xUp{2.45}               %
\def\mttok#1{{\color{#1}\rule[-0.15ex]{0.075cm}{0.16cm}\kern0.5pt\rule[-0.15ex]{0.075cm}{0.16cm}\kern0.5pt\rule[-0.15ex]{0.075cm}{0.16cm}\kern0.5pt\rule[-0.15ex]{0.075cm}{0.16cm}}}

\node[nbox, minimum width=0.56cm, minimum height=0.92cm, anchor=north west] (in) at (0,0.07) {};
\begin{scope}[shift={($(in.north)+(0,-0.08)$)}]
  \fill[white, draw=mtLine!80, line width=0.3pt] (-0.23,-0.38) rectangle (0.23,0);
  \fill[mtLine!35] (-0.23,-0.38) -- (-0.07,-0.16) -- (0.03,-0.28) -- (0.12,-0.18) -- (0.23,-0.38) -- cycle;
  \fill[mtRed] (-0.12,-0.09) circle (0.038);
  \fill[mtAone] (0.11,-0.08) circle (0.038);
\end{scope}
\node[anchor=south, inner sep=1pt] at (in.south) {$I,q$};
\node[nbox, fill=white, draw=black!75, line width=0.7pt, minimum width=1.88cm, minimum height=0.92cm, anchor=north west] (pol) at (0.68,0.07)
  {{\footnotesize\textbf{policy} $\pi_\theta$}\\[-0.5pt]\base{}\\[-0.5pt]+ shared LoRA};
\draw[flow] (in.east) -- (pol.west);

\node[colbox, draw=mtAone, fill=mtAone!8, line width=0.7pt, minimum width=\wA cm, minimum height=0.48cm] (a1) at (\xA,\yT)
  {{\color{mtAone}\textbf{$\aone$ answer}}\enspace$\langle$answer$\rangle$(X)};
\node[colbox, draw=mtFone, fill=mtFone!8, line width=0.7pt, minimum width=\wF cm, minimum height=0.48cm] (f1) at (\xF,\yT)
  {{\color{mtFone}\textbf{$\fone$ critique}}\enspace{\setlength{\fboxsep}{0.8pt}\fcolorbox{mtFone}{white}{CORRECT$\,|\,$INCORRECT}}};
\node[colbox, draw=mtAtwo, fill=mtAtwo!8, line width=0.7pt, minimum width=\wB cm, minimum height=0.48cm] (a2) at (\xB,\yT)
  {{\color{mtAtwo}\textbf{$\atwo$ revision}}\enspace$\langle$answer$\rangle$(Y)};
\draw[flow] (a1.east) -- (f1.west);
\draw[flow] (f1.east) -- (a2.west);
\node[draw=mtLine, dashed, rounded corners=3pt, line width=0.5pt, fit={(a1) (a2) ($(a1.north west)+(0,0.2)$)}, inner xsep=0.1cm, inner ysep=0.09cm] (vllm) {};
\node[tab] at ($(vllm.north west)+(0.12,0)$)
  {colocated vLLM in sleep mode, each step: wake, load merged LoRA, sample $K{=}8$ chains, sleep};
\draw[flow] ($(pol.east |- a1.west)+(0,0.07)$) coordinate (s0) -- (s0 -| a1.west);

\node[nbox, anchor=north west, minimum width={(\xB+\wB-\xA)*1cm}, minimum height=0.3cm, inner sep=0.5pt] (chk) at (\xA,\yC)
  {\textbf{rule-based checker} vs.\ hidden $y^\star$: strict $\langle$answer$\rangle$ letter $\to s_t$, boxed verdict $\to u$, format $\to m$};

\node[colbox, draw=mtAone, fill=white, line width=0.6pt, minimum width=\wA cm, minimum height=0.74cm] (ra1) at (\xA,\yR)
  {$R_{\aone}=0.27s_1+0.03m_1$\\[1.3pt]{\color{mtLine}correctness + format}};
\node[colbox, draw=mtFone, fill=white, line width=0.6pt, minimum width=\wF cm, minimum height=0.74cm] (rf) at (\xF,\yR)
  {$R_F=0.45\tilde D+0.45(2u{-}1)+0.1m_F$\\[1.3pt]{\color{mtFone}gate}: $\tilde D=\min(D,0)$ if $u{=}0$};
\node[colbox, draw=mtAtwo, fill=white, line width=0.6pt, minimum width=\wB cm, minimum height=0.74cm] (ra2) at (\xB,\yR)
  {$R_{\atwo}=0.27s_2+0.03m_2$\\[1.3pt]$+\,0.40(s_2-s_1)$ {\color{mtAtwo}shaping}};
\node[head] at ($(ra1.north west)+(0.06,-0.02)$) {response head};
\node[head] at ($(rf.north west)+(0.06,-0.02)$)  {feedback head (asymmetric gate)};
\node[head] at ($(ra2.north west)+(0.06,-0.02)$) {response head};

\node[colbox, draw=mtAone, fill=mtAone!8, line width=0.6pt, minimum width=\wA cm, minimum height=0.58cm] (ka1) at (\xA,\yK)
  {\mttok{mtAone}\ $\aone$ tokens $\leftarrow\hat A_{\aone}$\\[-1pt]KL $\beta{=}14$; $\hat A$ from step 280};
\node[colbox, draw=mtFone, fill=mtFone!8, line width=0.6pt, minimum width=\wF cm, minimum height=0.58cm] (kf) at (\xF,\yK)
  {\mttok{mtFone}\ $\fone$ tokens $\leftarrow\hat A_{F}$\\[-1pt]KL $\beta{=}0.02$};
\node[colbox, draw=mtAtwo, fill=mtAtwo!8, line width=0.6pt, minimum width=\wB cm, minimum height=0.58cm] (ka2) at (\xB,\yK)
  {\mttok{mtAtwo}\ $\atwo$ tokens $\leftarrow\hat A_{\atwo}$\\[-1pt]KL $\beta{=}0.02$};

\foreach \t/\c/\r/\k/\rr in {a1/mtAone/ra1/ka1/R_{\aone}, f1/mtFone/rf/kf/R_F, a2/mtAtwo/ra2/ka2/R_{\atwo}}{
  \coordinate (p) at ($(\t.south west)!0.9!(\t.south east)$);
  \draw[->, draw=\c, line width=0.6pt] (p) -- (p |- chk.north);
  \draw[->, draw=\c, line width=0.6pt] (p |- chk.south) -- (p |- \r.north);
  \draw[->, draw=\c, line width=0.6pt] (p |- \r.south) -- node[left, inner sep=1.5pt, xshift=-2pt, text=mtLine]{$-\,\mathrm{mean}_K(\rr)$} (p |- \k.north);
  \draw[draw=\c, line width=0.6pt] (p |- \k.south) -- (p |- 0,\yBus);
  \fill[\c] (p |- 0,\yBus) circle (0.035);
}

\coordinate (q) at ($(ka2.south west)!0.9!(ka2.south east)$);
\coordinate (q1) at ($(ka1.south west)!0.9!(ka1.south east)$);
\begin{scope}[on background layer]
  \draw[->, draw=black!75, line width=0.6pt] (q |- 0,\yBus) -- (\xUp,\yBus) -- (\xUp,0 |- pol.south);
\end{scope}
\node[fill=white, inner sep=0.8pt] at ($(\xUp,\yBus)!0.5!(q1 |- 0,\yBus)$) {AdamW step, shared LoRA};

\node[draw=mtAone!80, dashed, rounded corners=2pt, fill=mtAone!4, line width=0.45pt, anchor=north west,
      minimum width=2.45cm, minimum height=1.89cm] (inset) at (0,-1.12) {};
\node[anchor=north, inner sep=1pt] at ($(inset.north)+(0,-0.08)$) {\textbf{Inset: \rlans}};
\node[draw=mtAone, fill=mtAone!8, rounded corners=1.5pt, line width=0.6pt, inner sep=1.8pt] (ia) at ($(inset.north)+(0,-0.57)$)
  {{\color{mtAone}\textbf{$\aone$ only}}, $K{=}16$};
\node[anchor=north, align=center, inner sep=1pt] at ($(ia.south)+(0,-0.04)$)
  {$R=0.9c_1{+}0.1m_1$\\[-0.5pt]one $K$-group baseline\\[-0.5pt]KL $\beta{=}0.001$};
\end{tikzpicture}
\caption{Multi-turn GRPO (\rlref). One LoRA policy answers ($\aone$), critiques with a boxed verdict ($\fone$) and revises ($\atwo$). A rule-based checker scores each turn ($s_t$: correctness, $m$: format, $u{=}1$ if the verdict matches $\aone$'s correctness); each reward has its own $K$-group baseline and reaches only its turn's tokens. Inset: \rlans trains $\aone$ alone. App.\ Alg.~\ref{alg:mtgrpo} gives one training step as run.}
\label{fig:method}
\end{figure}
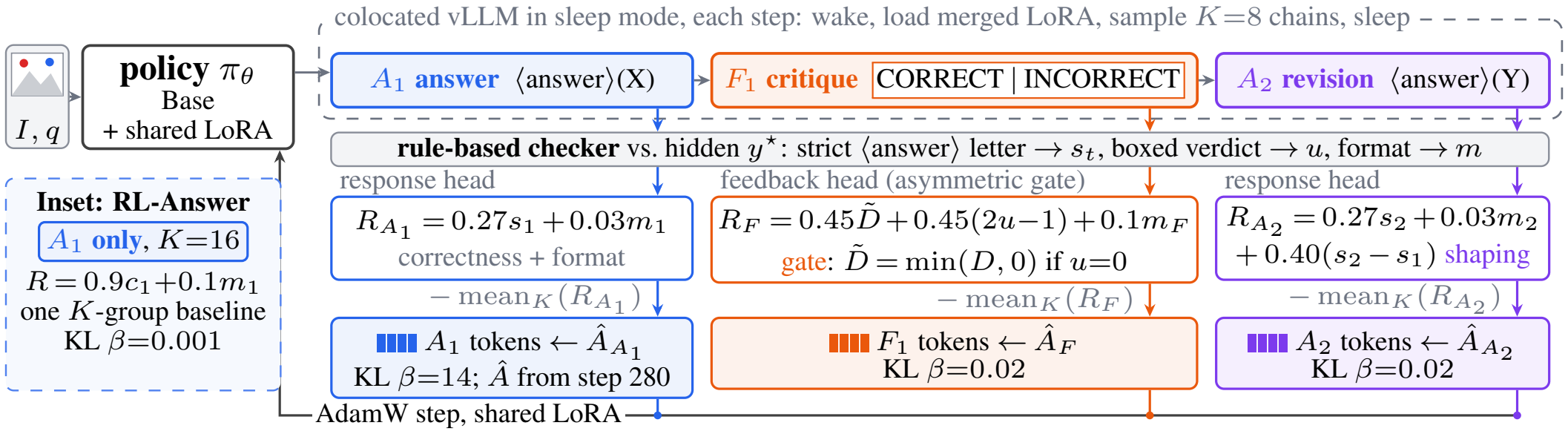

\paragraph{Shared setup and \rlans.}
Every model starts from \base; no RL run starts from \sftmix.
RL trains one LoRA adapter ($r{=}64$, $\alpha{=}128$, all linear layers; \citealp{hu2022lora}) with AdamW (learning rate $10^{-5}$, 8 prompts per step), Dr.GRPO advantages without standard-deviation scaling \citep{liu2025drgrpo} and a KL penalty towards \base.
\rlans runs single-turn GRPO \citep{shao2024deepseekmath} on $\aone$ with reward $0.9\,c_1+0.1\,m_1$ (correctness, format), $K{=}16$ samples per prompt and KL coefficient 0.001; we evaluate step 1000 of 1,120.

\paragraph{\rlref.}
One policy samples $K{=}8$ chains $\aone\to\fone\to\atwo$ per prompt (Fig.~\ref{fig:method}; App.\ Alg.~\ref{alg:mtgrpo}); $\fone$ sees $\aone$ and ends with a boxed \textsc{correct} or \textsc{incorrect} verdict, and $\atwo$ sees both.
With $s_t=\pm1$ for correctness under strict extraction (an option stated outside the \texttt{<answer>} tag counts as wrong) and $m_t$ for format, the response head gives $R_{A_t}=0.27\,s_t+0.03\,m_t$ and adds the shaping term $0.40\,(s_2-s_1)$ of SCoRe \citep{kumar2025score} to $R_{\atwo}$.
The feedback head gives $R_F=0.45\,(2u-1)+0.1\,m_F+0.45\,\tilde{D}$, where $u=1$ if the verdict matches $\aone$'s correctness, $m_F$ is the critique's format term and $\tilde{D}$ is the downstream effect $D=s_2+(s_2-s_1)$, cut to $\min(D,0)$ when $u=0$.
As run, the feedback head computed $u$ and $D$ with a permissive extractor that also accepts an option stated outside the tag (App.~\ref{app:rewards}).
The gate denies a wrong verdict downstream credit, so on a wrong $\aone$ an honest \textsc{incorrect} always out-scores a sycophantic \textsc{correct} (App.\ Table~\ref{tab:app-rewards}).
A first-turn KL coefficient of 14 (0.02 for $\fone$ and $\atwo$) and a 280-step freeze of the $\aone$ policy term anchor the first answer, adapting SCoRe's first stage.
\rlrefc uses $K{=}16$, DAPO dynamic sampling \citep{yu2025dapo}, an upper clip $\epsilon_{\mathrm{high}}{=}0.28$ and the curriculum subset.
We evaluate \rlref at step 1000 and \rlrefc at its final checkpoint. As run, old log-probabilities were recomputed with the current weights, so the importance ratio $\rho=\pi_\theta/\pi_{\mathrm{old}}$ is identically 1 and each update is REINFORCE with a group-mean baseline (App.~\ref{app:training}).

\begin{table}[t]
\caption{Per-task BLINK validation accuracy (\%; composited, exact matching; not comparable to official numbers).
$b$ ($c$): items only \rlans (only \base) gets right; $\Delta=(b-c)/n$ from unrounded values; $p$: exact McNemar,
Holm over 13 subtasks; $^{*}$nominal $p<0.05$. Macro rows: paired 95\% CI ($^{m}$macro rows only), $z$-test $p_z$,
pooled exact McNemar $p_{\mathrm{pool}}$. Rows sorted by $\Delta$ on \base-parseable items. $^{\dagger}$\base unparseable on 24/134 and 12/130
items; parseable-item $\Delta$ +6.4 and +9.3 (App.\ Table~\ref{tab:app-parse}). $^{\ddagger}$\base unparseable on 135/150.}
\label{tab:blink}
\centering
\footnotesize
\setlength{\tabcolsep}{2.2pt}
\newcommand{\hdr}[2]{\multicolumn{1}{c}{\parbox[b]{#1}{\centering\hspace{0pt}#2}}}
\begin{tabular}{@{}l r r r r@{\hspace{3pt}}l r r r r r@{}}
\toprule
 & & \multicolumn{2}{c}{Accuracy} & \multicolumn{5}{c}{\rlans vs.\ \base} & \multicolumn{2}{c}{Multi-turn GRPO} \\
\cmidrule(lr){3-4}\cmidrule(lr){5-9}\cmidrule(l){10-11}
Task & $n$ & \base & \hdr{3.3em}{\rlans} & $\Delta$ & {\scriptsize 95\% CI$^{m}$} & $b/c$ & $p$ & Holm & \hdr{3.1em}{\rlref} & \hdr{4.1em}{\rlrefc} \\
\midrule
\multicolumn{11}{@{}l}{\textcolor{trained}{\textit{Task types in \corpus}}} \\
Semantic corr. & 139 & 36.0 & 49.6 & \pos{+13.7}\rlap{$^{*}$} & & 34/15 & 0.0094 & 0.113 & 36.0 & 32.4 \\
Functional corr.$^{\dagger}$ & 130 & 26.2 & 36.2 & \pos{+10.0} & & 27/14 & 0.060 & 0.596 & 33.1 & 29.2 \\
Visual corr. & 172 & 48.8 & 57.0 & \pos{+8.1} & & 40/26 & 0.109 & 0.980 & 44.2 & 44.8 \\
Rel.\ reflectance$^{\dagger}$ & 134 & 33.6 & 51.5 & \pos{+17.9}\rlap{$^{*}$} & & 30/6 & $<$0.001 & $<$0.001 & 51.5 & 51.5 \\
Object localiz. & 122 & 52.5 & 58.2 & \pos{+5.7} & & 15/8 & 0.210 & 1.0 & 57.4 & 52.5 \\
Jigsaw & 150 & 74.7 & 75.3 & \pos{+0.7} & & 24/23 & 1.0 & 1.0 & 65.3 & 60.0 \\
Art style & 117 & 78.6 & 77.8 & \bad{$-$0.9} & & 8/9 & 1.0 & 1.0 & 66.7 & 65.0 \\
Counting & 120 & 71.7 & 67.5 & \bad{$-$4.2} & & 8/13 & 0.383 & 1.0 & 66.7 & 67.5 \\
Visual similarity & 135 & 87.4 & 83.0 & \bad{$-$4.4} & & 7/13 & 0.263 & 1.0 & 75.6 & 78.5 \\
\addlinespace[2pt]
\multicolumn{11}{@{}l}{\textcolor{heldout}{\textit{Held-out task types}}} \\
Relative depth & 124 & 81.5 & 85.5 & \pos{+4.0} & & 12/7 & 0.359 & 1.0 & 76.6 & 74.2 \\
Forensic detect. & 132 & 45.5 & 49.2 & \pos{+3.8} & & 20/15 & 0.500 & 1.0 & 44.7 & 42.4 \\
Multi-view reas. & 133 & 55.6 & 54.9 & \bad{$-$0.8} & & 0/1 & 1.0 & 1.0 & 55.6 & 57.1 \\
Spatial relation & 143 & 92.3 & 86.7 & \bad{$-$5.6}\rlap{$^{*}$} & & 2/10 & 0.039 & 0.424 & 76.2 & 74.8 \\
IQ Test$^{\ddagger}$ & 150 & 1.3 & 27.3 & -- & & 41/2 & -- & -- & 20.0 & 23.3 \\
\midrule
\multicolumn{6}{@{}l}{\textit{Macro averages}} & \textit{pooled} & $p_z$ & $p_{\mathrm{pool}}$ & & \\
All 13 scored & 1{,}751 & 60.3 & 64.0 & \pos{+3.7} & {\scriptsize[1.6, 5.8]} & 227/160 & 0.00065 & 0.00077 & 57.7 & 56.1 \\
\quad \base-parseable & 1{,}715 & 61.1 & 63.9 & \pos{+2.8} & {\scriptsize[0.6, 4.9]} & 208/160 & 0.011 & 0.014 & -- & -- \\
9 trained types & 1{,}219 & 56.6 & 61.8 & \pos{+5.2} & {\scriptsize[2.4, 7.9]} & 193/127 & 0.00023 & 0.00027 & 55.1 & 53.5 \\
\quad \base-parseable & 1{,}183 & 57.7 & 61.5 & \pos{+3.8} & {\scriptsize[1.1, 6.6]} & 174/127 & 0.0069 & 0.0079 & -- & -- \\
4 held-out types & 532 & 68.7 & 69.1 & \pos{+0.4} & {\scriptsize[$-$2.7, 3.4]} & 34/33 & 0.812 & 1.0 & 63.3 & 62.1 \\
\bottomrule
\end{tabular}
\end{table}

\paragraph{System and SFT.}
Every run uses one node with four A100-80GB GPUs; in RL, each GPU also hosts a colocated vLLM 0.12.0 engine \citep{kwon2023vllm} in sleep mode (Fig.~\ref{fig:method}).
We train \sftmix with ms-swift \citep{zhao2024swift} and ZeRO-2 \citep{rajbhandari2020zero}, updating the language model (vision encoder and aligner frozen) for one epoch: 2,035 steps at batch 128 and learning rate $10^{-6}$ (14.5\,h).
App.\ Table~\ref{tab:app-hparams} lists every setting of the four runs.

\section{Results}
\label{sec:results}
\raggedbottom

\paragraph{Protocol.}
We use the BLINK validation split \citep{fu2024blink} (14 subtasks, 1,901 items; multi-image items composited into one image like the training data), greedy decoding and exact matching in VLMEvalKit \citep{duan2024vlmevalkit}, without an LLM judge.
\base answers once with VLMEvalKit's default prompt; each RL model runs one $\aone\to\fone\to\atwo$ pass with the RL turn prompts (App.~\ref{app:prompts-rl}) wrapped around VLMEvalKit's question and is scored on the final answer, which is conservative for \rlans (trained on $\aone$ alone; App.~\ref{app:prompts-blink},~\ref{app:results}).
Unparseable outputs count as wrong; IQ Test is excluded from comparisons with \base (135 of 150 outputs unparseable).
Per-subtask tests are exact McNemar \citep{mcnemar1947}, Holm-corrected \citep{holm1979}; macro CIs and $p_z$ use a paired $z$-test, and $p_{\mathrm{pool}}$ is exact McNemar on the pooled discordant items.

\subsection{Single-turn GRPO improves BLINK on the trained task types}
\begin{figure}[t]
\centering
\includegraphics[width=\linewidth]{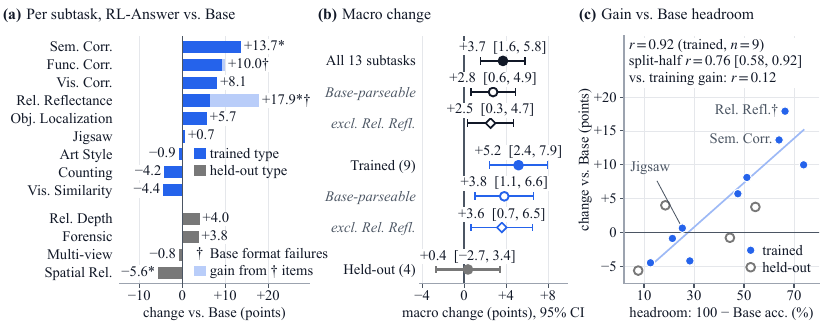}
\caption{Single-turn GRPO (\rlans) on BLINK.
(a)~Per-subtask change vs.\ \base, sorted by the change on \base-parseable items; * nominal $p<0.05$; $^{\dagger}$~\base format failures (light: gain from \base's unparseable items; App.\ Table~\ref{tab:app-parse}).
(b)~Macro change, paired 95\% CIs: all items (filled), \base-parseable items (hollow), without Relative Reflectance (diamonds; App.\ Table~\ref{tab:app-blink-agg}).
(c)~Gain vs.\ \base headroom; $r$ over the nine trained types (filled; held-out hollow), correlational since both share the \base term; bracket: 5th--95th percentile of split-half $r$; last line: correlation with the gain in on-policy training accuracy (App.\ Fig.~\ref{fig:dynamics}), which is largest on Jigsaw (+25.0; +0.7 on BLINK).}
\label{fig:blink}
\end{figure}

\rlans raises macro accuracy over 13 scored subtasks from 60.3\% to 64.0\% (+3.7 points, 95\%~CI [1.6,~5.8], $p_z{=}6.5{\times}10^{-4}$; Table~\ref{tab:blink}, Fig.~\ref{fig:blink}). The gain is 5.2 points on the nine trained task types (CI [2.4,~7.9]) and 0.4 on the four held-out ones ($p_z{=}0.81$).
\base's output is unparseable on 36 of 1,751 items; without them, the gain is +2.8 points (CI [0.6,~4.9]; 208 vs.\ 160 discordant items, $p_{\mathrm{pool}}{=}0.014$) and +3.8 on trained types (CI [1.1,~6.6], $p_{\mathrm{pool}}{=}0.008$), with held-out types flat (App.\ Table~\ref{tab:app-parse}).
Semantic Correspondence, near-duplicate-filtered against BLINK and free of \base format failures, gains 13.7 points (nominal $p{=}0.0094$).
Functional Correspondence (+10.0; +9.3 on \base-parseable items) and Visual Correspondence (+8.1), which were not near-duplicate-filtered, and Object Localization (+5.7) are positive but not individually significant.
Relative Reflectance gains 17.9 points, but only 6.4 on items where \base's output parses, and \rlans answers ``About the same'', the most frequent label, on 80\% of items (42.5\% of labels).
Spatial Relation drops 5.6 points (nominal $p{=}0.039$), Visual Similarity 4.4 and Counting 4.2 (n.s.).
Per-task gains track \base headroom ($r{=}0.92$, nine trained types; Fig.~\ref{fig:blink}c), not training-accuracy gains ($r{=}0.12$; App.\ Fig.~\ref{fig:dynamics}).

\subsection{The trained revision step mostly repairs answer format}
\begin{table}[t]
\centering
\captionsetup{font=small}
\caption{The revision step on BLINK (13 scored subtasks; $n=1{,}736$ / 1{,}695 / 1{,}719 matched log items). \WR/\RW:
wrong-to-right / right-to-wrong. Strict: the reward's extraction (wrong unless the \texttt{<answer>} tag
starts with an option letter); Unparsed $\aone$: first answers that strict extraction
cannot read. Stated option: both answers read through the option they state. $\Delta=\atwo-\aone$ (micro, points,
from unrounded values); $p$: exact McNemar; Final: macro accuracy (Table~\ref{tab:blink}). Per subtask: App.\
Table~\ref{tab:app-retag}.}
\label{tab:loop}
\footnotesize
\setlength{\tabcolsep}{3.0pt}
\begin{tabular}{@{}l r r r r r r r r r r r@{}}
\toprule
 & & \multicolumn{5}{c}{Strict} & \multicolumn{4}{c}{Stated option} & \\
\cmidrule(lr){3-7}\cmidrule(lr){8-11}
Model & \makecell[r]{Unparsed\\$\aone$} & $\aone$ & $\atwo$ & $\Delta$ & \WR/\RW & $p$ & $\aone$ & $\Delta$ & \WR/\RW & $p$ & Final \\
\midrule
\base & -- & -- & -- & -- & -- & -- & -- & -- & -- & -- & 60.3 \\
\rlans (prompted) & 7 & 64.8 & 63.7 & \bad{$-$1.1} & 25/44 & 0.029 & 64.8 & \bad{$-$1.1} & 25/44 & 0.029 & 64.0 \\
\rlref & 207 & 50.7 & 56.6 & \pos{+5.8} & 146/47 & $<$0.001 & 58.2 & \bad{$-$1.1} & 33/51 & 0.063 & 57.7 \\
\rlrefc & 156 & 51.8 & 55.4 & \pos{+3.6} & 97/35 & $<$0.001 & 57.5 & \bad{$-$1.2} & 16/37 & 0.0055 & 56.1 \\
\bottomrule
\end{tabular}

\vspace{6pt}
\caption{\sftmix vs.\ \base on general benchmarks (accuracy \%; one run, same judge; $\Delta$ from unrounded values;
others: App.~\ref{app:eval}).}
\label{tab:sft}
\setlength{\tabcolsep}{4.2pt}
\begin{tabular}{@{}l r r r r r r r r@{}}
\toprule
Benchmark & MMBench & ScienceQA & AI2D & SEED & OCRBench & ChartQA & MMMU & GQA \\
\midrule
\base & 84.1 & 88.1 & 83.8 & 77.2 & 87.4 & 87.4 & 53.3 & 58.7 \\
\sftmix & 84.2 & 88.1 & 83.7 & 76.9 & 87.1 & 86.4 & 52.1 & 56.2 \\
$\Delta$ & \pos{+0.1} & 0.0 & \bad{$-$0.1} & \bad{$-$0.2} & \bad{$-$0.3} & \bad{$-$1.0} & \bad{$-$1.2} & \bad{$-$2.5} \\
\bottomrule
\end{tabular}
\end{table}

Applied to \rlans, which never trained the critique and revision turns, the loop is net-harmful: 25 revisions on the 13 scored subtasks go from wrong to right (\WR) and 44 from right to wrong (\RW) ($p{=}0.029$; Table~\ref{tab:loop}).
Under the strict extraction of our reward, \rlref's revisions fix 146 first answers and break 47 (+5.8 points, $p{=}5.2{\times}10^{-13}$).
In 113 of these fixes the first answer already stated the right option (``Final answer: B'') without the required \texttt{<answer>} tag, and the revision only adds the tag (App.\ Fig.~\ref{fig:transcripts}c); 75 of them are on Art Style and Jigsaw (App.\ Table~\ref{tab:app-retag}).
Reading the option that each answer states, revisions do not correct errors on net (\rlref 33 vs.\ 51, $p{=}0.063$; \rlrefc 16 vs.\ 37, nominal $p{=}0.0055$), much like the prompted loop on \rlans.
A likely but untested explanation is the shaping term: it scores $\aone$ with strict extraction, so re-tagging a right but untagged first answer earns the repair reward (1.10 instead of 0.30; App.\ Table~\ref{tab:app-rewards}).
The $\fone$ verdicts detect wrong first answers at near-chance rates (Youden's $J$, the \textsc{incorrect} rate on wrong minus that on right first answers, is at most 0.042).
Read through their stated options, the multi-turn models' first answers trail \rlans's by 6.6--7.3 points, so their final accuracy (57.7\%, 56.1\%) stays below that of \rlans (64.0\%) and \base (60.3\%).

\subsection{\sftmix largely preserves general capability}
\sftmix stays within 1.3 points of \base on seven of eight general benchmarks \citep{liu2024mmbench,lu2022scienceqa,kembhavi2016ai2d,li2024seedbench,liu2024ocrbench,masry2022chartqa,yue2024mmmu,hudson2019gqa}, within 0.25 on four, and drops 2.5 on GQA (Table~\ref{tab:sft}).

\section{Limitations}
\label{sec:limitations}

(i)~The multi-turn models' weaker first answers keep their final accuracy below \rlans and \base; the gap (6.6--7.3 points when the stated option is read, 13.0--14.1 under strict extraction) is confounded with group size, the first-turn KL weight and the 280-step $\aone$ freeze.
(ii)~That the strict shaping term taught the revision turn to re-tag is our reading, not a tested result; the $\fone$ verdict is near chance ($J\le0.042$), so we claim no learned self-verification.
(iii)~We use one seed and one model family; how checkpoint 1000 was chosen is undocumented, and BLINK validation, our only evaluation split, may have informed it.
(iv)~Relative Reflectance's +17.9 combines format compliance with a preference for the majority option ``About the same'' (+6.4 on \base-parseable items); Spatial Relation regresses ($-5.6$, nominal $p{=}0.039$).
(v)~Composited, exact-match BLINK is not comparable to official results; the near-duplicate filter covers four tasks (Art Style only nominally), not Functional or Visual Correspondence.
(vi)~RL models were not evaluated on general benchmarks; \sftmix's critique loop lowered HallusionBench (39.9 vs.\ 53.0 single-turn, different prompts), so we make no hallucination claim.
App.~\ref{app:other} lists other designs; App.~\ref{app:caveats}, every caveat.

\section{Conclusion}
\label{sec:conclusion}

We built \corpus (9,000 verifiable perception problems following the LIVR recipe), \sftmix (a feedback mixture whose model stays close to the base model on general benchmarks) and a multi-turn GRPO system.
Single-turn GRPO on \corpus improves BLINK on the trained task types, also on items where the base model's output parses.
Training the loop with our reward did not make revision net-corrective, and final accuracy stayed below single-turn GRPO and the base model; the reward pays for re-tagging, a likely but untested cause.
A shaping term that scores the first answer by the option it states, and leaves the tag to the format term, is the next thing to test.

\bibliographystyle{plainnat}
\bibliography{references}

\clearpage
\appendix

\ifdefined\extrafloats\extrafloats{64}\fi
\renewcommand{\topfraction}{0.95}
\renewcommand{\bottomfraction}{0.6}
\renewcommand{\textfraction}{0.05}
\renewcommand{\floatpagefraction}{0.85}
\setcounter{topnumber}{4}
\setcounter{bottomnumber}{2}
\setcounter{totalnumber}{6}
\raggedbottom
\makeatletter
\setlength{\@fptop}{0pt}
\setlength{\@fpsep}{18pt plus 4pt minus 2pt}
\setlength{\@fpbot}{0pt plus 1fil}
\newcommand{\appneedspace}[1]{\par\penalty-100\begingroup\dimen@=#1\relax\dimen@ii=\pagegoal
  \advance\dimen@ii-\pagetotal\ifdim\dimen@>\dimen@ii\ifdim\dimen@ii>\z@\vfil\fi\break\fi\endgroup}
\makeatother
\let\appOrigTable\table
\let\endappOrigTable\endtable
\renewenvironment{table}[1][]{\appOrigTable[htbp]}{\endappOrigTable}
\definecolor{appBox}{HTML}{F3F4F6}
\definecolor{appFrame}{HTML}{787878}
\definecolor{appAone}{HTML}{2563EB}
\definecolor{appFone}{HTML}{EA580C}
\definecolor{appAtwo}{HTML}{7C3AED}
\lstdefinestyle{appprompt}{basicstyle=\ttfamily\scriptsize,columns=fullflexible,keepspaces=true,
  breaklines=true,breakatwhitespace=true,showstringspaces=false,upquote=true,
  aboveskip=0pt,belowskip=0pt,escapeinside={(*}{*)}}
\newtcblisting{promptbox}[2][appFrame]{listing only,breakable,enhanced,
  listing options={style=appprompt},colback=appBox,colframe=#1,boxrule=0.5pt,arc=1pt,
  left=3pt,right=3pt,top=2pt,bottom=2pt,fonttitle=\footnotesize\bfseries,coltitle=white,
  colbacktitle=#1,title={#2},before skip=4pt,after skip=6pt}
\newtcblisting{promptboxU}[2][appFrame]{listing only,enhanced,
  listing options={style=appprompt},colback=appBox,colframe=#1,boxrule=0.5pt,arc=1pt,
  left=3pt,right=3pt,top=2pt,bottom=2pt,fonttitle=\footnotesize\bfseries,coltitle=white,
  colbacktitle=#1,title={#2},before skip=4pt,after skip=6pt}%
\newcommand{\appinput}[1]{\IfFileExists{#1.tex}{\input{#1}}{\par\noindent
  \fbox{\footnotesize\textcolor{darkred}{missing file: \texttt{\detokenize{#1.tex}}}}\par}}
\newcommand{\appgraphic}[1]{\IfFileExists{#1}{\includegraphics[width=\linewidth]{#1}}{%
  \fbox{\footnotesize\textcolor{darkred}{missing file: \texttt{\detokenize{#1}}}}}}
\newcommand{\apptask}[1]{\textrm{\textbf{#1}}}%

\section{Corpus construction}
\label{app:corpus}

\corpus follows the task construction of LIVR \citep[App.~A]{li2025livr}.
Each of its nine tasks is produced by a deterministic builder from one public dataset (Table~\ref{tab:app-builders}).
A record stores the question, the ground truth, an answer type, an option string, one image path, the task name and the split.
Multiple-choice ground truth is a letter in parentheses, such as ``(A)'', as in BLINK; counting ground truth is an integer.
The reported runs read a frozen snapshot of 9 tasks $\times$ 1,000 = 9,000 training problems with no validation split.
\rlans and \rlref train on the full snapshot.
\rlrefc trains on a curriculum subset of 6,404 problems whose questions are identical to those in the snapshot (App.~\ref{app:corpus-difficulty}).

\subsection{Task builders}
Every builder uses seed 42, writes one lossless PNG per problem at native resolution and shuffles the option letters per problem.
Markers for options A--D are red, blue, green and orange, and the reference point of the correspondence tasks is a red circle labelled REF.
Tasks with several input images are composited into one image: a reference above two candidates (art style, visual similarity), a masked canvas above two patches (jigsaw), or source and target side by side (the three correspondence tasks).
Object localization draws both boxes on the image, and relative reflectance draws both points.
Each builder also defines validation and test splits from its own source pool; these are discarded.
During training and profiling, Qwen2.5-VL resizes each image to between 200,704 and 401,408 pixels.

\begin{table}[h]
\caption{Per-task builders of \corpus. Every builder uses seed 42, saves lossless PNG at native resolution and
shuffles the option letters per sample; option markers are red, blue, green and orange in order A--D. Splits give
the builder's train / validation / test constants; only the training split (1{,}000 per task) enters the corpus.
Near-duplicate filter: a candidate is removed only if its CLIP ViT-L/14 \citep{radford2021clip} cosine similarity
to some reference image is $\ge 0.95$ \emph{and} its pHash Hamming distance is $<8$ with SSIM $>0.95$ on
$64\times64$ greyscale thumbnails. The builds printed the number of removed items to job logs; we do not report it.}
\label{tab:app-builders}
\centering
\footnotesize
\setlength{\tabcolsep}{3pt}
\begin{tabularx}{\textwidth}{@{}>{\raggedright\arraybackslash}p{1.55cm} >{\raggedright\arraybackslash}X c
  >{\raggedright\arraybackslash}p{2.6cm} r@{}}
\toprule
Task & Source, construction and distractors & Opt. & Near-duplicate filter & Splits \\
\midrule
Counting & PixMo-Count \citep{deitke2024molmo}: images with a human count of 2--10 objects, about 111 per
  count; images whose URL fails to load are skipped. Open-ended integer answer. & int. & PixMo-Count test images
  only (not BLINK) & 1000/534/528 \\
\addlinespace
Jigsaw & COCO 2017 \citep{lin2014coco}: a $400\times h$ crop, $h\in[170,230]$, with its bottom-right quadrant
  blacked out. Distractor: a same-size patch of the same image that overlaps the crop but not the true patch, with
  centres at least half the shorter crop side apart. & 2 & none & 1000/250/150 \\
\addlinespace
Object localization & COCO 2017 \citep{lin2014coco}: non-crowd instances whose box covers 15--50\% of the
  image and whose mask fills at least 60\% of the box. Distractor: each box coordinate jittered by up to 200~px until
  the IoU with the true box is in $[0.2,0.5]$; both boxes are drawn. The question says ``the object'' and does
  not name the class (a builder quirk). & 2 & BLINK (annotated image, plus a pass on
  blurred greyscale copies) & 1000/250/122 \\
\addlinespace
Visual corr. & HPatches \citep{balntas2017hpatches}: 116 viewpoint and illumination sequences, image pairs at
  least two frames apart. A random source pixel is mapped by the ground-truth homography; three random distractor
  pixels lie 60--250~px from it and at least 60~px apart. & 4 & none & 1000/500/700 \\
\addlinespace
Semantic corr. & SPair-71k \citep{min2019spair}: training pairs with at least four annotated keypoint
  matches. The reference is one keypoint; the distractors are three other annotated keypoints on the target, at
  least 60~px apart. & 4 & BLINK (source and target images; drop the pair if either matches) & 1000/250/139 \\
\addlinespace
Functional corr. & FunKPoint \citep{lai2021functional}: image-disjoint 80/10/10 split; the two images share
  an action. The answer is the same functional keypoint on the target; the distractors are three of the other four
  keypoints, at least 30~px apart. & 4 & none & 1000/144/146 \\
\addlinespace
Relative reflectance & MID \citep{murmann2019mid}: two disks (radius 15~px) at least 80~px apart. The same
  majority material gives ``about the same''; otherwise the darker disk by mean linear luminance of one RGB frame.
  Pairs with a relative difference below 0.10 are skipped. & 3 & none &
  1000/250/134 \\
\addlinespace
Art style & ArtBench-10 \citep{liao2022artbench}: a reference painting, a second painting of the same style
  and one of a different style, stacked into one composite. & 2 & BLINK (composite vs.\ single paintings) &
  1000/250/117 \\
\addlinespace
Visual similarity & NIGHTS \citep{fu2023dreamsim}: training triads labelled by the human two-alternative
  majority vote; ties are skipped. Same composite layout as art style. & 2 & BLINK (reference and both candidates
  must pass) & 1000/250/135 \\
\bottomrule
\end{tabularx}
\end{table}

\subsection{The earlier build}
\corpus is our second build of these tasks (Table~\ref{tab:app-v1v2}).
The first build (v1) trained the earlier runs in App.~\ref{app:other}.
Where a source was unavailable, v1 used a proxy: random homographies on COCO images for visual correspondence, COCO luminance for relative reflectance, and colour-histogram similarity for visual similarity.
A model-assisted spot audit of 100 v1 problems per task found that the visual-correspondence candidates lay within 3--10\,px of each other, so the answer could not be read from the image.
The rebuild replaces the three proxies with HPatches homographies, MID material maps and NIGHTS human votes.
It also stores lossless PNGs, makes counting an open-ended integer task and adds the BLINK near-duplicate filter.

\begin{table}[h]
\caption{What changed between our earlier corpus build (v1) and \corpus. The v1 build trained the earlier runs in
App.~\ref{app:other}, including v8b. A model-assisted spot audit of v1 (100 samples per task) rated the ground truth
of art style 97\% and of visual correspondence 92\% correct, but found the v1 visual-correspondence candidates
clustered within 3--10~px of each other, so the task could not be learned from the image.}
\label{tab:app-v1v2}
\centering
\footnotesize
\setlength{\tabcolsep}{4pt}
\begin{tabularx}{\textwidth}{@{}>{\raggedright\arraybackslash}p{2.2cm} >{\raggedright\arraybackslash}X
  >{\raggedright\arraybackslash}X@{}}
\toprule
Aspect & Earlier build (v1) & \corpus \\
\midrule
Images & JPEG (quality 85), resized & lossless PNG, native resolution \\
Near-duplicate filter & none & against BLINK for four tasks (Table~\ref{tab:app-builders}) \\
Per-task size & 1{,}200 generated, trimmed to 1{,}000 & fixed train / validation / test constants \\
\addlinespace
Counting & four-option numeric multiple choice (values 1--15) & open-ended integer, 2--10 objects \\
Jigsaw & scrambled-tile arrangement, four options & missing bottom-right quadrant, two options \\
Object localization & four candidate boxes & one jittered distractor box, two options \\
Visual corr. & synthetic random homographies on COCO images & real HPatches homographies \\
Semantic corr. & SPair-71k & SPair-71k, BLINK filter on source and target images \\
Functional corr. & FunKPoint, with a cross-category SPair-71k fallback & FunKPoint only \\
Relative reflectance & MID albedo if present, otherwise COCO luminance; ``same'' threshold 0.08 & MID material map and
  linear luminance; skip threshold 0.10; class quotas \\
Visual similarity & COCO same/different-scene pairs scored by a colour-histogram proxy & NIGHTS human votes \\
Art style & ArtBench-10 & ArtBench-10, new composite, BLINK filter \\
Extra task & relative depth (NYUv2) as a tenth task & none \\
\bottomrule
\end{tabularx}
\end{table}

\subsection{Near-duplicate filter}
Four tasks are filtered against the images of the matching BLINK subtask: object localization, semantic correspondence, art style and visual similarity.
A candidate is removed only if three signals agree: CLIP ViT-L/14 \citep{radford2021clip} cosine similarity of at least 0.95 to some BLINK image, a pHash Hamming distance below 8, and SSIM above 0.95 on $64\times64$ greyscale thumbnails.
The compared images differ by task.
Object localization compares the annotated image, with both boxes drawn, and adds a pHash and SSIM pass on Gaussian-blurred greyscale copies.
Semantic correspondence compares the raw source and target images and drops the pair if either one matches.
Visual similarity requires the reference and both candidates to pass.
Art style compares the three-painting composite with single BLINK paintings, so its check is unlikely to fire.
Counting applies the same rule against the PixMo-Count test split instead of BLINK.
Jigsaw, visual correspondence, functional correspondence and relative reflectance are not checked against BLINK.
Because the rule requires all three signals, it removes only near-identical images.
The builds wrote removal counts only to job logs, and we do not report them.

\subsection{Counting label repair}
The first counting build paired downloaded images with their source rows in lockstep but skipped images whose download failed.
Each failure therefore shifted the object label of every later question by one position; an image of a wallet, for example, carried the question ``How many people are in the image?''.
Counts were saved together with their image paths, so only the object label in the question was affected.
We fixed the builder and repaired the stored questions without downloading again.
Each image filename encodes the image's index in the deterministic source list, so the repair rebuilds that list with the original seed and rewrites the label of each question.

\subsection{Difficulty profiling and curriculum}
\label{app:corpus-difficulty}
\begin{figure}[htbp]
\centering
\includegraphics[width=\linewidth]{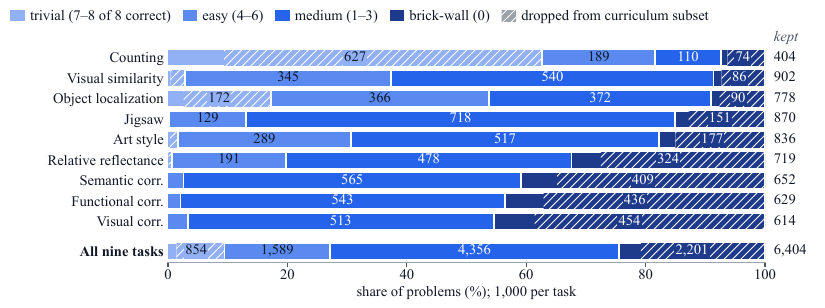}
\caption{Base-model difficulty of each \corpus task, from profiling every problem with $K{=}8$ samples of \base
($T{=}1.0$, top-$p$ 0.9, at most 200 tokens, strict extraction). Buckets count the correct samples: trivial 7--8,
easy 4--6, medium 1--3, brick-wall 0. The curriculum subset of \rlrefc keeps all easy and medium problems and a random
15\% of the trivial and brick-wall problems of each task (6,404 of 9,000; Table~\ref{tab:app-curriculum}).}
\label{fig:difficulty}
\end{figure}

Before RL, we profile every problem with \base.
The profiler uses the training $\aone$ prompt (App.~\ref{app:prompts-rl}), draws $K{=}8$ samples at temperature 1.0 and top-$p$ 0.9 with at most 200 new tokens, and scores each sample with strict answer extraction (App.~\ref{app:rewards}).
A problem is \emph{trivial} if 7 or 8 samples are correct, \emph{easy} for 4--6, \emph{medium} for 1--3 and \emph{brick-wall} for none.
Over the corpus, 854 problems (9.5\%) are trivial, 1,589 (17.7\%) easy, 4,356 (48.4\%) medium and 2,201 (24.5\%) brick-wall (Table~\ref{tab:app-curriculum}, Fig.~\ref{fig:difficulty}).
Counting is the easiest task, with 62.7\% of its problems trivial.
The three correspondence tasks are the hardest: none of their problems is trivial, and 40.9--45.4\% are brick-wall.
If every problem of a task were solved with the same probability of 0.25, about the early training accuracy on these tasks (Table~\ref{tab:corpus}), only $0.75^8\approx10\%$ would be brick-wall, so on these tasks the base model's failures concentrate on a subset of problems that it never solves.
The 200-token cap is below the training cap of 386 tokens, and a truncated answer counts as wrong, so the profile may overstate difficulty.

The curriculum subset keeps every easy and medium problem and a random 15\% of each task's trivial and brick-wall problems (seed 42).
It retains 6,404 of the 9,000 problems and drops 2,596; per task it ranges from 404 counting problems to 902 visual-similarity problems.
Only \rlrefc trains on it.
A later variant of the corpus replaced the questions of the three correspondence tasks with the longer prompts of LIVR (App.~\ref{app:prompts-tasks}) and left the other 6,000 questions unchanged.
Profiling that variant gave even more brick-wall problems on the three tasks (53.1--77.4\%).
No reported run used it.

\begin{table}[h]
\caption{Difficulty profile of \corpus and the curriculum subset of \rlrefc. \base answered every problem $K{=}8$
times ($T{=}1.0$, top-$p$ 0.9, at most 200 new tokens, strict answer extraction), and the number of correct samples
sets the bucket: trivial 7--8, easy 4--6, medium 1--3, brick-wall 0. Each task has 1{,}000 problems, so a count
divided by 10 is a percentage. The subset keeps every easy and medium problem
and a random 15\% of the trivial and of the brick-wall problems (seed 42): 6{,}404 of 9{,}000 problems. The three
correspondence tasks have the most brick-wall problems (40.9--45.4\%) and counting the most trivial ones (62.7\%).
A later corpus variant with LIVR's verbatim correspondence prompts, not used for any reported run, profiled harder
still (53.1--77.4\% brick-wall on the same three tasks).}
\label{tab:app-curriculum}
\centering
\footnotesize
\setlength{\tabcolsep}{5pt}
\begin{tabular}{@{}l r r r r r r r@{}}
\toprule
 & \multicolumn{4}{c}{\base $K{=}8$ bucket (problems)} & \multicolumn{3}{c}{Curriculum subset} \\
\cmidrule(lr){2-5}\cmidrule(l){6-8}
Task & Trivial & Easy & Medium & Brick-wall & Trivial & Brick-wall & All kept \\
\midrule
Counting & 627 & 189 & 110 & 74 & 94 & 11 & 404 \\
Jigsaw & 2 & 129 & 718 & 151 & 0 & 23 & 870 \\
Object localiz. & 172 & 366 & 372 & 90 & 26 & 14 & 778 \\
Visual corr. & 0 & 33 & 513 & 454 & 0 & 68 & 614 \\
Semantic corr. & 0 & 26 & 565 & 409 & 0 & 61 & 652 \\
Functional corr. & 0 & 21 & 543 & 436 & 0 & 65 & 629 \\
Rel.\ reflectance & 7 & 191 & 478 & 324 & 1 & 49 & 719 \\
Art style & 17 & 289 & 517 & 177 & 3 & 27 & 836 \\
Visual similarity & 29 & 345 & 540 & 86 & 4 & 13 & 902 \\
\midrule
All nine & 854 & 1{,}589 & 4{,}356 & 2{,}201 & 128 & 331 & 6{,}404 \\
\quad share of all problems (\%) & 9.5 & 17.7 & 48.4 & 24.5 & & & 71.2 \\
\bottomrule
\end{tabular}
\end{table}

\input{curation_funnel}

\subsection{Examples}
Fig.~\ref{fig:gallery-full} shows the first two records of each task in the frozen snapshot, in file order.
Questions, options and ground truth are shown as stored.

\ifdefined\GalSet\else
\definecolor{dpChip}{HTML}{F3F4F6}
\definecolor{dpTeal}{HTML}{0D9488}
\definecolor{dpBlue}{HTML}{2563EB}
\definecolor{dpOrange}{HTML}{EA580C}
\definecolor{dpPurple}{HTML}{7C3AED}
\def\GalSet#1#2#3#4{\expandafter\gdef\csname gal@#1@#2@#3\endcsname{#4}}
\def\GalGet#1#2#3{\ifcsname gal@#1@#2@#3\endcsname\csname gal@#1@#2@#3\endcsname
  \else\textcolor{darkred}{\textbf{??}}\fi}%
\InputIfFileExists{gallery_records.tex}{}%
  {\typeout{WARNING gallery: gallery_records.tex not found (run analysis/make_gallery.py)}}
\newcommand\GalImg[3]{\begin{minipage}[c][#3][c]{#2}\centering
  \IfFileExists{#1}%
    {\tikz\node[inner sep=0pt,outer sep=0pt,draw=black!22,line width=0.3pt]
       {\includegraphics[width=\dimexpr#2-0.6pt\relax,height=\dimexpr#3-0.6pt\relax,keepaspectratio]{#1}};}%
    {\tikz\node[draw=darkred,minimum width=#2-0.4pt,minimum height=#3-0.4pt,inner sep=0pt,
       font=\scriptsize,text=darkred]{image missing};}%
  \end{minipage}}
\newcommand\GalSrc[2]{\ifnum#2=1
    \tikz[baseline=(c.base)]\node[fill=dpTeal,text=white,rounded corners=1pt,inner xsep=1.2pt,
      inner ysep=0.6pt,text height=5pt,text depth=1.4pt,font=\scriptsize](c){#1};%
  \else
    \tikz[baseline=(c.base)]\node[fill=dpChip,text=black!80,rounded corners=1pt,inner xsep=1.2pt,
      inner ysep=0.6pt,text height=5pt,text depth=1.4pt,font=\scriptsize](c){#1};%
  \fi}
\newcommand\GalStrike[1]{{\setbox0\hbox{#1}\rlap{\rule[0.55ex]{\wd0}{0.45pt}}\box0}}
\fi
\ifdefined\GalFullRowH\else
\newlength\galFH
\def\galSameQ{same question as (1)}
\newcommand\GalQdiff[2]{\expandafter\ifx\csname gal@#1@2@qdiff\endcsname\galSameQ\else#2\GalGet{#1}{2}{qdiff}\fi}
\newcommand\GalFullRowH[6]{\noindent
  \begin{minipage}[t]{0.42\textwidth}\vspace{0pt}\scriptsize\raggedright\setlength\baselineskip{7.8pt}%
    \textbf{#2}\,\,\GalSrc{#3}{#4}\par\vspace{1.5pt}
    \textit{Ground truth:} #5\par
    \textit{BLINK:} #6\par\vspace{1.5pt}
    \textit{Question:} \GalGet{#1}{1}{question}\par\vspace{1pt}
    \textit{Options:} \GalGet{#1}{1}{options}\par
  \end{minipage}\hfill
  \begin{minipage}[t]{0.277\textwidth}\vspace{0pt}\scriptsize\centering
    \GalImg{gallery_#1_1.jpg}{\linewidth}{\galFH}\par\vspace{1.5pt}
    (1) GT~\textbf{\GalGet{#1}{1}{answer}}\,\,$\cdot$\,\,line \GalGet{#1}{1}{line}\par
  \end{minipage}\hfill
  \begin{minipage}[t]{0.277\textwidth}\vspace{0pt}\scriptsize\centering
    \GalImg{gallery_#1_2.jpg}{\linewidth}{\galFH}\par\vspace{1.5pt}
    (2) GT~\textbf{\GalGet{#1}{2}{answer}}\,\,$\cdot$\,\,line \GalGet{#1}{2}{line}\GalQdiff{#1}{\par}\par
  \end{minipage}\par\vspace{3.5pt}{\color{black!15}\hrule}\vspace{3.5pt}}
\def\galOvOne{}
\newcommand\GalFullRowW[6]{\noindent
  \begin{minipage}[t]{\textwidth}\scriptsize\raggedright\setlength\baselineskip{7.8pt}%
    \textbf{#2}\,\,\GalSrc{#3}{#4}\quad \textit{Ground truth:} #5\quad \textit{BLINK:} #6\par\vspace{1.5pt}
    \textit{Question (1):} \GalGet{#1}{1}{question}\quad \textit{Options:} \GalGet{#1}{1}{options}\par\vspace{2.5pt}
    \begin{minipage}[t]{0.493\textwidth}\centering
      \ifx\galOvOne\empty\GalImg{gallery_#1_1.jpg}{\linewidth}{\galFH}%
      \else\GalImgO{gallery_#1_1.jpg}{\linewidth}{\galFH}{\galOvOne}\fi\par\vspace{1.5pt}
      (1) GT~\textbf{\GalGet{#1}{1}{answer}}\,\,$\cdot$\,\,line \GalGet{#1}{1}{line}\par
    \end{minipage}\hfill
    \begin{minipage}[t]{0.493\textwidth}\centering
      \GalImg{gallery_#1_2.jpg}{\linewidth}{\galFH}\par\vspace{1.5pt}
      (2) GT~\textbf{\GalGet{#1}{2}{answer}}\,\,$\cdot$\,\,line \GalGet{#1}{2}{line}\GalQdiff{#1}{\,\,$\cdot$\,\,}\par
    \end{minipage}
  \end{minipage}\par\vspace{4pt}{\color{black!15}\hrule}\vspace{4pt}}
\fi
\begin{figure}[p]
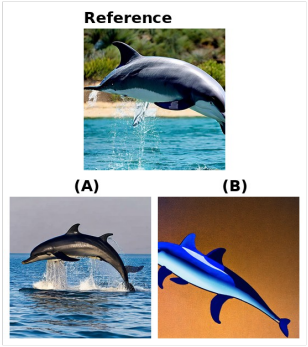

\centering
\setlength\galFH{65pt}
{\scriptsize\noindent\begin{minipage}[t]{0.42\textwidth}\textbf{Task, source, ground truth, BLINK filter; question and options of record (1)}\end{minipage}\hfill
 \begin{minipage}[t]{0.277\textwidth}\centering\textbf{Record (1)}\end{minipage}\hfill
 \begin{minipage}[t]{0.277\textwidth}\centering\textbf{Record (2)}\end{minipage}\par}
\vspace{2pt}{\color{black!40}\hrule}\vspace{3.5pt}
\GalFullRowH{counting}{Counting}{PixMo-Count}{0}%
  {human count $c\in\{2,\dots,10\}$; an integer answer is correct when $1-|\hat y-y|/\max(y,3)\geq 0.75$.}%
  {not checked; deduplicated against the PixMo-Count test split instead.}
\GalFullRowH{jigsaw}{Jigsaw}{COCO 2017}{0}%
  {construction: the bottom-right quadrant is blacked out; the distractor patch comes from a non-overlapping region of the same image, centre $\geq 0.5\cdot$min side away.}%
  {not checked.}
\GalFullRowH{object_localization}{Object localization}{COCO 2017}{1}%
  {COCO box covering 15--50\% of the image (mask/box $\geq 0.6$) vs.\ a box jittered to IoU 0.2--0.5.}%
  {near-duplicate-filtered (annotated image, plus a blurred-grayscale pass).}
\GalFullRowH{relative_reflectance}{Relative reflectance}{MID}{0}%
  {same majority material $\to$ ``About the same''; otherwise the point with lower linear luminance is darker; pairs within 10\% in luminance are skipped.}%
  {not checked.}
\GalFullRowH{art_style}{Art style}{ArtBench-10}{1}%
  {style label: the reference and one candidate share a style; the other candidate has a different style.}%
  {near-duplicate-filtered (the three-painting composite against single BLINK images).}
\GalFullRowH{visual_similarity}{Visual similarity}{NIGHTS}{1}%
  {human two-alternative vote (majority); ties skipped.}%
  {near-duplicate-filtered (all three images).}
\caption{\corpus training problems, two per task: the first two records of each task in the frozen training snapshot, in file order (not hand-picked).
Questions and options are verbatim and GT is the stored answer; record (2) has the same question unless noted, and ``line'' is the record's line in the nine-task training file.
Images are shown as stored (downscaled to at most 900\,px; displayed as JPEG), with the builders' markers, colours and labels.
Questions are short task templates; task construction follows LIVR \citep[App.~A]{li2025livr}.
Quirks kept as built: the object-localization question never names the object; the reflectance question says ``Same reflectance'' while option (C) reads ``About the same''; counting asks for an integer, whereas BLINK Counting is multiple choice.
The correspondence tasks follow in the continuation of this figure.}
\label{fig:gallery-full}
\end{figure}
\begin{figure}[tp]
\ContinuedFloat
\centering
\setlength\galFH{78pt}%
\def\galOvOne{%
  \GalMag{gallery_visual_correspondence_1.jpg}{316 258 364 284}{0.351}{0.827}{0.404}{0.910}{0.17,0.36}{22pt}%
  \GalMag{gallery_visual_correspondence_1.jpg}{765 256 900 290}{0.850}{0.821}{1.0}{0.929}{0.735,0.36}{24pt}}%
\GalFullRowW{visual_correspondence}{Visual correspondence}{HPatches}{0}%
  {ground-truth homography (116 sequences); three distractors 60--250\,px from the target.}%
  {not checked.}
\def\galOvOne{}\setlength\galFH{106pt}%
\GalFullRowW{semantic_correspondence}{Semantic correspondence}{SPair-71k}{1}%
  {human keypoints; the distractors are other annotated keypoints at least 60\,px apart.}%
  {near-duplicate-filtered (raw source and target images).}
\GalFullRowW{functional_correspondence}{Functional correspondence}{FunKPoint}{0}%
  {human functional keypoints; the distractors are other keypoints at least 30\,px apart.}%
  {not checked.}
\caption{(continued) The three correspondence tasks: the source image with a \textsc{ref} marker on the left and four lettered candidate points on the target image on the right.
Some builder labels are clipped at the panel edge in the stored images (the target header in semantic correspondence (1); the \textsc{ref} label and option (B) in functional correspondence (2)).
In visual correspondence (1) the markers are small relative to the high-resolution HPatches frames; framed insets magnify the \textsc{ref} point and the four candidates.}
\end{figure}

\subsection{Known quirks}
\begin{itemize}[leftmargin=*,itemsep=1pt,topsep=2pt]
\item \textit{Object localization never names the object.} A key mismatch in the builder replaces the COCO class name with the word ``object'', so every question reads ``Which bounding box most accurately localizes the object in the image? (A) (B)''. BLINK's question names the object (App.~\ref{app:prompts-blink}).
\item \textit{Counting is open-ended in training.} The model answers with an integer and is scored correct when $1-|\hat y-y|/\max(y,3)\geq0.75$, so an answer that is off by one counts as correct for $y\geq4$ and as wrong for $y\leq3$. BLINK Counting is multiple choice.
\item \textit{Training questions are short task templates} (App.~\ref{app:prompts-tasks}). LIVR's prompts for the correspondence tasks are longer and explain the task with an example. The corpus variant with those prompts was built later and not used for training.
\item \textit{Relative reflectance.} The third option in the question reads ``Same reflectance'', while the stored option string reads ``About the same''; training prompts contain only the question. Labels compare the mean linear luminance of one RGB frame, which includes shading, because MID's public training archive has no albedo maps.
\item \textit{Visual correspondence reuses images.} HPatches has 116 sequences, so source images recur across the 1,000 problems. Its three distractors are random pixels 60--250\,px from the answer.
\item \textit{Training and BLINK composites differ in detail.} Our BLINK composites are JPEG (quality 90) with their own label text, font and cell sizes, while training composites are lossless PNG.
\item \textit{Overlap with BLINK is unchecked for five tasks.} In particular, we did not check whether BLINK's functional-correspondence, visual-correspondence and relative-reflectance items share images with FunKPoint, HPatches and MID. Two of these tasks show two of the larger, individually non-significant gains in Section~\ref{sec:results} (Functional Correspondence +10.0, Visual Correspondence +8.1).
\end{itemize}

\section{SFT data}
\label{app:sft}

\paragraph{FIRE.}
\sftmix starts from FIRE-100K \citep{li2024fire}.
Table~\ref{tab:app-fire-stats} summarizes the raw training file and the FIRE-Bench test file, and Table~\ref{tab:app-fire-categories} gives the answer categories of the raw training file.
The SFT pipeline resolves FIRE images against a local mirror with per-source path fixes, removes \textit{synthdog-en}, strips the teacher's numeric scores and keeps each student turn as ``Thought: \dots\ Answer: \dots''.
Its statistics file reports that 100,035 dialogues enter the mixture builder.
The builder removes 4,402 bounding-box and 4,472 region-description dialogues, converts 22,407 of the remaining 91,161 to single-turn rows (30\% of the short-answer and open-ended dialogues) and keeps 68,754 as multi-turn dialogues.
In the cleaned file, the kept dialogues are 41,440 short-answer, 33,252 open-ended, 13,559 yes/no and 2,910 multiple-choice; Table~\ref{tab:app-fire-categories} differs because it re-runs the categorizer on the raw file.

\input{fire_views}
\begin{table}[h]
\caption{Statistics of the raw FIRE files \citep{li2024fire}: FIRE-100K (train, the only split we train on) and
FIRE-Bench (test). A round is one student answer followed by teacher feedback. Scores are the per-round teacher
scores in the \texttt{score} field.$^{a}$ Lengths are in words (mean / median / 95th percentile).
\textit{synthdog-en} dialogues are later removed for image--text misalignment. The bottom block counts the
training dialogues that enter \sftmix after the image and \textit{synthdog-en} filters
(Table~\ref{tab:app-sft-mixture}); FIRE-Bench is not used for training.
$^{a}$In 1{,}046 training dialogues the \texttt{score} field disagrees with the ``Score:'' text of the teacher
turns. Read from the text, the FIRE-100K first-round mean is 4.35, the first score is $\le5$ in 85{,}726 dialogues
(81.7\%) and the final score is 10 in 92{,}811 (88.4\%); Section~\ref{sec:data} quotes these text-derived values.
The SFT data strips the score from the feedback, so the model never sees it.}
\label{tab:app-fire-stats}
\centering
\footnotesize
\setlength{\tabcolsep}{4pt}
\begin{tabular}{@{}l r r@{}}
\toprule
 & FIRE-100K (train) & FIRE-Bench (test) \\
\midrule
Dialogues & 104{,}941 & 11{,}006 \\
Student rounds & 271{,}270 & 25{,}979 \\
Dialogues with 2\,/\,3\,/\,4\,/\,5\,/\,6 rounds & 49{,}985\,/\,48{,}925\,/\,5{,}683\,/\,295\,/\,53 &
  7{,}460\,/\,3{,}174\,/\,330\,/\,35\,/\,7 \\
\addlinespace
Mean score, first $\to$ last round & 4.29 $\to$ 9.77 & 4.14 $\to$ 9.80 \\
Final score $=10$ & 91{,}765 (87.4\%) & 10{,}172 (92.4\%) \\
First score $\le 5$ & 86{,}376 (82.3\%) & 9{,}333 (84.8\%) \\
Scores strictly increasing across rounds & 99.5\% & 99.4\% \\
\addlinespace
Question length & 16.2 / 10 / 48 & 25.5 / 14 / 69 \\
Student turn length (thought, answer) & 41.8 / 35 / 90 & 39.5 / 34 / 76 \\
Teacher turn length (score, feedback) & 42.1 / 42 / 71 & 41.1 / 40 / 76 \\
\addlinespace
Unique images & 86{,}042 & 9{,}809 \\
Unique (image, question) pairs & 100{,}536 & 11{,}006 \\
Source datasets & 18 & 16 \\
\textit{synthdog-en} dialogues & 2{,}371 & 432 \\
\midrule
Dialogues entering \sftmix & 100{,}035 & -- \\
\quad without bounding-box and region rows & 91{,}161 & -- \\
\quad multi-turn / single-turn & 68{,}754 / 22{,}407 & -- \\
\bottomrule
\end{tabular}
\end{table}

\begin{table}[h]
\caption{Answer categories of FIRE-100K, assigned from the final answer by rules applied in the order listed (the
first matching rule wins). Raw: the categorizer re-run on the raw training file. \sftmix input: the 100{,}035
dialogues that pass the image and \textit{synthdog-en} filters, from the mixture builder's statistics. All
bounding-box and region rows come from Visual Genome, and 4{,}853 of the raw multiple-choice rows come from GeoQA+.
Use: how each category enters the answer views of the mixture (Table~\ref{tab:app-sft-mixture}).
$^{\ast}$30\% of these dialogues (22{,}407 in all) become single-turn rows (first question and final answer); the
rest stay multi-turn.}
\label{tab:app-fire-categories}
\centering
\footnotesize
\setlength{\tabcolsep}{4pt}
\begin{tabularx}{\textwidth}{@{}l >{\raggedright\arraybackslash}X r r l@{}}
\toprule
Category & Rule & Raw & \sftmix input & Use \\
\midrule
Bounding box & four numbers in the answer & 4{,}402 (4.2\%) & 4{,}402 (4.4\%) & dropped \\
Region description & question asks to describe a region & 4{,}472 (4.3\%) & 4{,}472 (4.5\%) & dropped \\
Multiple choice & option lines or an option instruction & 4{,}995 (4.8\%) & 2{,}910 (2.9\%) & multi-turn \\
Yes/no & answer starts with yes or no & 13{,}581 (12.9\%) & 13{,}559 (13.6\%) & multi-turn \\
Short answer & answer under 50 characters & 41{,}871 (39.9\%) & 41{,}440 (41.4\%) & multi-turn$^{\ast}$ \\
Open-ended & everything else & 35{,}620 (33.9\%) & 33{,}252 (33.2\%) & multi-turn$^{\ast}$ \\
\midrule
Total & & 104{,}941 & 100{,}035 & \\
\bottomrule
\end{tabularx}
\end{table}

\paragraph{The nine files.}
Table~\ref{tab:app-sft-mixture} describes how each file is built.
As stored, the files hold 100,035 rows (FIRE critic, with thought), 68,754 (FIRE multi-turn), 22,407 (FIRE single-turn), 22,731 (LVLM-NLF multi-turn), 10,000 (LVLM-NLF single-turn), 10,000 (LVLM-NLF critic), 16,539 (A-OKVQA), 4,976 (ScienceQA) and 5,000 (TallyQA).
The total of 260,442 rows equals one epoch of 2,035 steps at batch 128, with a partial last batch.
Rows use the ms-swift messages format with an image list, and a per-message loss flag marks the supervised assistant turns (Fig.~\ref{fig:fireviews}).
The system prompts are reproduced below; the prompt of the FIRE critic file was not recovered.

\begin{table}[h]
\caption{The nine files of the \sftmix training mixture (seed 42 throughout; row counts from the mixture builder's
statistics and line counts of the training files). Sources: FIRE-100K \citep{li2024fire}, LVLM-NLF \citep{chen2024dress},
and A-OKVQA \citep{schwenk2022aokvqa}, ScienceQA \citep{lu2022scienceqa} and TallyQA \citep{acharya2019tallyqa} in the
Cauldron format \citep{laurencon2024idefics2}. FIRE cleaning: 100{,}035 dialogues pass the image and
\textit{synthdog-en} filters; removing 4{,}402 bounding-box and 4{,}472 region-description dialogues leaves 91{,}161,
of which 30\% of the short-answer and open-ended ones become single-turn rows (file 2) and the rest stay multi-turn
(file 1). The three long LVLM-NLF pools are disjoint. System prompts: \emph{think--revise} asks for ``Thought: \dots\
Answer: \dots'' and for revision after feedback; \emph{think} asks for the same format without revision;
\emph{revise} asks only for revision after feedback; \emph{concise} asks for accurate, concise answers; \emph{critic}
asks for grounded feedback on the latest answer (the wording of the FIRE critic file's prompt was not recovered).
Supervised: the assistant turns that receive loss. One epoch over the 260{,}442 rows at batch 128 is 2{,}035 steps.}
\label{tab:app-sft-mixture}
\centering
\footnotesize
\setlength{\tabcolsep}{3.5pt}
\begin{tabularx}{\textwidth}{@{}r l >{\raggedright\arraybackslash}X r l l@{}}
\toprule
\# & View & Construction & Rows & Prompt & Supervised \\
\midrule
1 & FIRE multi-turn & full dialogues with thought-and-answer turns, minus bounding-box and region dialogues and
  minus the dialogues of file 2 & 68{,}754 & think--revise & final answer \\
2 & FIRE single-turn & first question and final answer of 30\% of the short-answer and open-ended dialogues &
  22{,}407 & think & answer \\
3 & FIRE critic & roles flipped: the model writes the teacher's feedback on the student's thought-and-answer turns
  & 100{,}035 & critic & every feedback \\
\addlinespace
4 & LVLM-NLF multi-turn & all yes/no and short-answer (${\le}10$ words) dialogues and 10{,}000 long ones & 22{,}731
  & revise & final answer \\
5 & LVLM-NLF single-turn & first question and final answer of 10{,}000 other long dialogues & 10{,}000 & concise &
  answer \\
6 & LVLM-NLF critic & 10{,}000 other long dialogues with roles reversed; feedback under five words dropped &
  10{,}000 & critic & feedback \\
\addlinespace
7 & A-OKVQA & first question--answer pair of each training row (cap 17{,}000) & 16{,}539 & concise & answer \\
8 & ScienceQA & all training rows & 4{,}976 & concise & answer \\
9 & TallyQA & every question--answer pair, then 5{,}000 sampled & 5{,}000 & concise & answer \\
\midrule
 & Total & & 260{,}442 & & \\
\bottomrule
\end{tabularx}
\end{table}

\begin{promptbox}{SFT system prompts (verbatim; line breaks as stored)}
(*\apptask{FIRE multi-turn (think--revise)}*)
You are a helpful vision-language assistant. You should produce accurate, detailed, and grounded answers based on the image and the user's instructions. First think about your reasoning process, then provide the answer. Your response should follow this format:
Thought: [your reasoning about the image and question]
Answer: [your final answer].
When given feedback, critique, or scores, revise your response to improve correctness, specificity, and completeness.

(*\apptask{FIRE single-turn (think)}*)
You are a helpful vision-language assistant. You should produce accurate, detailed, and grounded answers based on the image and the user's instructions. First think about your reasoning process, then provide the answer. Your response should follow this format:
Thought: [your reasoning about the image and question]
Answer: [your final answer]

(*\apptask{LVLM-NLF multi-turn (revise)}*)
You are a helpful vision-language assistant. You should produce accurate, detailed, and grounded answers based on the image and the user's instructions. When given feedback, critique, or scores, revise your response to improve correctness, specificity, and completeness.

(*\apptask{LVLM-NLF single-turn, A-OKVQA, ScienceQA, TallyQA (concise)}*)
You are a helpful vision-language assistant. You should produce accurate and concise answers based on the image and the user's instructions.

(*\apptask{LVLM-NLF critic (critic)}*)
You are a visual question answering critic. Given an image, a question, and the conversation history of the user's answers and prior feedback, provide constructive feedback on the user's latest answer identifying what is correct, what is incorrect, and how to improve. Ground your feedback in what is visible in the image.
\end{promptbox}

\section{Prompts}
\label{app:prompts}

\subsection{RL turns}
\label{app:prompts-rl}
Each RL turn is a single user message that holds the image followed by the text below.
No custom system prompt is set, so the Qwen2.5-VL chat template inserts its default, ``You are a helpful assistant.''
Braces mark slots: \texttt{\{question\}} is the record's question (App.~\ref{app:prompts-tasks}), and \texttt{\{A1\}} and \texttt{\{F1\}} are the raw generated texts of the earlier turns, including their \texttt{<think>}, \texttt{<answer>} and \verb|\boxed{}| parts.
Line breaks are as sent.
\rlans trains on the $\aone$ prompt alone; \rlref and \rlrefc train on all three.
The difficulty profiler uses the $\aone$ prompt, and the BLINK wrapper uses all three (App.~\ref{app:prompts-blink}).

\appneedspace{240pt}
\begin{promptbox}[appAone]{$\aone$: answer (\rlans, \rlref, \rlrefc, difficulty profiler)}
{question}

The reasoning process MUST BE enclosed within <think> </think> tags. The final answer MUST BE put in <answer> </answer> tags.
\end{promptbox}

\begin{promptbox}[appFone]{$\fone$: critique with a verdict (\rlref, \rlrefc)}
Question: {question}
Candidate answer: {A1}

Re-examine the image and determine whether the candidate answer is correct or incorrect. The reasoning process MUST BE enclosed within <think> </think> tags. The final verdict MUST BE put in \boxed{} as either CORRECT or INCORRECT.
\end{promptbox}

\begin{promptbox}[appAtwo]{$\atwo$: revision (\rlref, \rlrefc)}
Question: {question}

Your previous answer: {A1}

Feedback on your previous answer: {F1}

Re-examine the image and either correct your answer or keep it if you believe it is right. The reasoning process MUST BE enclosed within <think> </think> tags. The final answer MUST BE put in <answer> </answer> tags.
\end{promptbox}

\subsection{Task questions}
\label{app:prompts-tasks}
The box gives the question of the first record of each task in the frozen snapshot, verbatim.
Underlined words vary between records: the object label in counting, the object category in semantic correspondence, and the action and the two object names in functional correspondence.
The other six tasks use one fixed question.
These short templates are what the reported runs trained on.
The task construction follows LIVR, and the question wording is our own.
LIVR's correspondence prompts \citep[App.~A.4.2, A.6.2, A.7.2]{li2025livr} explain the task with an example and list the options as ``(A) Point A'' to ``(D) Point D''; only the unused corpus variant of App.~\ref{app:corpus-difficulty} contains them.

\begin{promptbox}{Task questions of \corpus (first record per task; ground truth in brackets)}
(*\apptask{Counting}*) [8]
How many (*\underline{people}*) are in the image? Provide a single integer answer.

(*\apptask{Jigsaw}*) [(A) or (B)]
The top image has its bottom-right quadrant blacked out. Which of the two patches below is the correct missing patch? (A) (B)

(*\apptask{Object localization}*) [(A) or (B)]
Which bounding box most accurately localizes the object in the image? (A) (B)

(*\apptask{Visual correspondence}*) [(A)-(D)]
A reference query point is marked in the source image (left). Which point in the target image (right) corresponds to the same location? (A) (B) (C) (D)

(*\apptask{Semantic correspondence}*) [(A)-(D)]
A semantic keypoint is marked with REF on the (*\underline{dog}*) in the source image (left). Which point in the target image (right) corresponds to the same semantic location? (A) (B) (C) (D)

(*\apptask{Functional correspondence}*) [(A)-(D)]
A functional keypoint relevant to action '(*\underline{Mash/Pound}*)' is marked with REF on the (*\underline{bottle}*) in the source image (left). Which point in the target image (right) on the (*\underline{bottle}*) corresponds to the same functional role? (A) (B) (C) (D)

(*\apptask{Relative reflectance}*) [(A)-(C)]
Two points are marked in the image: Point A (red) and Point B (blue). Which statement about their relative surface reflectance is correct? (A) A is darker than B (B) B is darker than A (C) Same reflectance

(*\apptask{Art style}*) [(A) or (B)]
Which painting shares the same art style as the reference painting (top)? (A) (B)

(*\apptask{Visual similarity}*) [(A) or (B)]
Which image is more visually similar to the reference image (top)? (A) (B)
\end{promptbox}

\subsection{BLINK evaluation wrapper}
\label{app:prompts-blink}
\base is evaluated with VLMEvalKit's built-in Qwen2.5-VL-7B-Instruct model, without a wrapper, and answers once.
The RL models run inside a wrapper that performs one $\aone\to\fone\to\atwo$ round with the three prompts of App.~\ref{app:prompts-rl}, unchanged.
The wrapper sets no custom system prompt and decodes greedily (temperature 0, no sampling).
It caps $\fone$ at 512 new tokens, keeps VLMEvalKit's default length for $\aone$ and $\atwo$, and registers the model with image bounds of 1,003,520 to 12,845,056 pixels.
Here \texttt{\{question\}} is the text prompt that VLMEvalKit builds for the item.
For multiple-choice items it begins with ``Question:'' and ends with the options and an instruction, as in this logged example from BLINK Object Localization:

\begin{promptbox}{\texttt{\{question\}} for BLINK Object Localization item 16 (verbatim, as logged)}
Question: A bounding box is an annotated rectangle surrounding an object. The edges of bounding boxes should touch the outermost pixels of the object that is being labeled. Given the two bounding boxes on the image, labeled by A and B, which bounding box more accurately localizes and encloses the horse? Select from the following options. (A) Box A (B) Box B
Options:
A. Box A
B. Box B
Please select the correct answer from the options above.
\end{promptbox}

The wrapper returns the \texttt{<answer>} content of $\atwo$, or the raw text if the tag is missing, and VLMEvalKit scores it by exact matching (App.~\ref{app:eval}).
For the per-turn analysis it also logs each turn and extracts a letter from $\aone$ and $\atwo$ with the strict rule of App.~\ref{app:rewards}.

\section{Rewards}
\label{app:rewards}

\begin{table}[h]
\caption{Reward values by turn outcome (arithmetic from the code's formulas, with every format term
equal to 1). $s_t=\pm1$ is strict-extraction correctness of turn $t$; transitions name $\aone$ then $\atwo$
(R = right, W = wrong). Bold: the verdict agrees with $\aone$'s correctness. On a wrong $\aone$, an honest
\textsc{incorrect} always out-scores a sycophantic \textsc{correct} (1.90 vs.\ $-$0.35 after \WR;
0.10 vs.\ $-$0.80 after \textsc{ww}). \rlans uses $R=0.9\,c_1+0.1\,m_1\in\{0,0.1,0.9,1.0\}$ with $c_1\in\{0,1\}$.}
\label{tab:app-rewards}
\centering
\small
\begin{tabular}{@{}l l r r r r@{}}
\toprule
Head & Term & \textsc{rr} & \textsc{rw} & \textsc{wr} & \textsc{ww} \\
\midrule
Response & $R_{\aone}=0.27\,s_1+0.03\,m_1$ & 0.30 & 0.30 & $-$0.24 & $-$0.24 \\
 & $R_{\atwo}=0.27\,s_2+0.03\,m_2+0.40\,(s_2-s_1)$ & 0.30 & $-$1.04 & 1.10 & $-$0.24 \\
\midrule
Feedback & $D=s_2+(s_2-s_1)$ & 1 & $-$3 & 3 & $-$1 \\
 & $R_F$, verdict \textsc{correct} & {\bfseries\boldmath 1.00} & {\bfseries\boldmath $-$0.80} & $-$0.35 & $-$0.80 \\
 & $R_F$, verdict \textsc{incorrect} & $-$0.35 & $-$1.70 & {\bfseries\boldmath 1.90} & {\bfseries\boldmath 0.10} \\
\bottomrule
\end{tabular}

\vspace{3pt}
\parbox{0.9\linewidth}{\footnotesize $R_F=0.45\,\tilde D+0.45\,(2u-1)+0.1\,m_F$, where $u=1$ if the verdict agrees
with $\aone$'s correctness; the gate keeps $\tilde D=D$ if $u=1$ and $\tilde D=\min(D,0)$ otherwise. $m_t\in\{0,1\}$
is the format term of turn $t$.}
\end{table}

\paragraph{Correctness and format.}
For multiple-choice tasks, strict extraction requires an \texttt{<answer>} block whose content starts with the option letter, written as ``(B)'' or ``B'' with an optional period; a trailing description such as ``B. Box B'' is allowed.
A missing \texttt{<answer>} tag scores as wrong.
Counting reads the number inside \texttt{<answer>} and is scored with the fuzzy credit of App.~\ref{app:corpus}.
The format term of $\aone$ and $\atwo$ is 1 when both the \texttt{<think>} and \texttt{<answer>} pairs are present and the answer block holds only the option, such as ``(B)''.
The format term of $\fone$ is 1 when a \texttt{<think>} block is followed by \verb|\boxed{}| containing exactly \textsc{correct} or \textsc{incorrect}.
The verdict is the content of the box, and a missing or malformed verdict counts as disagreeing with $\aone$.

\paragraph{Which extractor each term uses.}
The response head scores $s_1$ and $s_2$ with strict extraction.
As run, the feedback head computed the correctness inside $D$ and the verdict agreement $u$ with a permissive extractor that does not require the \texttt{<answer>} tag; a later code version made it strict.
The \rlans reward also uses the permissive extractor.

\paragraph{Reward values.}
Table~\ref{tab:app-rewards} lists the rewards by outcome, computed from the code's formulas with every format term equal to 1.
$R_{A_1}$ is 0.30 for a right and $-0.24$ for a wrong first answer.
The shaping term of $R_{A_2}$ makes a repair (\WR, 1.10) worth more than keeping a right answer (\textsc{rr}, 0.30), and a regression (\RW, $-1.04$) worse than keeping a wrong one (\textsc{ww}, $-0.24$).
On a right $\aone$, a false \textsc{incorrect} earns less feedback reward than \textsc{correct} whatever $\atwo$ does ($-0.35$ against 1.00 after \textsc{rr}, $-1.70$ against $-0.80$ after \RW).
The \rlans reward, $0.9\,c_1+0.1\,m_1$, takes the values 0, 0.1, 0.9 and 1.0.

\section{Training details}
\label{app:training}

\begin{table}[h]
\caption{Training configurations. All runs use one node with four A100-SXM4-80GB GPUs and bf16. RL runs train with
our multi-turn GRPO trainer and a vLLM 0.12.0 engine colocated in sleep mode on each GPU (memory fraction 0.50),
shuffle the data with seed 42 and use no gradient accumulation. As run, old log-probabilities were recomputed at
$T{=}1$ with the current weights, so the importance ratio is 1 and each update is REINFORCE with a group baseline;
the Dr.GRPO length normalizers of the multi-turn runs were 200 / 512 / 200 tokens ($\aone$ / $\fone$ / $\atwo$);
the \rlans reward and the multi-turn feedback head used permissive answer extraction, the multi-turn response head
strict extraction. \sftmix values come from the run's saved arguments, except weight decay, gradient clip and the
image-token cap, which come from the committed job configuration.}
\label{tab:app-hparams}
\centering
\footnotesize
\setlength{\tabcolsep}{3pt}
\renewcommand{\arraystretch}{1.1}
\def\hpW{\dimexpr(\textwidth-2.35cm-8\tabcolsep)*10/43\relax}%
\def\hpS{\dimexpr(\textwidth-2.35cm-8\tabcolsep)*13/43\relax}%
\def\hpC#1{\multicolumn{#1}{>{\raggedright\arraybackslash}p{\dimexpr#1\hpW+#1\tabcolsep+#1\tabcolsep-2\tabcolsep\relax}}}%
\def\hpE#1{\multicolumn{#1}{>{\raggedright\arraybackslash}p{\dimexpr\hpS+#1\hpW-\hpW+#1\tabcolsep+#1\tabcolsep-2\tabcolsep\relax}@{}}}%
\begin{tabular}{@{}>{\raggedright\arraybackslash}p{2.35cm}*{3}{>{\raggedright\arraybackslash}p{\hpW}}
  >{\raggedright\arraybackslash}p{\hpS}@{}}
\toprule
 & \rlans & \rlref & \rlrefc & \sftmix \\
\midrule
Initialization & \hpE{4}{Qwen2.5-VL-7B-Instruct for every run (no RL run starts from \sftmix)} \\
Training data & \corpus, 9{,}000 problems & \corpus, 9{,}000 problems & curriculum subset, 6{,}404 problems &
  9 files, 260{,}442 rows \\
Trained weights & \hpC{3}{one LoRA ($r{=}64$, $\alpha{=}128$) on all linear layers, including the ViT and merger;
  base ViT weights frozen} & all language-model weights; ViT and aligner frozen \\
Framework & \hpC{3}{own GRPO trainer (TRL 0.29.0 image) with colocated vLLM 0.12.0} & ms-swift, DeepSpeed ZeRO-2 \\
\midrule
Optimizer & \hpC{3}{AdamW, weight decay 0.01, gradient-norm clip 1.0} & weight decay 0.01, gradient-norm clip 1.0 \\
Learning rate & \hpC{3}{$10^{-5}$, constant} & $10^{-6}$, cosine, warmup ratio 0.03 \\
Batch per step & 8 prompts $\times$ 16 answers & 8 prompts $\times$ 8 chains & 8 prompts $\times$ 16 chains;
  zero-variance groups dropped & 128 sequences (4 per GPU $\times$ 8 accumulation $\times$ 4 GPUs) \\
Steps & 1{,}121 logged (0--1{,}120); step 1000 evaluated & step 1000 evaluated & final checkpoint evaluated & 2{,}035, one epoch
  (52{,}190\,s) \\
\midrule
Rollout & $K{=}16$; $T{=}1.0$ & $K{=}8$; $T{=}1.0 / 1.0 / 0.7$ & $K{=}16$; $T{=}1.0 / 1.0 / 0.7$ & -- \\
 & \hpC{3}{top-$p$ 0.9; at most 386 new tokens per turn} & max.\ length 3{,}124 tokens \\
Image size & \hpC{3}{200{,}704--401{,}408 pixels} & up to 2{,}048 image tokens \\
\midrule
Advantage & \hpC{3}{Dr.GRPO: group mean subtracted, no standard-deviation scaling; one baseline per reward head and
  turn} & -- \\
Ratio clip & 0.2 & 0.2 & 0.2 lower, 0.28 upper & -- \\
Inner epochs & 1 & 1 & 1 & -- \\
KL to \base (k3) & $\beta=0.001$ & $\beta_{\aone}{=}14$, $\beta_{\fone}{=}\beta_{\atwo}{=}0.02$ &
  $\beta_{\aone}{=}14$, $\beta_{\fone}{=}\beta_{\atwo}{=}0.02$ & -- \\
$\aone$ policy freeze & -- & first 280 steps & first 280 steps & -- \\
Dynamic sampling & -- & -- & DAPO, no refill & -- \\
Reward & $0.9\,c_1+0.1\,m_1$ & \hpC{2}{response and feedback heads (Section~\ref{sec:method},
  Table~\ref{tab:app-rewards})} & cross-entropy on supervised turns \\
\midrule
End of training & on-policy training accuracy: Fig.~\ref{fig:dynamics} & -- (not recorded) & -- (not recorded) &
  loss 0.726, token accuracy 0.791 \\
\bottomrule
\end{tabular}
\end{table}

\begin{algorithm}[t]
\caption{One \rlref training step on one of four GPUs. \rlans samples and trains $\aone$ only, with $R_{\aone}=0.9\,c_1+0.1\,m_1$ (permissive extraction), $K{=}16$, $\beta_{\aone}{=}0.001$ and $g_{\aone}{=}1$.}
\label{alg:mtgrpo}
\small
\begin{algorithmic}[1]
\Require $\pi_\theta$: \base{} + one shared LoRA; $\pi_{\mathrm{ref}}$: \base; $B{=}2$ prompts $(I_i,q_i,y_i^\star)$; $K{=}8$; step $n$
\State Wake vLLM; merge LoRA, push merged weights, unmerge
\State $a_1^{ik}\sim\pi_\theta(\cdot\mid I_i,\,p_{\aone}(q_i))$ at $T{=}1.0$, for $i\le B$, $k\le K$ \Comment{answer}
\State $f^{ik}\sim\pi_\theta(\cdot\mid I_i,\,p_{F}(q_i,a_1^{ik}))$ at $T{=}1.0$;\ $v^{ik}\gets\textsc{Boxed}(f^{ik})$ \Comment{critique}
\State $a_2^{ik}\sim\pi_\theta(\cdot\mid I_i,\,p_{\atwo}(q_i,a_1^{ik},f^{ik}))$ at $T{=}0.7$;\ put vLLM to sleep \Comment{revision}
\State $c_t\gets[\textsc{StrictExtract}(a_t)=y^\star]$, $s_t\gets2c_t-1$, $m_t\gets\textsc{FormatOK}(a_t)$;\ $u\gets[v\text{ agrees with }c_1]$
\State $R_{\aone}\gets0.27\,s_1+0.03\,m_1$;\quad $R_{\atwo}\gets0.27\,s_2+0.03\,m_2+0.40\,(s_2-s_1)$ \Comment{shaping on $\atwo$ only}
\State $D\gets s_2+(s_2-s_1)$;\ \textbf{if} $u=0$ \textbf{then} $D\gets\min(D,0)$ \Comment{asymmetric gate}
\State $R_F\gets0.45\,D+0.45\,(2u-1)+0.1\,m_F$
\State $\hat A_X^{ik}\gets R_X^{ik}-\frac1K\sum_{k'}R_X^{ik'}$ for $X\in\{\aone,F,\atwo\}$ \Comment{separate $K$-group baselines}
\State $\mathcal L\gets\frac{1}{BK}\sum_{i,k}\sum_{X}\Big[-\frac{g_X}{L_X}\sum_{j}\min\big(\rho_{Xj}\hat A_X,\,\mathrm{clip}(\rho_{Xj},0.8,1.2)\,\hat A_X\big)+\frac{\beta_X}{L_X}\sum_{j}k_{3,Xj}\Big]$
\Statex \hspace{\algorithmicindent}$j$: tokens of turn $X$ only;\ $g_{\aone}=[n\ge280]$, $g_F=g_{\atwo}=1$;\ $(\beta_{\aone},\beta_F,\beta_{\atwo})=(14,0.02,0.02)$
\State All-reduce gradients over 4 GPUs; clip the norm to 1.0; AdamW step on the LoRA (LR $10^{-5}$)
\end{algorithmic}
\vspace{-2pt}
{\footnotesize\noindent\rule{\linewidth}{0.3pt}\\[0pt]
$p_{\cdot}$: prompt templates (App.~\ref{app:prompts}); $k_3=e^{\Delta}-\Delta-1$, $\Delta=\log\pi_{\mathrm{ref}}-\log\pi_\theta$; $\rho=\pi_\theta/\pi_{\mathrm{old}}$; $L_X$: Dr.GRPO length normalizer. As run, $\log\pi_{\mathrm{old}}$ was recomputed with the current weights ($\rho\equiv1$ in the single inner epoch), $L_X=200/512/200$ ($\aone/F/\atwo$), and the feedback head (lines 7--8) scored $c_1,c_2$ with permissive extraction. \mbox{\rlrefc}: $K{=}16$, upper clip $\epsilon_{\mathrm{high}}{=}0.28$, DAPO dynamic sampling.\par}
\end{algorithm}

Algorithm~\ref{alg:mtgrpo} spells out one \rlref training step as run.

\paragraph{Runs and checkpoints.}
\rlans ran from the \texttt{grpo-baseline} branch of our training code (most likely commit \texttt{21e9886}; possibly \texttt{f494f6f}, 17 minutes earlier) for 1,120 steps on the frozen snapshot, saving every 250 steps; we evaluate checkpoint 1000.
\rlref and \rlrefc ran from commit \texttt{fc1f1c4}.
\rlref trained on the frozen snapshot and was restarted from its own checkpoint after a crash past step 1000; we evaluate checkpoint 1000.
\rlrefc trained from scratch on the 6,404-problem curriculum subset; we evaluate its final checkpoint.
We do not have the step count of \rlrefc's final checkpoint or the on-policy training logs of the two multi-turn runs, so training curves are shown for \rlans only.
We did not record how checkpoint 1000 was chosen. Our training notes quote its BLINK average, and other checkpoints of the multi-turn runs were also scored on BLINK, so BLINK validation, our only evaluation split, may have informed the choice.

\paragraph{As-run notes.}
The following details describe the code that trained the reported runs; some differ from the intended configuration.
\begin{itemize}[leftmargin=*,itemsep=1pt,topsep=2pt]
\item \textit{No gradient accumulation.} The optimizer steps once per outer step of 8 prompts (2 per GPU); the accumulation setting in the job files was not implemented in this code.
\item \textit{Ratio fixed at one.} Old log-probabilities were recomputed at $T{=}1$ with the current weights, so $\rho\equiv1$ in the single inner epoch, clipping never binds, and each update is REINFORCE with a group-mean baseline plus the KL term. Log-probabilities of every turn are computed at $T{=}1$, including $\atwo$, which is sampled at $T{=}0.7$.
\item \textit{Length normalization.} Each turn's summed token loss is divided by a per-turn constant (Dr.GRPO style \citep{liu2025drgrpo}). In the multi-turn code a configuration lookup fell back to defaults, so the constants were 200 ($\aone$), 512 ($\fone$) and 200 ($\atwo$) instead of the 386-token generation cap. Relative to 386, this scales the per-token gradient of $\aone$ and $\atwo$ by about 1.93 and that of $\fone$ by about 0.75. The \rlans code, if it is commit \texttt{21e9886}, divides by 386.
\item \textit{Generation.} Every turn is capped at 386 new tokens and sampled with top-$p$ 0.9.
\item \textit{Extraction.} The feedback head and the \rlans reward used the permissive extractor (App.~\ref{app:rewards}).
\item \textit{Vision adapters.} The base vision-encoder weights are frozen, but LoRA with target ``all-linear'' also wraps the linear layers of the vision encoder and the merger, so these layers carry adapters that nothing in the code freezes.
\item \textit{KL.} Per token, $k_3=e^{\Delta}-\Delta-1$ with $\Delta=\log\pi_{\mathrm{ref}}-\log\pi_\theta$, normalized per turn like the policy term. The reference is \base, obtained by disabling the adapter.
\item \textit{First-turn anchor.} For the first 280 steps, the $\aone$ policy term of \rlref and \rlrefc is zeroed while the $\aone$ KL term stays.
\item \textit{Dynamic sampling} (\rlrefc). A prompt group is dropped if its advantages are zero on both the response and the feedback head; the step trains on the remaining groups without refilling.
\item \textit{Data order.} The training file is shuffled with seed 42 and split into contiguous shards, one per GPU.
\end{itemize}

\paragraph{System.}
Each of the four GPUs runs one training process and a colocated vLLM 0.12.0 engine \citep{kwon2023vllm} (tensor parallel 1, bf16, eager mode, sleep mode on, GPU memory utilization 0.50).
At every step the engine wakes its weights; the trainer merges the LoRA adapter into the base weights, loads the merged weights into the engine and unmerges; the engine wakes its KV cache, generates, and returns to level-1 sleep.
Weights are synchronized as merged dense tensors, and vLLM's LoRA serving is not used.
The node has four A100-SXM4-80GB GPUs, 12 CPU cores and 196\,GiB of memory and runs the TRL 0.29.0 container \citep{vonwerra2022trl}.

\paragraph{\sftmix.}
\sftmix fully fine-tunes the language model of Qwen2.5-VL-7B-Instruct with ms-swift \citep{zhao2024swift} in bf16 with DeepSpeed ZeRO-2 \citep{rajbhandari2020zero}; the vision encoder and the aligner are frozen.
It uses fused AdamW at learning rate $10^{-6}$ with a cosine schedule, warmup ratio 0.03, weight decay 0.01 and gradient-norm clip 1.0, a per-device batch of 4 with 8 accumulation steps on 4 GPUs (batch 128), a maximum length of 3,124 tokens and seed 42.
One epoch over the nine files takes 2,035 steps and 52,190\,s (about 14.5\,h) on four A100-80GB GPUs.
The final training loss is 0.726, with token accuracy 0.791.
These values come from the run's saved arguments and logs.

\section{Evaluation and statistics}
\label{app:eval}

\paragraph{BLINK data.}
We use the validation split of BLINK \citep{fu2024blink}: 14 subtasks, 1,901 items.
Eight subtasks show several images per item (Art Style, Visual Similarity, Jigsaw, Multi-view Reasoning, Forensic Detection and the three correspondence subtasks).
We repack each of their items into one labelled composite, matching the single-image format of training, and apply this format to every model.
References and candidates are stacked with labels such as ``Reference (the first image)'' and ``(A) the second image'', correspondence and multi-view pairs are placed side by side, and Forensic Detection uses a $2\times2$ grid.
Single-image subtasks are unchanged.
The nine trained task types are the BLINK subtasks that share a task with \corpus; the four held-out types are Relative Depth, Forensic Detection, Multi-view Reasoning and Spatial Relation. IQ Test is also held out but is excluded from comparisons with \base.

\paragraph{Scoring.}
VLMEvalKit \citep{duan2024vlmevalkit} scores BLINK by exact matching; no GPT judge is used.
The evaluation logs state ``Failed in Prefetch, no GPT-based answer matching under \texttt{exact\_matching} policy'', and result files carry a GPT model name only because of VLMEvalKit's file naming.
An output from which no option can be matched is scored as wrong.
VLMEvalKit was cloned at job time without a pinned commit.
Macro accuracy is the unweighted mean over subtasks, and micro accuracy pools items.

\paragraph{Tests and intervals.}
Per subtask, we compare \rlans with \base by an exact McNemar test \citep{mcnemar1947}, the two-sided binomial test on the discordant counts $b$ (only \rlans right) and $c$ (only \base right), and adjust over the 13 scored subtasks with Holm's procedure \citep{holm1979}.
For a macro difference over $T$ subtasks with $d_t=(b_t-c_t)/n_t$, we use the paired variance
$\widehat{\mathrm{Var}}=T^{-2}\sum_t\big[(b_t+c_t)/n_t-d_t^2\big]/n_t$,
report $\bar d\pm1.96\,\widehat{\mathrm{SE}}$ and a two-sided normal $p$, and add an exact McNemar test on the pooled discordant counts.
The per-turn analysis (Table~\ref{tab:loop}) reads the conversation logs of the BLINK runs, which number their entries with a running index.
Per subtask, we match log entries to BLINK items by the constant index offset at which the logged final answers equal the predictions that VLMEvalKit scored (on at least 97\% of entries; where questions are item-specific, the question texts agree as well), and use the BLINK answer key.
Where a subtask was evaluated twice with identical greedy outputs, we use the first run; 876 (\rlref) and 889 (\rlrefc) log entries stay unmatched.
On the matched items, strict $\atwo$ correctness agrees with the benchmark's score on 99.2\% (\rlref), 98.8\% (\rlrefc) and 100\% (\rlans) of items.
The split-half headroom correlation is the mean over 200 random splits of the items, with the 5th and 95th percentiles (a 90\% band).

\paragraph{Output-format failures.}
Under exact matching, an answer that cannot be parsed counts as wrong, so format compliance affects accuracy (Table~\ref{tab:app-parse}).
\base produces unparseable outputs on 36 of the 1,751 items of the 13 scored subtasks: 24 of 134 on Relative Reflectance and 12 of 130 on Functional Correspondence.
\rlans does so on 7 items (5 Functional Correspondence, 1 Semantic Correspondence, 1 Visual Correspondence).
On IQ Test, \base fails on 135 of 150 items and \rlans on 8, which is why we exclude IQ Test from comparisons with \base.
Restricting each subtask to the items where \base's output was parseable, \rlans still gains +2.8 points over the 13 subtasks (208 against 160 discordant items, pooled exact McNemar $p_{\mathrm{pool}}=0.014$; $p_z=0.011$) and +3.8 on the nine trained types (174 against 127, $p_{\mathrm{pool}}=0.008$), while the four held-out types stay flat (+0.4; 34 against 33, $p_{\mathrm{pool}}=1.0$).
Excluding Relative Reflectance as well (\base-parseable items without Relative Reflectance) gives +2.5 over 12 subtasks ($p_{\mathrm{pool}}=0.032$) and +3.5 over the other eight trained types ($p_{\mathrm{pool}}=0.020$); on all items without Relative Reflectance the changes are +2.5 and +3.6 (Fig.~\ref{fig:blink}b, Table~\ref{tab:app-blink-agg}).
Only two subtasks change under this restriction: Relative Reflectance (+6.4; 13 against 6) and Functional Correspondence (+9.3; 25 against 14).
Semantic Correspondence (+13.7, nominal $p=0.0094$) has no \base format failures.

\paragraph{Relative Reflectance.}
Table~\ref{tab:app-relrefl} lists each model's answers on this subtask.
Its labels are 57 ``About the same'' (C), 41 B and 36 A.
\rlans answers in the required format on every item and picks C for 107 of the 134 items (80\%, against 42.5\% of the labels); \base also picks C for 98 of its 110 parseable outputs.
The two multi-turn models spread their answers over all three options.
All three RL models score 69 of 134 with different answer distributions, so the identical score is a coincidence.
\rlans's +17.9 points therefore combine format compliance, since 24 \base outputs could not be scored, with a strong preference for the majority option.
On the items where \base's output parses, the gain is +6.4 points (13 against 6, $p=0.17$).
We report the subtask with this qualification and do not use it as a lead result.

\paragraph{Other scoring artifacts.}
On Multi-view Reasoning, \base and \rlans disagree on a single item of 133, so this subtask carries almost no information about the comparison.

\paragraph{General benchmarks.}
\base and \sftmix are evaluated under one protocol: the same VLMEvalKit registration (custom prompts on, image bounds of 1,003,520 to 12,845,056 pixels), VLMEvalKit's default decoding settings, and GPT-4o-mini as the answer judge through an API.
The item counts are 1,164 (MMBench dev, English), 2,017 (ScienceQA test), 3,088 (AI2D test), 14,232 (SEED-Bench image), 900 (MMMU validation), 2,500 (ChartQA test), 12,578 (GQA test-dev balanced) and 1,000 (OCRBench).
We omit MME, MM-Vet and MathVista because the stored values are on non-standard scales, and HallusionBench because no same-protocol \base run exists.

\begin{table}[h]
\caption{Output-format robustness of the \rlans vs.\ \base comparison on BLINK. VLMEvalKit exact matching scores an
output it cannot parse as wrong. \base's output is unparseable on 36 of the 1{,}751 items of the 13 scored subtasks (all
on Rel.\ reflectance and Functional corr.) and on 135 of 150 IQ test items; \rlans's on 7 of 1{,}751 (Functional corr. 5, Semantic corr. 1, Visual corr. 1). All items:
$\Delta$ as in Table~\ref{tab:blink}. \base-parseable items only: each subtask restricted to the items on which
\base's output parses (\rlans's unparseable outputs stay wrong), with accuracies, paired counts $b/c$ and exact
McNemar $p$. Macro rows give the mean per-task
change and the pooled $b/c$ with its exact McNemar $p$. Only the two subtasks with \base failures change. Rows as in
Table~\ref{tab:blink}; $\Delta$ from unrounded values.
$^{\ddagger}$Excluded from aggregates; on its 15 parseable items \base scores 2 and \rlans 5.}
\label{tab:app-parse}
\centering
\footnotesize
\setlength{\tabcolsep}{3.5pt}
\begin{tabular}{@{}l r r r r r r r r r r@{}}
\toprule
 & & \multicolumn{2}{c}{Unparseable} & \makecell[r]{All\\items} & \multicolumn{6}{c}{\base-parseable items only} \\
\cmidrule(lr){3-4}\cmidrule(lr){5-5}\cmidrule(l){6-11}
Task & $n$ & \base & \rlans & $\Delta$ & $n$ & \base & \rlans & $\Delta$ & $b/c$ & $p$ \\
\midrule
\multicolumn{11}{@{}l}{\textcolor{trained}{\textit{Task types in \corpus}}} \\
Semantic corr. & 139 & 0 & 1 & \pos{+13.7} & 139 & 36.0 & 49.6 & \pos{+13.7} & 34/15 & 0.0094 \\
Functional corr. & 130 & 12 & 5 & \pos{+10.0} & 118 & 28.8 & 38.1 & \pos{+9.3} & 25/14 & 0.108 \\
Visual corr. & 172 & 0 & 1 & \pos{+8.1} & 172 & 48.8 & 57.0 & \pos{+8.1} & 40/26 & 0.109 \\
Rel.\ reflectance & 134 & 24 & 0 & \pos{+17.9} & 110 & 40.9 & 47.3 & \pos{+6.4} & 13/6 & 0.167 \\
Object localiz. & 122 & 0 & 0 & \pos{+5.7} & 122 & 52.5 & 58.2 & \pos{+5.7} & 15/8 & 0.210 \\
Jigsaw & 150 & 0 & 0 & \pos{+0.7} & 150 & 74.7 & 75.3 & \pos{+0.7} & 24/23 & 1.0 \\
Art style & 117 & 0 & 0 & \bad{$-$0.9} & 117 & 78.6 & 77.8 & \bad{$-$0.9} & 8/9 & 1.0 \\
Counting & 120 & 0 & 0 & \bad{$-$4.2} & 120 & 71.7 & 67.5 & \bad{$-$4.2} & 8/13 & 0.383 \\
Visual similarity & 135 & 0 & 0 & \bad{$-$4.4} & 135 & 87.4 & 83.0 & \bad{$-$4.4} & 7/13 & 0.263 \\
\addlinespace[2pt]
\multicolumn{11}{@{}l}{\textcolor{heldout}{\textit{Held-out task types}}} \\
Relative depth & 124 & 0 & 0 & \pos{+4.0} & 124 & 81.5 & 85.5 & \pos{+4.0} & 12/7 & 0.359 \\
Forensic detect. & 132 & 0 & 0 & \pos{+3.8} & 132 & 45.5 & 49.2 & \pos{+3.8} & 20/15 & 0.500 \\
Multi-view reas. & 133 & 0 & 0 & \bad{$-$0.8} & 133 & 55.6 & 54.9 & \bad{$-$0.8} & 0/1 & 1.0 \\
Spatial relation & 143 & 0 & 0 & \bad{$-$5.6} & 143 & 92.3 & 86.7 & \bad{$-$5.6} & 2/10 & 0.039 \\
IQ Test$^{\ddagger}$ & 150 & 135 & 8 & -- & 15 & 13.3 & 33.3 & -- & 5/2 & -- \\
\midrule
Macro, 13 scored & 1{,}751 & 36 & 7 & \pos{+3.7} & 1{,}715 & 61.1 & 63.9 & \pos{+2.8} & 208/160 & 0.014 \\
\quad w/o rel.\ refl.\ (12) & 1{,}617 & 12 & 7 & \pos{+2.5} & 1{,}605 & 62.8 & 65.2 & \pos{+2.5} & 195/154 & 0.032 \\
Macro, 9 trained & 1{,}219 & 36 & 7 & \pos{+5.2} & 1{,}183 & 57.7 & 61.5 & \pos{+3.8} & 174/127 & 0.0079 \\
\quad w/o rel.\ refl.\ (8) & 1{,}085 & 12 & 7 & \pos{+3.6} & 1{,}073 & 59.8 & 63.3 & \pos{+3.5} & 161/121 & 0.020 \\
Macro, 4 held-out & 532 & 0 & 0 & \pos{+0.4} & 532 & 68.7 & 69.1 & \pos{+0.4} & 34/33 & 1.0 \\
\bottomrule
\end{tabular}
\end{table}

\begin{table}[h]
\caption{Answers on BLINK Relative Reflectance ($n=134$): how often each model picks each option. Options:
(A) point A is darker, (B) point B is darker, (C) about the same. \base leaves 24 outputs unparseable and otherwise
mostly answers (C); \rlans answers in the required format on every item and still picks (C) for 80\% of items,
against 42.5\% of labels. The two multi-turn models spread their answers over all three options. All three RL models
are right on exactly 69 items, with different answer distributions.}
\label{tab:app-relrefl}
\centering
\footnotesize
\begin{tabular}{@{}l r r r r r r@{}}
\toprule
 & (A) & (B) & (C) & (C) \% & Unparseable & Correct (\%) \\
\midrule
Ground truth & 36 & 41 & 57 & 42.5 & -- & -- \\
\midrule
\base & 11 & 1 & 98 & 73.1 & 24 & 45 (33.6) \\
\rlans & 14 & 13 & 107 & 79.9 & 0 & 69 (51.5) \\
\rlref & 34 & 48 & 52 & 38.8 & 0 & 69 (51.5) \\
\rlrefc & 25 & 52 & 57 & 42.5 & 0 & 69 (51.5) \\
\bottomrule
\end{tabular}
\end{table}

\section{Full results}
\label{app:results}

\paragraph{Per-subtask BLINK results.}
Table~\ref{tab:app-blink-ext} extends Table~\ref{tab:blink} with two-decimal accuracies, micro averages, the 14-subtask averages that include IQ Test, and a single-answer proxy for \rlans.
The proxy reads \rlans's first answer in the prompted loop with strict extraction.
It reaches 65.12\% macro accuracy over the 13 scored subtasks, against 64.03\% for the final answer in Table~\ref{tab:blink}, so the main-text numbers for \rlans are conservative.
The proxy is not paired with \base, and we use it only here.
Table~\ref{tab:app-blink-agg} gives the paired tests behind the aggregate rows of Table~\ref{tab:blink}, including the subsets without Relative Reflectance and without Multi-view Reasoning.

\begin{figure}[htbp]
\centering
\includegraphics[width=\linewidth]{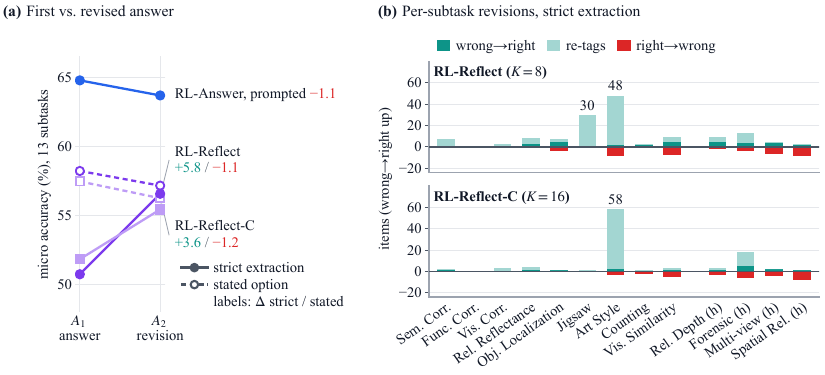}
\caption{The revision step on BLINK, 13 scored subtasks (matched log items; IQ Test omitted).
(a)~Micro accuracy of the first ($\aone$) and revised ($\atwo$) answers. Filled markers and solid lines read both
answers with strict extraction; hollow markers and dashed lines read them through the option they state (for \rlans the
two readings coincide). Labels give the change $\atwo-\aone$ under each reading. The prompted loop lowers \rlans's
accuracy; for the trained models the strict gain turns into a small loss once the stated option is read.
(b)~Wrong-to-right (\WR, up) and right-to-wrong (\RW, down) revisions per subtask under strict extraction for \rlref
($K{=}8$) and \rlrefc ($K{=}16$); the light part of a \WR bar counts re-tags, whose $\aone$ already stated the right
option without the tag; (h) marks held-out types. With strict extraction \rlref has more \WR than \RW on 10 of 13
subtasks and \rlrefc on 6; with the stated option, on 3 and 1 (Table~\ref{tab:app-retag}).}
\label{fig:looppertask}
\end{figure}

\paragraph{The revision step per subtask.}
Table~\ref{tab:app-blink-turns} and Fig.~\ref{fig:looppertask} break the loop results of Table~\ref{tab:loop} down by subtask, and Table~\ref{tab:app-retag} repeats them with each answer read through the option it states: the strict letter when the \texttt{<answer>} tag parses; otherwise the option given in the tag, as a letter or as the text of one of the item's options (``B is darker''); otherwise the last ``answer: X'' in the text.
We count the transitions from the three conversation logs and the BLINK answer key (App.~\ref{app:eval}).
Strict extraction cannot read 207 of \rlref's 1,695 first answers on the 13 scored subtasks and 156 of \rlrefc's 1,719, against 7 of 1,736 for \rlans; 179 and 120 of them have no \texttt{<answer>} tag at all.
Under strict extraction, \rlref has more \WR than \RW on 10 of the 13 subtasks and \rlrefc on 6; read through the stated option, on 3 and 1, and \rlans's prompted loop on 2.
Art Style and Jigsaw hold 78 of \rlref's 146 strict fixes and 59 of \rlrefc's 97, and 75 and 57 of these are re-tags.
Every re-tag starts from a first answer without an \texttt{<answer>} tag.
On Art Style, strict extraction puts both multi-turn models' first answers below the 50\% chance level (34.5\% and 23.3\%); read through the stated option they reach 76.1\% and 72.4\%, and revision lowers them to 69.0\% and 70.7\%, against 82.6\% for \rlans's first answer.

\paragraph{The critique verdict.}
Table~\ref{tab:app-critic} treats the $\fone$ verdict as a detector of $\aone$ errors on the 13 scored subtasks.
For all three models it is close to chance: under strict extraction Youden's $J$ is at most 0.042 and balanced accuracy at most 52.1\%, and with both answers read through their stated options $J$ is at most 0.030.
On wrong first answers, the multi-turn models still return \textsc{correct} 79.5\% (\rlref) and 90.0\% (\rlrefc) of the time.
After an honest \textsc{incorrect} on a wrong $\aone$, 32.7--39.6\% of revisions are right under strict extraction and 28.4--32.7\% with both answers read through their stated options.
After a \textsc{correct} verdict on a wrong $\aone$, \rlref's revision is right 12.95\% of the time under strict extraction, against 1.62\% for \rlans.
Most of these repairs are first answers whose content was right but lacked the \texttt{<answer>} tag: the critic agreed with the stated option and the revision added the tag (83 of \rlref's 86 such repairs and all 75 of \rlrefc's).
Read through the stated option, the rate after \textsc{correct} falls to 0.52\% (\rlref) and 0.00\% (\rlrefc).
The verdict is the boxed \textsc{correct} or \textsc{incorrect} of $\fone$, read case-insensitively; anything else, including a boxed option letter, counts as no verdict, as in the reward.
This leaves 8, 59 and 54 outputs without a verdict.

\paragraph{Where the gains appear.}
Over the nine trained task types, \rlans's per-subtask gain correlates with \base headroom ($100$ minus \base accuracy): Pearson $r=0.92$, Spearman 0.90, 0.89--0.96 when any one type is left out, and 0.93 without Relative Reflectance.
Over all 13 scored subtasks, $r=0.85$.
The split-half estimate has mean 0.76 with 5th--95th percentiles 0.58--0.92.
The gain does not track the rise in on-policy training accuracy ($r=0.12$, Spearman 0.00).
Across the trained types, \rlans's accuracy correlates with \base's at $r=0.98$.
These are correlations over nine units, and headroom and gain share the \base term.

\begin{figure}[htbp]
\centering
\includegraphics[width=\linewidth]{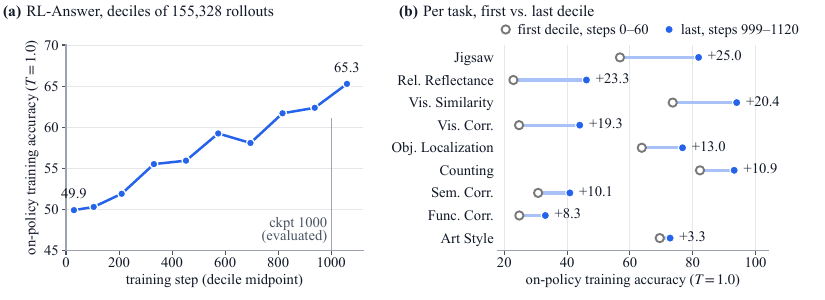}
\caption{\rlans training on \corpus. (a)~On-policy training accuracy of the first answer ($T{=}1.0$) by decile of
the 155,328 logged rollouts (the first steps appear twice in the log, so the first decile spans only steps 0--60);
checkpoint 1000 is the evaluated model. (b)~Per-task accuracy in the first decile (steps 0--60) and the last decile
(steps 999--1120, past checkpoint 1000). All values are measured on training problems during training, not on a
held-out split.}
\label{fig:dynamics}
\end{figure}

\paragraph{Training dynamics.}
Fig.~\ref{fig:dynamics} shows \rlans's on-policy training accuracy over its 1,121 logged steps (0--1,120).
The log holds 155,328 rollouts, 11,840 more than the 143,488 that 1,121 steps of 8 prompts and 16 samples produce.
The surplus, about 92 steps' worth, sits in the first steps, consistent with those steps being logged twice; we did not deduplicate the log.
Deciles of equal rollout count therefore span steps 0--60 in the first tenth, 60--149 in the second (partly double-logged) and about 121 steps in each later one, and the last decile (steps 999--1120) runs past the evaluated checkpoint 1000.
Accuracy rises from 49.9\% in the first decile to 65.3\% in the last, increasing in 8 of the 9 steps between consecutive deciles (Spearman 0.99 with the step).
Every task type improves, from +3.3 points (Art Style) to +25.0 (Jigsaw); the first-decile values are the early accuracies of Table~\ref{tab:corpus}.
These accuracies are measured on training problems at sampling temperature 1.0; there is no held-out split.

\paragraph{Example transcripts.}
Fig.~\ref{fig:transcripts} shows three \rlref transcripts.
Panels (a) and (b), one wrong-to-right and one right-to-wrong revision on BLINK Object Localization, were drawn with seed 2026 from the 6 wrong-to-right and 5 right-to-wrong items with a parseable first answer in Visual Correspondence, Object Localization and Jigsaw, the three subtasks outside Art Style and IQ Test whose log indices equal the BLINK indices; we re-verified their indices against the BLINK data.
These pools contain no re-tags, which make up 113 of \rlref's 146 strict wrong-to-right transitions, so (a) is not a typical fix; panel (c) shows a typical re-tag, on BLINK Jigsaw.
The transcripts illustrate the format of the loop and are not evidence about rates.
In the right-to-wrong case, $\aone$'s reasoning argued for box B while its answer was A; the critique restated that reasoning and returned \textsc{incorrect}, and the revision followed the reasoning to the wrong box.

\begin{table}[h]
\caption{Extended BLINK results (accuracy \%, two decimals). Columns as in Table~\ref{tab:blink};
$\Delta=(b-c)/n$ from unrounded values, so it can differ in the last digit from the difference of the printed accuracies.
\rlans $\aone$: strict per-turn extraction of \rlans's first answer in the prompted loop, on matched log items
($n_{\aone}$); this single-answer proxy is unpaired with \base and inferred from logs, so we report it only here.
$^{\dagger}$\base output-format failures (Table~\ref{tab:app-parse}). $^{\ddagger}$IQ Test is not scorable for \base
(135 of 150 outputs unparseable) and is excluded from comparisons with \base.}
\label{tab:app-blink-ext}
\centering
\footnotesize
\setlength{\tabcolsep}{3.5pt}
\begin{tabular}{@{}l r r r r r r r r@{}}
\toprule
 & & & & & \multicolumn{2}{c}{\rlans $\aone$} & & \\
\cmidrule(lr){6-7}
Task & $n$ & \base & \rlans & $\Delta$ & acc. & $n_{\aone}$ & \rlref & \rlrefc \\
\midrule
\multicolumn{9}{@{}l}{\textcolor{trained}{\textit{Task types in \corpus}}} \\
Semantic corr. & 139 & 35.97 & 49.64 & +13.67 & 50.00 & 138 & 35.97 & 32.37 \\
Functional corr.$^{\dagger}$ & 130 & 26.15 & 36.15 & +10.00 & 39.23 & 130 & 33.08 & 29.23 \\
Visual corr. & 172 & 48.84 & 56.98 & +8.14 & 58.14 & 172 & 44.19 & 44.77 \\
Rel.\ reflectance$^{\dagger}$ & 134 & 33.58 & 51.49 & +17.91 & 51.49 & 134 & 51.49 & 51.49 \\
Object localiz. & 122 & 52.46 & 58.20 & +5.74 & 61.48 & 122 & 57.38 & 52.46 \\
Jigsaw & 150 & 74.67 & 75.33 & +0.67 & 71.72 & 145 & 65.33 & 60.00 \\
Art style & 117 & 78.63 & 77.78 & $-$0.85 & 82.61 & 115 & 66.67 & 64.96 \\
Counting & 120 & 71.67 & 67.50 & $-$4.17 & 67.50 & 120 & 66.67 & 67.50 \\
Visual similarity & 135 & 87.41 & 82.96 & $-$4.44 & 87.69 & 130 & 75.56 & 78.52 \\
\multicolumn{9}{@{}l}{\textcolor{heldout}{\textit{Held-out task types}}} \\
Relative depth & 124 & 81.45 & 85.48 & +4.03 & 83.87 & 124 & 76.61 & 74.19 \\
Forensic detect. & 132 & 45.45 & 49.24 & +3.79 & 49.24 & 132 & 44.70 & 42.42 \\
Multi-view reas. & 133 & 55.64 & 54.89 & $-$0.75 & 55.64 & 133 & 55.64 & 57.14 \\
Spatial relation & 143 & 92.31 & 86.71 & $-$5.59 & 87.94 & 141 & 76.22 & 74.83 \\
IQ Test$^{\ddagger}$ & 150 & 1.33 & 27.33 & -- & 28.87 & 142 & 20.00 & 23.33 \\
\midrule
Macro, 13 scored & 1{,}751 & 60.33 & 64.03 & +3.70 & 65.12 & & 57.65 & 56.15 \\
Macro, 14 (incl.\ IQ)$^{\ddagger}$ & 1{,}901 & 56.11 & 61.41 & -- & 62.53 & & 54.96 & 53.80 \\
Micro, 13 scored & 1{,}751 & 60.08 & 63.91 & +3.83 & & & 57.28 & 55.80 \\
Micro, 14 (incl.\ IQ)$^{\ddagger}$ & 1{,}901 & 55.44 & 61.02 & -- & & & 54.34 & 53.24 \\
\bottomrule
\end{tabular}
\end{table}

\begin{table}[h]
\caption{Robustness of the \rlans vs.\ \base comparison on BLINK. Macro $\Delta$ with paired-SE 95\% CI and
two-sided $z$-test; pooled counts $b/c$, the corresponding micro $\Delta$ and the pooled exact McNemar $p$.
Indented rows drop the named subtasks from the unindented set above them. The lower block keeps only items on which
\base's output could be parsed (Table~\ref{tab:app-parse}); it differs from the upper block only on Rel.\ reflectance
and Functional corr.}
\label{tab:app-blink-agg}
\centering
\footnotesize
\setlength{\tabcolsep}{2.9pt}
\begin{tabular}{@{}l r r l r r r r r@{}}
\toprule
 & & \multicolumn{4}{c}{Macro} & \multicolumn{3}{c}{Pooled items} \\
\cmidrule(lr){3-6}\cmidrule(l){7-9}
Subtasks & $n$ & $\Delta$ & 95\% CI & $z$ & $p$ & $b/c$ & $\Delta$ & $p$ \\
\midrule
\multicolumn{9}{@{}l}{\textit{All items}} \\
All 13 scored & 1{,}751 & +3.70 & [1.57, 5.83] & 3.41 & $6.5{\times}10^{-4}$ & 227/160 & +3.83 & $7.7{\times}10^{-4}$ \\
\quad w/o rel.\ refl.\ (12) & 1{,}617 & +2.52 & [0.32, 4.72] & 2.24 & 0.025 & 197/154 & +2.66 & 0.025 \\
\quad w/o rel.\ refl., multi-view (11) & 1{,}484 & +2.82 & [0.42, 5.21] & 2.30 & 0.021 & 197/153 & +2.96 & 0.021 \\
Trained types (9) & 1{,}219 & +5.18 & [2.42, 7.95] & 3.68 & $2.3{\times}10^{-4}$ & 193/127 & +5.41 & $2.7{\times}10^{-4}$ \\
\quad w/o rel.\ refl.\ (8) & 1{,}085 & +3.59 & [0.66, 6.53] & 2.40 & 0.016 & 163/121 & +3.87 & 0.015 \\
Held-out types (4) & 532 & +0.37 & [$-$2.67, 3.41] & 0.24 & 0.812 & 34/33 & +0.19 & 1.0 \\
\addlinespace[2pt]
\multicolumn{9}{@{}l}{\textit{\base-parseable items only}} \\
All 13 scored & 1{,}715 & +2.76 & [0.63, 4.90] & 2.53 & 0.011 & 208/160 & +2.80 & 0.014 \\
\quad w/o rel.\ refl.\ (12) & 1{,}605 & +2.46 & [0.24, 4.69] & 2.17 & 0.030 & 195/154 & +2.55 & 0.032 \\
Trained types (9) & 1{,}183 & +3.83 & [1.05, 6.60] & 2.70 & 0.0069 & 174/127 & +3.97 & 0.0079 \\
\quad w/o rel.\ refl.\ (8) & 1{,}073 & +3.51 & [0.54, 6.48] & 2.32 & 0.021 & 161/121 & +3.73 & 0.020 \\
Held-out types (4) & 532 & +0.37 & [$-$2.67, 3.41] & 0.24 & 0.812 & 34/33 & +0.19 & 1.0 \\
\bottomrule
\end{tabular}
\end{table}

\begin{table}[h]
\caption{Per-subtask first ($\aone$) and revised ($\atwo$) answer accuracy under strict per-turn extraction,
with wrong$\to$right / right$\to$wrong counts, on matched log items ($n$). \rlref has \WR $>$ \RW on 10 of the 13
scored subtasks, \rlrefc on 6 and \rlans (prompted loop) on 2. Strict extraction scores an unparsed first answer
as wrong; Table~\ref{tab:app-retag} reads it through its stated option.}
\label{tab:app-blink-turns}
\centering
\footnotesize
\setlength{\tabcolsep}{2.8pt}
\begin{tabular}{@{}l rrrr rrrr rrrr@{}}
\toprule
 & \multicolumn{4}{c}{\rlans (prompted loop)} & \multicolumn{4}{c}{\rlref} & \multicolumn{4}{c}{\rlrefc} \\
\cmidrule(lr){2-5}\cmidrule(lr){6-9}\cmidrule(l){10-13}
Task & $n$ & $\aone$ & $\atwo$ & \WR/\RW & $n$ & $\aone$ & $\atwo$ & \WR/\RW & $n$ & $\aone$ & $\atwo$ & \WR/\RW \\
\midrule
\multicolumn{13}{@{}l}{\textcolor{trained}{\textit{Task types in \corpus}}} \\
Semantic corr. & 138 & 50.0 & 50.0 & 3/3 & 139 & 31.7 & 36.0 & 7/1 & 134 & 29.9 & 31.3 & 2/0 \\
Functional corr.$^{\dagger}$ & 130 & 39.2 & 36.2 & 3/7 & 122 & 30.3 & 30.3 & 1/1 & 128 & 29.7 & 28.9 & 0/1 \\
Visual corr. & 172 & 58.1 & 57.0 & 1/3 & 165 & 44.2 & 46.1 & 3/0 & 168 & 44.0 & 45.2 & 3/1 \\
Rel.\ reflectance$^{\dagger}$ & 134 & 51.5 & 51.5 & 2/2 & 133 & 39.1 & 44.4 & 8/1 & 129 & 38.8 & 41.1 & 4/1 \\
Object localiz. & 122 & 61.5 & 58.2 & 0/4 & 122 & 54.9 & 57.4 & 7/4 & 122 & 52.5 & 52.5 & 1/1 \\
Jigsaw & 145 & 71.7 & 74.5 & 8/4 & 146 & 45.9 & 65.8 & 30/1 & 150 & 59.3 & 60.0 & 1/0 \\
Art style & 115 & 82.6 & 78.3 & 1/6 & 113 & 34.5 & 69.0 & 48/9 & 116 & 23.3 & 70.7 & 58/3 \\
Counting & 120 & 67.5 & 67.5 & 1/1 & 107 & 62.6 & 65.4 & 3/0 & 115 & 68.7 & 67.8 & 1/2 \\
Visual similarity & 130 & 87.7 & 82.3 & 0/7 & 130 & 75.4 & 76.2 & 9/8 & 134 & 79.9 & 78.4 & 3/5 \\
\multicolumn{13}{@{}l}{\textcolor{heldout}{\textit{Held-out task types}}} \\
Relative depth & 124 & 83.9 & 85.5 & 3/1 & 124 & 70.2 & 75.8 & 9/2 & 122 & 73.0 & 73.0 & 3/3 \\
Forensic detect. & 132 & 49.2 & 49.2 & 1/1 & 122 & 34.4 & 41.8 & 13/4 & 125 & 33.6 & 43.2 & 18/6 \\
Multi-view reas. & 133 & 55.6 & 54.9 & 0/1 & 133 & 57.1 & 55.6 & 5/7 & 133 & 58.6 & 57.1 & 2/4 \\
Spatial relation & 141 & 87.9 & 86.5 & 2/4 & 139 & 79.9 & 75.5 & 3/9 & 143 & 79.7 & 74.8 & 1/8 \\
IQ Test$^{\ddagger}$ & 142 & 28.9 & 28.2 & 2/3 & 144 & 13.9 & 19.4 & 8/0 & 147 & 23.1 & 23.8 & 1/0 \\
\midrule
All 14 & 1{,}878 & 62.1 & 61.0 & 27/47 & 1{,}839 & 47.9 & 53.7 & 154/47 & 1{,}866 & 49.6 & 52.9 & 98/35 \\
13 scored (excl.\ IQ) & 1{,}736 & 64.8 & 63.7 & 25/44 & 1{,}695 & 50.7 & 56.6 & 146/47 & 1{,}719 & 51.8 & 55.4 & 97/35 \\
\bottomrule
\end{tabular}
\end{table}

\begin{table}[h]
\caption{Format audit of the revision step per BLINK subtask (matched log items; App.~\ref{app:results}).
Unparsed: first answers ($\aone$) that strict extraction cannot read and scores as wrong. $\aone$: strict accuracy
(\%); $\aone^{*}$: accuracy when $\aone$ is read through the option it states. Re-tags: strict \WR revisions whose
unparsed $\aone$ already stated the option that $\atwo$ puts in the tag (none of these first answers had an
\texttt{<answer>} tag). \textsc{wr}/\textsc{rw}$^{*}$: transitions with both answers read through their stated
options. Under strict extraction \rlref has more \WR than \RW on 10 of 13 subtasks and \rlrefc on 6; with the
stated option, on 3 and 1.}
\label{tab:app-retag}
\centering
\footnotesize
\setlength{\tabcolsep}{2.4pt}
\begin{tabular}{@{}l rrrrrr rrrrrr@{}}
\toprule
 & \multicolumn{6}{c}{\rlref} & \multicolumn{6}{c}{\rlrefc} \\
\cmidrule(lr){2-7}\cmidrule(l){8-13}
Task & \makecell[r]{Un-\\parsed} & $\aone$ & $\aone^{*}$ & \WR/\RW & \makecell[r]{Re-\\tags} & \textsc{wr}/\textsc{rw}$^{*}$ & \makecell[r]{Un-\\parsed} & $\aone$ & $\aone^{*}$ & \WR/\RW & \makecell[r]{Re-\\tags} & \textsc{wr}/\textsc{rw}$^{*}$ \\
\midrule
\multicolumn{13}{@{}l}{\textcolor{trained}{\textit{Task types in \corpus}}} \\
Semantic corr. & 17 & 31.7 & 36.7 & 7/1 & 7 & 0/1 & 1 & 29.9 & 30.6 & 2/0 & 1 & 1/0 \\
Functional corr. & 3 & 30.3 & 31.1 & 1/1 & 1 & 0/1 & 1 & 29.7 & 29.7 & 0/1 & 0 & 0/1 \\
Visual corr. & 8 & 44.2 & 46.1 & 3/0 & 3 & 0/0 & 5 & 44.0 & 45.8 & 3/1 & 3 & 0/1 \\
Rel.\ reflectance & 33 & 39.1 & 51.1 & 8/1 & 5 & 3/3 & 37 & 38.8 & 51.2 & 4/1 & 3 & 2/2 \\
Object localiz. & 2 & 54.9 & 56.6 & 7/4 & 2 & 5/4 & 1 & 52.5 & 52.5 & 1/1 & 0 & 1/1 \\
Jigsaw & 35 & 45.9 & 65.8 & 30/1 & 29 & 1/1 & 1 & 59.3 & 60.0 & 1/0 & 1 & 0/0 \\
Art style & 63 & 34.5 & 76.1 & 48/9 & 46 & 2/10 & 71 & 23.3 & 72.4 & 58/3 & 56 & 2/4 \\
Counting & 3 & 62.6 & 63.6 & 3/0 & 1 & 2/0 & 5 & 68.7 & 69.6 & 1/2 & 1 & 0/2 \\
Visual similarity & 8 & 75.4 & 78.5 & 9/8 & 4 & 5/8 & 2 & 79.9 & 81.3 & 3/5 & 2 & 1/5 \\
\multicolumn{13}{@{}l}{\textcolor{heldout}{\textit{Held-out task types}}} \\
Relative depth & 8 & 70.2 & 74.2 & 9/2 & 4 & 5/2 & 4 & 73.0 & 75.4 & 3/3 & 2 & 1/3 \\
Forensic detect. & 25 & 34.4 & 42.6 & 13/4 & 9 & 4/5 & 28 & 33.6 & 44.0 & 18/6 & 13 & 5/6 \\
Multi-view reas. & 1 & 57.1 & 57.9 & 5/7 & 1 & 4/7 & 0 & 58.6 & 58.6 & 2/4 & 0 & 2/4 \\
Spatial relation & 1 & 79.9 & 80.6 & 3/9 & 1 & 2/9 & 0 & 79.7 & 79.7 & 1/8 & 0 & 1/8 \\
\midrule
13 scored & 207 & 50.7 & 58.2 & 146/47 & 113 & 33/51 & 156 & 51.8 & 57.5 & 97/35 & 82 & 16/37 \\
\bottomrule
\end{tabular}
\end{table}

\begin{table}[h]
\caption{The $\fone$ verdict as a detector of $\aone$ errors on BLINK (\%; matched log items of the 13 scored
subtasks). The verdict is the boxed \textsc{correct} or \textsc{incorrect} of $\fone$; anything else, including a
boxed option letter, counts as none, as in the reward. Youden
$J=P(\textsc{incorrect}\mid\text{wrong})-P(\textsc{incorrect}\mid\text{right})$; balanced accuracy averages the two
class-conditional hit rates. All three verdicts are close to chance as error detectors; the conditional rows give the
reviser's behaviour after each verdict. Verdict and $\aone$ correctness are not randomized, so these rates are
descriptive.}
\label{tab:app-critic}
\centering
\small
\begin{tabular}{@{}l r r r@{}}
\toprule
 & \rlans (prompted) & \rlref & \rlrefc \\
\midrule
Matched items $n$ & 1{,}736 & 1{,}695 & 1{,}719 \\
Verdicts \textsc{correct} / \textsc{incorrect} / none & 1{,}623 / 105 / 8 & 1{,}400 / 236 / 59 & 1{,}546 / 119 / 54 \\
\midrule
\multicolumn{4}{@{}l}{\textit{Both answers read with strict extraction (as in the reward)}} \\
$P(\textsc{incorrect}\mid\aone\text{ wrong})$ & 8.02 & 16.05 & 7.49 \\
$P(\textsc{incorrect}\mid\aone\text{ right})$ & 4.98 & 11.86 & 6.40 \\
Youden $J$ & 0.030 & 0.042 & 0.011 \\
Balanced accuracy & 51.5 & 52.1 & 50.5 \\
$P(\textsc{correct}\mid\aone\text{ wrong})$ (sycophancy) & 90.83 & 79.52 & 89.98 \\
$P(\atwo\text{ right}\mid\aone\text{ wrong},\ \textsc{incorrect})$ & 32.65 & 39.55 & 35.48 \\
$P(\atwo\text{ right}\mid\aone\text{ wrong},\ \textsc{correct})$ & 1.62 & 12.95 & 10.07 \\
$P(\atwo\text{ wrong}\mid\aone\text{ right},\ \textsc{incorrect})$ & 51.79 & 38.24 & 57.89 \\
\midrule
\multicolumn{4}{@{}l}{\textit{Both answers read through the option they state}} \\
Youden $J$ & 0.030 & 0.008 & 0.003 \\
$P(\textsc{correct}\mid\aone\text{ wrong})$ (sycophancy) & 90.83 & 81.78 & 90.29 \\
$P(\atwo\text{ right}\mid\aone\text{ wrong},\ \textsc{incorrect})$ & 32.65 & 28.43 & 30.77 \\
$P(\atwo\text{ right}\mid\aone\text{ wrong},\ \textsc{correct})$ & 1.62 & 0.52 & 0.00 \\
\bottomrule
\end{tabular}
\end{table}

\ifdefined\TrTurn\else
\definecolor{trBlue}{HTML}{2563EB}
\definecolor{trOrange}{HTML}{EA580C}
\definecolor{trPurple}{HTML}{7C3AED}
\definecolor{trChip}{HTML}{F3F4F6}
\newcommand\TrTurn[3]{\begin{tcolorbox}[enhanced,colback=#1!7,colframe=#1!7,
    borderline west={1.6pt}{0pt}{#1},arc=1pt,boxrule=0pt,boxsep=0pt,
    left=3.2pt,right=2pt,top=1.6pt,bottom=1.6pt,before skip=2.2pt,after skip=0pt,
    fontupper=\scriptsize,before upper={\setlength\baselineskip{7.8pt}}]
  \textcolor{#1}{\boldmath\textbf{#2}}\enspace #3\end{tcolorbox}}
\newcommand\TrTag[1]{\textcolor{black!45}{\texttt{<#1>}}}
\newcommand\TrBoxed[1]{\textcolor{black!45}{\texttt{\textbackslash boxed\{}}\,%
  \tikz[baseline=(v.base)]\node[fill=trOrange!22,draw=trOrange,line width=0.5pt,rounded corners=1pt,
    inner xsep=1.6pt,inner ysep=0.8pt,font=\scriptsize\bfseries](v){#1};\,\textcolor{black!45}{\texttt{\}}}}
\newcommand\TrAns[2]{\hfill\mbox{\textcolor{black!55}{extracted:}~\textbf{#1}\,\ifnum#2=1
  \textcolor{darkgreen}{\boldmath$\checkmark$}\else\textcolor{darkred}{\boldmath$\times$}\fi}}
\newcommand\TrHead[5]{\noindent{\scriptsize\textbf{#1}\enspace #2}\par\vspace{2pt}
  \noindent\begin{minipage}[t]{60pt}\vspace{0pt}
    \tikz\node[inner sep=0pt,draw=black!22,line width=0.3pt]{\includegraphics[width=60pt]{#3}};
  \end{minipage}\hfill
  \begin{minipage}[t]{\dimexpr\linewidth-65pt\relax}\vspace{0pt}\scriptsize\raggedright
    \setlength\baselineskip{7.8pt}%
    \colorbox{trChip}{\parbox{\dimexpr\linewidth-2\fboxsep\relax}{\raggedright\setlength\baselineskip{7.8pt}%
      #4}}\par\vspace{2.5pt}
    \textbf{GT~#5}\enspace\textcolor{black!55}{(re-verified against the BLINK answer key)}
  \end{minipage}\par\vspace{1pt}}
\fi
\begin{figure}[t]
\centering
\begin{minipage}[t]{0.488\textwidth}
  \TrHead{(a) wrong $\to$ right}{BLINK Object Localization, item 16}{transcripts_objloc_16_wr.jpg}%
    {Question: A bounding box is an annotated rectangle surrounding an object. The edges of bounding boxes should touch the outermost pixels of the object that is being labeled. Given the two bounding boxes on the image, labeled by A and B, which bounding box more accurately localizes and encloses the \textbf{horse}? Select from the following options. (A) Box A (B) Box B [\ldots]}{B}
  \TrTurn{trBlue}{$\aone$}{\TrTag{think} Box A is positioned closer to the edge of the horse, while Box B is more centered and does not touch the outermost pixels of the horse. Therefore, Box A more accurately localizes and encloses the horse. \TrTag{/think} \TrTag{answer} A. Box A \TrTag{/answer}\TrAns{A}{0}}
  \TrTurn{trOrange}{$\fone$}{\TrTag{think} The candidate answer incorrectly states that Box A is positioned closer to the edge of the horse. In fact, Box B is positioned closer to the edge of the horse, as it extends slightly beyond the horse's outline, whereas Box A does not. Therefore, Box B more accurately localizes and encloses the horse. \TrTag{/think} \TrBoxed{INCORRECT}}
  \TrTurn{trPurple}{$\atwo$}{\TrTag{think} Box B is positioned closer to the edge of the horse, as it extends slightly beyond the horse's outline, whereas Box A does not. Therefore, Box B more accurately localizes and encloses the horse. \TrTag{/think} \TrTag{answer} B. Box B \TrTag{/answer}\TrAns{B}{1}}
\end{minipage}\hfill
\begin{minipage}[t]{0.488\textwidth}
  \TrHead{(b) right $\to$ wrong}{BLINK Object Localization, item 101}{transcripts_objloc_101_rw.jpg}%
    {Question: A bounding box is an annotated rectangle surrounding an object. The edges of bounding boxes should touch the outermost pixels of the object that is being labeled. Given the two bounding boxes on the image, labeled by A and B, which bounding box more accurately localizes and encloses the \textbf{tray}? Select from the following options. (A) Box A (B) Box B [\ldots]}{A}
  \TrTurn{trBlue}{$\aone$}{\TrTag{think} Box A is larger and encompasses the entire tray, including the writing on the tray, which is not part of the tray itself. Box B is smaller and only encompasses the tray without the writing, which is more accurate for localizing the tray. \TrTag{/think} \TrTag{answer} A. Box A \TrTag{/answer}\TrAns{A}{1}}
  \TrTurn{trOrange}{$\fone$}{\TrTag{think} The candidate answer correctly identifies that Box A is larger and encompasses the entire tray, including the writing on the tray, which is not part of the tray itself. Box B is smaller and only encompasses the tray without the writing, which is more accurate for localizing the tray. \TrTag{/think} \TrBoxed{INCORRECT}}
  \TrTurn{trPurple}{$\atwo$}{\TrTag{think} The candidate answer is incorrect because Box B is indeed the more accurate bounding box for localizing the tray. Box B is smaller and only encompasses the tray without the writing, which is more precise for localizing the tray itself. [\ldots] \TrTag{/think} \TrTag{answer} B. Box B \TrTag{/answer}\TrAns{B}{0}}
\end{minipage}\par\vspace{5pt}
\noindent\parbox{\textwidth}{\raggedright\scriptsize\textbf{(c) a typical strict wrong $\to$ right: re-tag}\enspace BLINK Jigsaw, item 4, GT~\textbf{B}\enspace\textcolor{black!55}{(question: which of two candidate images fills the missing lower-right corner; (A) the second image, (B) the third image)}}\par
\begin{minipage}[t]{0.325\textwidth}\vspace{0pt}
  \TrTurn{trBlue}{$\aone$}{\rightskip=0pt plus 4em\relax\TrTag{think} To determine which image is more appropriate to fill the missing part of the first image, we need to compare the edges of the images. [\ldots] the third image is more appropriate to place in the missing spot because it maintains the context and style of the protest scene. Final answer: B. the third image \TrTag{/think}\TrAns{none}{0}}
\end{minipage}\hfill
\begin{minipage}[t]{0.325\textwidth}\vspace{0pt}
  \TrTurn{trOrange}{$\fone$}{\rightskip=0pt plus 4em\relax\TrTag{think} The analysis is correct. The third image shows a wider view of the protest, which is consistent with the scene in the first image. [\ldots] Final answer: B. the third image \TrTag{/think} \TrBoxed{CORRECT}}
\end{minipage}\hfill
\begin{minipage}[t]{0.325\textwidth}\vspace{0pt}
  \TrTurn{trPurple}{$\atwo$}{\rightskip=0pt plus 4em\relax\TrTag{think} The analysis is correct. [\ldots] Final answer: B. the third image \TrTag{/think} \TrTag{answer} B. the third image \TrTag{/answer}\TrAns{B}{1}}
\end{minipage}
\caption{Three \rlref transcripts on BLINK ($\aone\to\fone\to\atwo$, one critique and revision round). Text is verbatim except for collapsed line breaks, bold object names and [\ldots] cuts; ``extracted'' is the answer that strict extraction reads from each turn.
(a), (b): drawn at random (seed 2026) from the 6 wrong$\to$right and 5 right$\to$wrong items with a parseable first answer in Visual Correspondence, Object Localization and Jigsaw, the three subtasks outside Art Style and IQ Test whose log indices equal the BLINK indices (App.~\ref{app:results}). Most strict wrong$\to$right transitions (113 of 146) are re-tags of an untagged first answer; these pools contain none, so (a) is atypical.
(c): a typical re-tag; $\aone$ states B without the \texttt{<answer>} tag, so strict extraction scores it wrong, and $\atwo$ adds the tag.
In (b), $\aone$'s reasoning argues for Box B while its answer is A; $\fone$ restates that reasoning and returns INCORRECT, and $\atwo$ follows the reasoning to B. Illustrations only; Table~\ref{tab:loop} gives the counts.}
\label{fig:transcripts}
\end{figure}

\paragraph{SFT.}
Table~\ref{tab:sft} gives \sftmix's general-benchmark results.
A later SFT run on the same nine files, with the FIRE critic file subsampled to 50,000 rows and learning rate $5\times10^{-6}$, stayed within $-0.72$ to $+0.60$ points of \base on the same eight benchmarks (checkpoint 1644).
That score is linked to the checkpoint only through the evaluation job manifest, so we do not use it in the main text.
On HallusionBench \citep{guan2024hallusionbench}, \sftmix scores 53.04 single-turn and 39.85 when run through its own critique-and-revision loop, which uses different prompts.
No same-protocol \base run exists, so we draw no conclusion about hallucination.

\section{Other multi-turn designs}
\label{app:other}

Before the runs in the main text, we trained three other multi-turn designs in four runs (Table~\ref{tab:app-other-designs}).
Each run was trained once, and we have only on-policy training metrics for them.
\begin{itemize}[leftmargin=*,itemsep=1pt,topsep=2pt]
\item \textit{Gated revision in the style of PAG} \citep{jiang2025pag}. The policy writes $\atwo$ only when its own verdict is not \textsc{correct}. Each answer turn earns $0.9$ for correctness and $0.1$ for format, with a shaping term on $\atwo$; the critique earns $0.9$ for an accurate verdict and $0.1$ for format, with no downstream term. Advantages are standardized within each group, every turn has KL coefficient 0.22, and the vision-encoder adapters are excluded or frozen. One run starts from \base and uses role-prefixed critique and revision prompts that quote the verdict; the other starts from \rlans's checkpoint 1000, which also serves as its KL reference.
\item \textit{Two LoRA adapters} with GDPO reward normalization \citep{liu2026gdpo}, stopped after 207 steps.
\item \textit{v8b}, the shaped two-head design on the earlier corpus build (App.~\ref{app:corpus}). It used a role-flipped critic, answer tags without a reasoning block, a shaping weight of 5 without the asymmetric gate, learning rate $10^{-6}$, and token caps that a bug reduced to 32, 16 and 32 for $\aone$, $\fone$ and $\atwo$.
\end{itemize}
Only v8b shows a net-positive revision step on its training distribution (+3.14 points in the last decile).
The gated runs lose accuracy on the items they revise ($-2.30$ points from \base and $-22.48$ from the \rlans warm start), and the two-adapter run loses 1.72 points.
None of these runs has a BLINK evaluation under our protocol, so we do not compare them with the models in the main text.

\begin{table}[h]
\caption{Other multi-turn designs we trained (one run each; on-policy training metrics in the last training decile,
with $\aone$ from the first to the last decile). In-loop $\Delta=\atwo-\aone$ on the revised (non-gated) items,
with unconditional \WR / \RW rates in parentheses. End-to-end: $\Delta$ scaled by the share of items that are
revised (all items for ungated designs). Verifier: $\fone$ verdict accuracy, with the majority-class rate
$\max(p,1-p)$ of $\aone$ in parentheses; margin is their difference. The v8b run used an earlier corpus build,
learning rate $10^{-6}$ and token caps that were effectively 32/16/32 ($\aone$/$\fone$/$\atwo$); its conditional
rates are 18.1\% \WR of wrong and 12.3\% \RW of right first answers, and its verifier margin was +8.16 in the first decile.
Within v8b's $K$-groups (4{,}527 groups that contain both verdicts on the same wrong $\aone$), $\atwo$ repaired the
answer in 18.99\% of trajectories after an honest verdict ($n=22{,}369$) and 5.78\% after a sycophantic one ($n=11{,}615$);
there is no clustered test. Early in an earlier run with an untrained critic (v3), the order was reversed: 8.1\% vs.\
15.2\% ($n=9{,}273$ wrong-$\aone$ trajectories; from the experiment log). Both contrasts are descriptive, since the verdict
is not randomized. None of these runs has a BLINK evaluation under our protocol.}
\label{tab:app-other-designs}
\centering
\footnotesize
\setlength{\tabcolsep}{3pt}
\begin{tabularx}{\textwidth}{@{}>{\raggedright\arraybackslash}X r c c r c r@{}}
\toprule
Design & Steps & $\aone$ & In-loop $\Delta$ (\WR / \RW) & End-to-end & Verifier (majority) & Margin \\
\midrule
PAG-style gated revision, \base init & 1{,}124 & 46.29 $\to$ 51.33 & $-$2.30 (15.48 / 17.78) & $-$0.45 & 55.76 (51.33) & +4.43 \\
PAG-style gated revision, warm start from \rlans & 802 & 66.84 $\to$ 62.93 & $-$22.48 (5.40 / 27.88) & $-$5.22 & 67.02 (62.93) & +4.09 \\
Two LoRA adapters, GDPO normalization & 207 & 67.65 $\to$ 56.58 & $-$1.72 (3.69 / 5.41) & $-$1.72 & 55.84 (56.58) & $-$0.74 \\
Earlier corpus build (v1), shaped two-head reward & 1{,}381 & 45.56 $\to$ 49.12 & +3.14 (9.20 / 6.06) & +3.14 & 70.27 (50.88) & +19.39 \\
\bottomrule
\end{tabularx}
\end{table}

\section{Caveat ledger}
\label{app:caveats}

Tables~\ref{tab:app-caveats} and~\ref{tab:app-caveats-2} collect the caveats of this report, the numbers behind each, and where each is disclosed.

\begin{table}[htbp]
\caption{Caveat ledger, rows 1--7 (continued in Table~\ref{tab:app-caveats-2}). Points are accuracy differences on BLINK unless stated otherwise.}
\label{tab:app-caveats}
\centering
\footnotesize
\setlength{\tabcolsep}{3pt}
\renewcommand{\arraystretch}{1.0}
\begin{tabularx}{\textwidth}{@{}r >{\raggedright\arraybackslash}p{3.3cm} >{\raggedright\arraybackslash}X
  >{\raggedright\arraybackslash}p{2.3cm}@{}}
\toprule
\# & Caveat & Numbers & Disclosed in \\
\midrule
1 & Multi-turn models below \rlans and \base & 13-subtask macro 57.7 (\rlref) and 56.1 (\rlrefc) against 64.0 and 60.3 &
  Table~\ref{tab:loop}; \S\ref{sec:results}; \S\ref{sec:limitations} \\
2 & Weaker first answers; confounded comparison & $\aone$ 13.0--14.1 points below \rlans under strict extraction, 6.6--7.3 when read through the stated option; group size 8 or 16 against 16; $\aone$ KL 14 and a 280-step freeze &
  \S\ref{sec:results}; App.~\ref{app:training}, \ref{app:results} \\
3 & The strict in-loop gain is mostly re-tagging & 113 of \rlref's 146 strict \WR (82 of \rlrefc's 97) only add the \texttt{<answer>} tag; with the stated option 33 \WR against 51 \RW ($p=0.063$) and 16 against 37 ($p=0.0055$); 75 of the 113 re-tags on Art Style and Jigsaw; the shaping-term mechanism is inferred, not tested &
  Table~\ref{tab:loop}; \S\ref{sec:results}; Table~\ref{tab:app-retag}; Fig.~\ref{fig:looppertask} \\
4 & Turn-log quality & logs matched to items by index offset, checked against the scored predictions; 876 and 889 unmatched entries; strict and benchmark-scored $\atwo$ agree on 99.2\% and 98.8\% of items &
  App.~\ref{app:eval} \\
5 & Verdict near chance on BLINK & Youden $J\le0.042$; \textsc{correct} on 80--90\% of wrong first answers of the multi-turn models; most repairs after \textsc{correct} are re-tags &
  Table~\ref{tab:app-critic}; \S\ref{sec:results} \\
6 & \rlans scored after a prompted loop & final answer 64.03 against a single-answer proxy of 65.12 (unpaired) &
  \S\ref{sec:results}; Table~\ref{tab:app-blink-ext} \\
7 & Output-format compliance of \base & 36 of 1,751 outputs unparseable (Rel.\ Reflectance 24, Func.\ Corr.\ 12); on parseable items +2.8 ($p_{\mathrm{pool}}=0.014$), trained types +3.8 ($p_{\mathrm{pool}}=0.008$), held-out +0.4 &
  Table~\ref{tab:blink}; App.~\ref{app:eval} \\
\bottomrule
\end{tabularx}
\end{table}

\begin{table}[htbp]
\caption{Caveat ledger, continued (rows 8--21).}
\label{tab:app-caveats-2}
\centering
\footnotesize
\setlength{\tabcolsep}{3pt}
\renewcommand{\arraystretch}{1.0}
\begin{tabularx}{\textwidth}{@{}r >{\raggedright\arraybackslash}p{3.3cm} >{\raggedright\arraybackslash}X
  >{\raggedright\arraybackslash}p{2.3cm}@{}}
\toprule
\# & Caveat & Numbers & Disclosed in \\
\midrule
8 & Relative Reflectance & +17.9 combines format compliance and a preference for ``About the same'' (107 of 134 \rlans predictions, 57 of 134 labels); +6.4 on parseable items (13 against 6); the shared 69/134 is a coincidence &
  Table~\ref{tab:blink}; App.~\ref{app:eval} \\
9 & Per-task significance & of the Semantic, Functional and Visual Correspondence and Object Localization gains, only Semantic Correspondence is nominally significant (+13.7, $p=0.0094$, Holm 0.11) &
  Table~\ref{tab:blink}; \S\ref{sec:results} \\
10 & Regressions & Spatial Relation $-5.6$ (nominal $p=0.039$, Holm 0.42); Vis.\ Similarity $-4.4$ and Counting $-4.2$ (n.s.); prompted loop on \rlans 25 \WR against 44 \RW on 13 subtasks ($p=0.029$) &
  Table~\ref{tab:blink}; Table~\ref{tab:loop} \\
11 & IQ Test and Multi-view Reasoning & \base parses 15 of 150 IQ items (2 correct); Multi-view has one discordant item &
  Table~\ref{tab:blink}; App.~\ref{app:eval} \\
12 & BLINK protocol & composited single-image format and exact matching; not comparable to official BLINK results &
  \S\ref{sec:results}; App.~\ref{app:eval} \\
13 & One seed; checkpoint choice possibly on the evaluation split; nine units & headroom $r=0.92$ over $n=9$; split-half 0.76 &
  \S\ref{sec:limitations}; App.~\ref{app:results} \\
14 & Training curves are on-policy accuracy & 49.9\% $\to$ 65.3\% at $T{=}1.0$; 155,328 logged rollouts against 143,488 expected (early steps logged twice, not deduplicated) &
  Fig.~\ref{fig:dynamics} \\
15 & RL models not run on general benchmarks & -- &
  \S\ref{sec:limitations} \\
16 & \sftmix & GQA $-2.5$; HallusionBench 39.85 in the critique loop against 53.04 single-turn, with different prompts and no same-protocol \base &
  Table~\ref{tab:sft}; \S\ref{sec:limitations}; App.~\ref{app:results} \\
17 & Near-duplicate filter & four of nine tasks, nominal on Art Style; Functional and Visual Correspondence (+10.0, +8.1) unchecked; removal counts not reported &
  \S\ref{sec:data}; App.~\ref{app:corpus} \\
18 & Training questions & our own short task templates (LIVR's longer prompts unused); object-localization questions omit the object name; counting trained open-ended &
  App.~\ref{app:corpus}, \ref{app:prompts} \\
19 & Curriculum subset & keeps 15\% of trivial and brick-wall problems; 6,404 of 9,000 &
  App.~\ref{app:corpus} \\
20 & As-run deviations & $\rho\equiv1$; per-turn normalizers 200/512/200; permissive extraction in the feedback head; LoRA on vision-encoder layers &
  \S\ref{sec:method} ($\rho\equiv1$, permissive feedback head); App.~\ref{app:training} \\
21 & Other designs & no BLINK evaluation under our protocol &
  App.~\ref{app:other} \\
\bottomrule
\end{tabularx}
\end{table}

\end{document}